\pdfoutput=1
\documentclass[letterpaper]{article} %
\usepackage[preprint]{aaai2027}  %
\usepackage[hyphens]{url}  %
\usepackage{graphicx} %
\usepackage{natbib}  %
\usepackage{caption} %
\usepackage{booktabs}
\usepackage{amsmath}
\usepackage{amssymb}
\usepackage{xcolor}

\newcommand{\cmark}{\ding{51}}
\newcommand{\xmark}{\textcolor{black!70}{\ding{55}}}
\usepackage{pifont}
\usepackage{xspace}
\newcommand{\method}{SIMPL\xspace}
\newcommand{\methodfull}{Simplex Info-Max Prototype Learning\xspace}
\newcommand{\methodzero}{SIMPL\,($\lambda_{\mathrm{cal}}{=}0$)\xspace}

\title{Mining Sparse Intent Prototypes from Desktop Activity\\for Proactive Agent Intervention}
\author{
    Tingyu Cao\textsuperscript{\rm 1}\equalcontrib,
    Yuanbo Tang\textsuperscript{\rm 1}\equalcontrib,
    Yan Tang\textsuperscript{\rm 1},
    Keer Hu\textsuperscript{\rm 2},
    Huaze Tang\textsuperscript{\rm 1},
    Yang Li\textsuperscript{\rm 3}\corresponding
}
\affiliations{
    \textsuperscript{\rm 1}Tsinghua Shenzhen International Graduate School, Tsinghua University, Shenzhen, China\\
    \textsuperscript{\rm 2}Tiantong Storm Technology Co. Ltd., Shenzhen, China\\
    \textsuperscript{\rm 3}The Chinese University of Hong Kong, Shenzhen, China\\
    \{cao-ty25, tyb22\}@mails.tsinghua.edu.cn, yangl@cuhk.edu.cn
}

\usepackage{algorithm}
\usepackage{algorithmic}
\begin{document}
\maketitle

\begin{abstract}
Most LLM agents remain reactive: they act only after an explicit instruction. A proactive agent must instead decide, before the user asks, both when to intervene (When-to-Assist) and what help to provide (What-to-Assist), and a mistimed intervention is itself disruptive. Existing methods reason directly from screen text, application histories, or retrieved episodes, and lack a situational representation that serves prediction and auditing at once. We introduce \methodfull (\method), a dictionary learner that represents desktop context as a normalized mixture over a few nameable \emph{intent prototypes}: recurring situations organized around a goal that persists over a short activity history. Prototype structure and names are learnable from unlabeled activity; given a labeled training fold, we attach per-prototype help rates and intent distributions, and may shape the dictionary with an optional When-label term. On ProAgentBench, the default $\lambda_{\mathrm{cal}}{=}0.3$ configuration injects high-weight prototypes and an activity-calibrated help score into a single LLM call, raising When accuracy from $67.3\%$ to \textbf{$88.4\%$}, ahead of six protocol-matched memory baselines. What-to-Assist relies mainly on the current context and still trails instance memories. Explicit prototypes therefore improve the When decision and make its base prior decomposable card by card.
\end{abstract}

\begin{links}
    \link{Code}{https://github.com/vizn-ava/SIMPL}
    \link{Appendix}{https://github.com/vizn-ava/SIMPL/blob/main/appendix/Appendix_AAAI27_46418.pdf}
\end{links}

\section{Introduction}
\label{sec:intro}

Large language model (LLM) agents plan, call tools, and retrieve knowledge with growing skill~\citep{plaat2025agentic,wang2025openhands,wang2025awm,yehudai2025agenteval}. Almost all of them are \emph{reactive}: they act only after the user issues an explicit instruction. This puts the burden on the user, who must spell out both the problem and what the agent should do. A harder, and more useful, setting is \emph{proactive assistance}, where the agent must decide on its own---before being asked---\emph{whether} to step in and \emph{what} help to give. Done well, a proactive agent offers timely help and saves the user the effort of asking; done poorly, it interrupts at the wrong moment and quickly becomes a nuisance.

The direction has drawn growing attention: a long interruptibility tradition in HCI shows that the cost and appropriateness of an intervention depend on the user's task state rather than the surface signal~\citep{fogarty2005predicting,iqbal2007disruption}; surveys chart when a proactive agent should take the initiative~\citep{deng2023proactive,deng2024humancentered}; and more recent LLM-based systems anticipate tasks from observed user activity~\citep{lu2025proactive}, with proactive information delivery studied specifically for knowledge work~\citep{bakhshizadeh2026pid}. %
\begin{figure}[h!]%
\centering%
\includegraphics[width=\columnwidth]{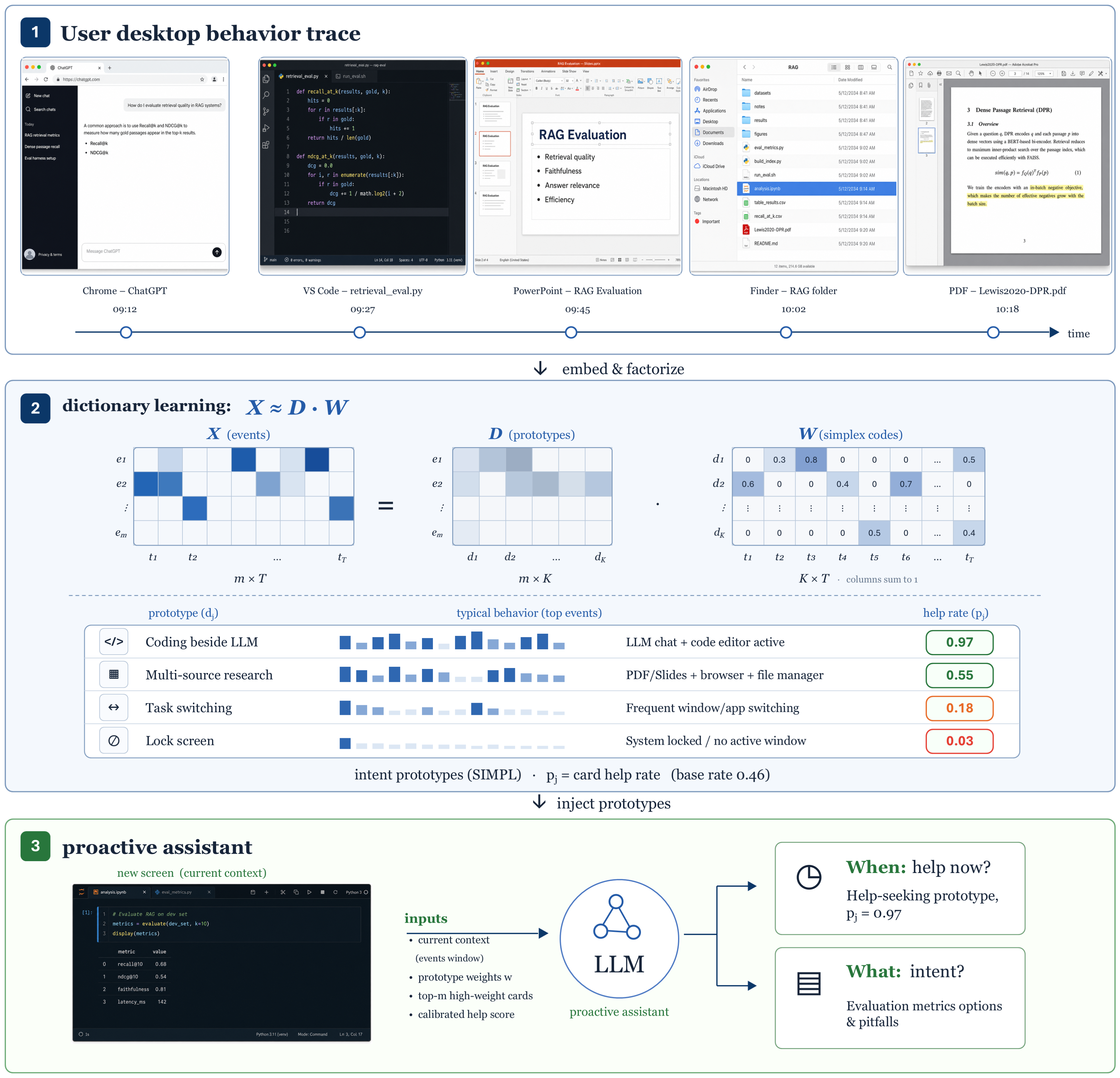}%
\caption{From behavior traces to proactive assistance. \method factorizes desktop behavior into nameable intent prototypes ($\mathbf{x}\approx D\mathbf{w}$). Cards carry help rates and intent hints; a few high-weight prototypes enter one LLM call for When/What.}%
\label{fig:pipeline}%
\end{figure}%
ProAgentBench~\citep{proagentbench} formalizes the problem on real desktop activity, decomposing proactive assistance into two coupled sub-problems---\emph{When-to-Assist} and \emph{What-to-Assist}---and evaluates a range of methods and LLMs on them. Proactive assistance on real desktops remains far from solved: under our matched protocol (Table~\ref{tab:main}), even a strong zero-shot LLM reaches only $67.3\%$ When accuracy and $46.1\%$ intent accuracy---well short of a usable proactive assistant. Why is performance so limited?

We argue the bottleneck is one of \emph{representation}. Existing proactive and memory-augmented assistants act directly on low-level evidence---raw screen text, application usage, or retrieved past snippets---and treat each event in isolation~\citep{lewis2020rag,packer2023memgpt,zhong2024memorybank}. Such evidence is either too coarse or too specific: an application identity lumps very different activities together, whereas a single retrieved snippet describes one past instance rather than the recurring pattern behind it. But the decision is inherently situational: the same ``a browser is in focus'' event invites help while debugging yet resists interruption during a meeting. In other words, When and What---the two sub-tasks---hinge on a shared judgment: \emph{the user's current intent}. Lacking an explicit, compact representation of that intent, each is solved from raw evidence and both stay weak.

Prior work shows that people spontaneously segment continuous activity into discrete events~\citep{zacks2007event,kurby2008segmentation}; we likewise find that behavior on a personal computer is not a stream of isolated events but a recombination of a few reusable situations. We call a situation that recurs in desktop activity and can be summarized by a single name an \emph{intent prototype}: it captures a goal that persists across a short activity history---reading a paper beside an LLM, or assembling a report before a deadline---and is not one of the benchmark's \emph{intent categories}. Building on this assumption, we recover prototypes with information-maximizing dictionary learning and exploit whatever When labels exist through one optional auxiliary term (\method, \S\ref{sec:method}). Zero out that term and prototype structure is learnable from unlabeled activity. Codes are dense simplex mixtures during training; they become sparse only at inference, where we keep the top-$k$ weights. The raw stream holds $28{,}528$ events from $17$ users; after removing the portion that overlaps benchmark test periods, $13{,}251$ events yield a hierarchy of $256$ fine prototypes under $16$ themes (Figure~\ref{fig:atlas}), each auto-named by an LLM. Help rates and intent distributions are not natural products of label-free mining: they are task attributes attached once a labeled training fold is available.

We then ask whether this representation is \emph{actionable}. For a new desktop context we show only a few \emph{high-weight} prototypes in the prompt rather than the full dictionary. Under a protocol matched to six recent memory methods, every method predicts When and What in one LLM call and differs only in the injected text block. The default $\lambda_{\mathrm{cal}}{=}0.3$ configuration raises When accuracy from $67.3\%$ to $88.4\%$, ahead of every protocol-matched memory baseline (Table~\ref{tab:main}); a separate cold-start analysis at $\lambda_{\mathrm{cal}}{=}0$ keeps a higher positive-class F1 as well. The auxiliary label head is discarded after training, and at run time the card help rates first form a decomposable base prior $\sum_j w_j p_j$, which is then combined with recent-activity features into the final calibrated score. The cards therefore explain how the prototype prior is composed, not the entire provenance of the final score. What-to-Assist relies mainly on the current context: prototype intent distributions offer only weak hints, and retrieval memories retain an advantage on the concrete help content.

\paragraph{Contributions.}
This paper proposes a prototype representation for proactive desktop assistance that mainly improves and explains \emph{when to intervene}, while keeping a controlled situational hint for what help to give.
(1)~\textbf{Situational prototypes as an interpretable representation.} We model desktop activity as a temporal mixture of a few nameable prototypes and mine them with a simplex-constrained dictionary learner (\method). Codes give each prototype's normalized contribution to the current representation, making ``which situation is the user in?'' an inspectable variable; prototype structure can be shaped by When labels or learned from an unlabeled activity stream of $28.5$k raw---about $13$k de-overlapped---events.
(2)~\textbf{Prototype priors improve When and make the base prior decomposable.} The same prototypes form a help base prior that can be checked card by card and a weak situational hint for What; under the matched protocol the default configuration moves When from $67.3\!\to\!88.4$ (best of six memory methods), while What still depends mainly on current context and concrete instances.
(3)~\textbf{Inspectable situational structure.} A user's trajectory decomposes into a small, inspectable set of named activity patterns, the When base prior can be attributed to specific prototypes, and the same representation yields cohort-level maps of help-seeking situations (Figure~\ref{fig:atlas}).

\section{Related Work}
\label{sec:related}

\paragraph{Proactive assistance.}
Beyond the interruptibility studies, surveys, and LLM-based systems cited in the introduction~\citep{fogarty2005predicting,iqbal2007disruption,deng2023proactive,deng2024humancentered,lu2025proactive,bakhshizadeh2026pid}, ContextAgent~\citep{yang2025contextagent} decides whether to intervene from multimodal streams sensed by wearable devices.
Most of this work targets conversational or task-completion settings.
ProAgentBench moves the question to the desktop, splitting proactive help from real desktop context into intervention-timing prediction and assistance-content generation~\citep{proagentbench}; the original paper calls the latter How-to-Assist, which we write as What-to-Assist throughout. We adopt its single-call prompt (\emph{paperd}) and report matched-protocol deltas rather than cross-paper accuracy contests.
The closest systems also represent ``context,'' but differ in its form and source. Traditional context-adaptive assistants, such as Companion-Systems~\citep{biundo2016companion} and situation analytics~\citep{chang2016situation}, rely on hand-authored situation models; LLM-based approaches such as ContextAgent first summarize a perceptual stream into continuous free-text context and user profiles, then reason end to end. Their proactivity score is likewise generated directly by the LLM and is thus hard to audit. We instead insert between evidence and decision a finite, nameable codebook of prototypes mined from behavior; given a labeled training fold we further estimate prototype-conditional help rates that form a decomposable When base prior, and use prototype intent distributions as a weak situational hint for What.

\paragraph{Sparse dictionary learning and SAEs.}
Parts-based factorization and SAEs extract features from neural or behavioral representations~\citep{ding2010seminmf,bricken2023monosemanticity,cunningham2024sparse,templeton2024scaling,rajamanoharan2024gated,gao2024topk,bussmann2025matryoshka,fel2025archetypal,chen2022dynamic,tang2023explainable}. Most emit unbounded codes. \method constrains codes to the probability simplex~\citep{beck2003mirror}, defers top-$k$ to inference, and supports an optional label term in one information-maximization objective~\citep{krause2010rim,grandvalet2005entropy} (Table~\ref{tab:sae}). Training sparse dictionaries against a downstream objective has precedent~\citep{braun2024identifying}.

\paragraph{Memory-augmented LLM agents.}
Retrieval memories store passages, profiles, or trajectories~\citep{lewis2020rag,zhong2024memorybank,park2023generative,zhao2024expel,gutierrez2024hipporag,wang2025awm}. We port five of these systems and add the benchmark's knowledge-graph (KG) memory~\citep{proagentbench}, giving six matched baselines. They store \emph{instances}; \method compresses recurring situations into a fixed prototype pool, mainly serving When.

\section{Method}
\label{sec:method}

\subsection{Problem Setup}
\label{sec:problem}
\paragraph{Input.}
We follow ProAgentBench's formalization~\citep{proagentbench}. At time $t$ the system observes a snapshot sequence $O_{1:t}=\{S_1,\dots,S_t\}$ with $S_i=(I_i,\tau_i,M_i)$, where $I_i$ is the screen image, $\tau_i$ the timestamp, and $M_i$ the application metadata (process name and window title); it may additionally access user metadata $U$, that user's past activity and earlier interactions. All evidence is cut off \emph{before} any assistant utterance. We do not consume the pixels $I_i$ directly: $(O_{1:t},U)$ is serialized into a text context $s$ and then embedded (\S\ref{sec:pipeline}), and every predictor below takes $s$ as input.

\paragraph{Task 1: When-to-Assist.}
Decide whether to intervene now, as binary classification
\begin{equation}
\hat y=f_{\mathrm{when}}(s)\in\{0,1\},
\end{equation}
where $y{=}1$ means the user needs AI assistance at that moment.

\paragraph{Task 2: What-to-Assist.}
When intervention is warranted, produce the assistance content, which we decompose into an intent category and a predicted query
\begin{equation}
(\hat i,\hat q)=f_{\mathrm{what}}(s),\qquad \hat i\in\mathcal I,\quad \hat q\in\mathcal V,
\end{equation}
where $\mathcal I$ holds the $16$ predefined intent categories and $\mathcal V$ is natural-language text. Here $\hat q$ predicts the question the user is \emph{about to put to the AI}, not the assistant's reply, and the field stays empty when $\hat y{=}0$. Both tasks are scored as in \S\ref{sec:setup}.

\paragraph{Annotation and visibility.}
Every evaluation sample carries a benchmark label $(y,i,q)$, where $q$ is the query the user actually issued; labels are derived automatically and spot-checked (Appendix~C). At inference $(y,i,q)$ are never visible, whereas earlier interactions already contained in $O_{1:t}$ are legitimate historical evidence. The benchmark's original pipeline is hierarchical and triggers its second stage only when When is positive; to stay strictly matched with the memory baselines, all methods here emit $\hat y$ and $(\hat i,\hat q)$ in the \emph{same} LLM call (\emph{paperd} protocol, \S\ref{sec:setup}).

\subsection{Overall Pipeline}
\label{sec:pipeline}
We split proactive assistance into three steps (Figure~\ref{fig:pipeline}) that depend on annotation to different degrees; Table~\ref{tab:config} lists the configuration behind each result.

\begin{table}[t]
\centering
\setlength{\tabcolsep}{2.4pt}
\footnotesize
\begin{tabular}{@{}llcl@{}}
\toprule
Codebook & Data & $\lambda_{\mathrm{cal}}$ & Results \\
\midrule
$K{=}64$ default & train fold & 0.3 & Tab.~\ref{tab:main}; Fig.~\ref{fig:mainviz} \\
$K{=}64$ label-free & train fold & 0 & Tabs.~\ref{tab:cards}, \ref{tab:main}; Figs.~\ref{fig:atlas}a--b, \ref{fig:lift}, \ref{fig:mainviz} \\
$K{=}64$ masked & masked train & 0, 0.3 & Tab.~\ref{tab:sae} \\
$16{\times}256$ tree & raw stream & 0 & Fig.~\ref{fig:atlas}c; transfer \\
\bottomrule
\end{tabular}
\caption{Configurations behind each result. Train fold: the 4195 benchmark training points; raw stream: the 13{,}251 de-overlapped events. Help rates, intent histograms, and calibrators always come from training data.}
\label{tab:config}
\end{table}

\textbf{(i) Prototype-structure learning} (no task labels unless $\lambda_{\mathrm{cal}}{>}0$). Serialize $s$ into text with a fixed template, encode it with \texttt{text-embedding-v3} and $\ell_2$-normalize to obtain $\mathbf{x}(s)\in\mathbb{R}^{1024}$ (template details in \S\ref{sec:setup}), then learn a dictionary $D$ and simplex codes $\mathbf{w}(s)$ on top of it. At $\lambda_{\mathrm{cal}}{=}0$ this step needs contexts only and therefore applies to unlabeled activity streams as well (\S\ref{sec:encoder}).

\textbf{(ii) Card construction and task annotation} (training-fold labels for task attributes only). Each prototype's support and auto-name depend only on contexts; given a labeled training fold we estimate help rates, intent distributions, and optional query exemplars, yielding readable cards (\S\ref{sec:cards}).

\textbf{(iii) Online inference} (calibrator fitted on the training fold; no test labels). For a new $s$, card help rates weighted by its prototype mixture form a base prior, which calibration turns into a help score; a few high-weight cards are then written into the same single-call prompt used by the baselines (\emph{paperd}, \S\ref{sec:setup}), and one LLM call emits $\hat y$ and $(\hat i,\hat q)$ jointly (\S\ref{sec:reuse}).

\subsection{\method: \methodfull}
\label{sec:encoder}
\paragraph{Simplex codes.}
Let $D\!\in\!\mathbb{R}^{1024\times K}$ be a dictionary with unit-norm columns.
The encoder maps $\mathbf{x}$ to $\mathbf{w}\!\in\!\Delta^{K-1}$, with $w_j\!\ge\!0$ and $\sum_j w_j{=}1$.
Using $A\!\in\!\mathbb{R}^{K\times1024}$ and $\mathbf{b}\!\in\!\mathbb{R}^{K}$ we set $\mathbf{w}^{(0)}=\mathrm{softmax}(A\mathbf{x}+\mathbf{b})$ and run $T$ exponential-gradient / mirror-descent steps:
\begin{align}
\mathbf{r}^{(t)} &= D\mathbf{w}^{(t)} - \mathbf{x}, \\
\mathbf{w}^{(t+1)} &\propto \mathbf{w}^{(t)}\odot\exp(-\eta D^{\top}\mathbf{r}^{(t)}),
\end{align}
followed by simplex renormalization after each step, with reconstruction $\widehat{\mathbf{x}}=D\mathbf{w}$.
These inner updates refine the code against the squared reconstruction residual, while the outer objective below jointly learns the dictionary, the initialization map, and the optional label structure.
Training applies no top-$k$, so that low-usage dictionary columns keep receiving gradient; only at \emph{inference} do we keep the $k$ largest weights and renormalize (encode algorithm in the linked Appendix~A).

\paragraph{Training objective.}
Collecting the trainable parameters as $\theta=(D,A,\mathbf{b},\mathbf{v},\alpha,\beta)$ and writing $\bar{\mathbf{w}}$ for the batch-mean code, we combine a direction-alignment reconstruction term with a regularized information-maximization objective, plus an optional label-coupling term on samples that carry a When label:
\begin{align}
\label{eq:obj}
\mathcal{L}_{\theta}
&=
\underbrace{\mathbb{E}\!\left[1-\langle\widehat{\mathbf{x}},\mathbf{x}\rangle\right]}_{\text{direction alignment}}
\;+\; \lambda_{\mathrm{ent}}\,\underbrace{\mathbb{E}\big[H(\mathbf{w})\big]}_{\text{per-sample certainty}} \nonumber\\
&\quad-\; \lambda_{\mathrm{div}}\,\underbrace{H(\bar{\mathbf{w}})}_{\text{codebook diversity}}
\;+\; \lambda_{\mathrm{cal}}\,\underbrace{\mathbb{E}\big[\mathrm{BCE}(\sigma(z),y)\big]}_{\text{label coupling}},
\end{align}
where $H(\mathbf{w})=-\sum_j w_j\log w_j$ and $z=\alpha(\mathbf{w}^{\top}\mathbf{v})+\beta$; the vector $\mathbf{v}\in\mathbb{R}^{K}$ and the scalars $\alpha,\beta$ form a training-time read-out head.
Because $\mathbf{x}$ is unit-normalized while $\widehat{\mathbf{x}}$ is not renormalized ($\|\widehat{\mathbf{x}}\|\le1$ as a convex combination of unit columns), the first term is a dot product that depends on both the direction and the norm of $\widehat{\mathbf{x}}$; ``direction alignment'' is shorthand for it, not a strict cosine distance.

The two entropy terms constitute regularized information maximization~\citep{linsker1988self,krause2010rim,bell1995infomax,hu2017imsat}: lowering $\mathbb{E}[H(\mathbf{w})]$ concentrates the assignment of an individual context~\citep{grandvalet2005entropy}, while raising $H(\bar{\mathbf{w}})$ prevents a few prototypes from monopolizing all samples. The entropy here controls assignment certainty rather than producing zeros directly; sparsity comes from the inference-time top-$k$, and an explicit sparsity surrogate would instead call for a log-sum penalty~\citep{candes2008reweighted}. Dictionary columns are initialized from random training embeddings; before each Adam update we remove the radial component of each column's gradient, and after the update we renormalize the columns onto the unit sphere.

\paragraph{Label-free scope.}
With $\lambda_{\mathrm{cal}}{=}0$, structure, codes, supports, and names use no When label; help rates and intent attributes still need a labeled fold. The read-out $(\mathbf{v},\alpha,\beta)$ is discarded after training.

\paragraph{Design rationale.}
Where SAE activations are unbounded, simplex codes make $\mathbf{x}\approx\sum_j w_j d_j$ a convex combination and turn help rates into a composable prior $\sum_j w_j p_j$. Unlike archetypal analysis~\citep{cutler1994archetypal}, atoms need not lie in the data convex hull; interpretability comes from the fixed named pool and cards. Formal SAE contrasts are in Appendices~B and~G.

\subsection{Card Annotation and Hierarchical Organization}
\label{sec:cards}
After training we aggregate samples with inference-time top-$k$ codes. Each card stores support, an LLM auto-name from high-weight contexts, and---when labels exist---a shrunk help rate $p_j=\big(\sum_s w_j(s)\,y_s+\kappa\bar p\big)/(u_j+\kappa)$ over training samples $s$, where $u_j=\sum_s w_j(s)$ is the card's soft support, $\bar p$ the training base rate, and $\kappa{=}5$ a pseudo-count; a card also stores a When-positive intent histogram and optional query exemplars. Names describe label-free structure; task attributes use the training fold only.

\paragraph{Hierarchical organization.}
A separate $16{\times}256$ theme$\to$prototype tree mined from the raw stream (label-free) is used for browsing and transfer analyses (Appendix~F); it is not the $K{=}64$ decoder of the main table.

\subsection{Reusing High-Weight Prototypes in the Prompt}
\label{sec:reuse}
\paragraph{The full inference chain.}
For a new context $s$ the system first obtains the top-$k$ normalized code $\mathbf{w}^{(k)}$. When cards carry help rates, the prototype-level base prior is
\begin{equation}
\label{eq:pmix}
p_{\mathrm{mix}}=\sum_{j:\,w_j^{(k)}>0} w_j^{(k)}\,p_j .
\end{equation}
The main configuration then applies a logistic calibrator on $[\mathrm{logit}(p_{\mathrm{mix}}),\log(1+|h|),\log(1+\sum_{e\in h}\Delta t_e^{-1.5})]$ (history length and recency) to obtain the final help score $p$; $h$ is the set of activity events in the five minutes before the decision point and $\Delta t_e$ the time in seconds since event $e$ began. At most $m{=}3$ prototypes with $w_j\ge\tau{=}0.08$ enter the prompt with their names and weights, followed by the single calibrated score $p$ (not the card-level $p_j$); displayed weights are not re-normalized over the top-$m$.

\paragraph{When / What channels.}
If $p{<}0.4$ the prompt asks for Yes only under clear on-screen need; otherwise $p$ is a reference score for the LLM to weigh against the screen. Intent distributions enter as weak hints under \emph{grounded-intent} (never forcing a prototype's top-1); optional query exemplars appear only when $p{>}0.5$. Prototypes carry situation identity and the When prior; What is driven by current context (\S\ref{sec:results}).

\paragraph{Worked prompt.}
For a real test point, the block inserted between the rendered context and the task instruction reads (abridged, translated; ``archetype'' means prototype; verbatim prompts in Appendix~D): ``Current context is a mixture of archetypes: [Discussing RL-paper technical details with Gemini] (82\%), [Preparing and revising slides across multiple applications] (10\%). If assistance is needed, likely intents: knowledge Q\&A 65\%, summarization 17\%, coding 15\%. Prior: calibrated P(needs help) $\approx$ 86\% for this context mixture. [\dots] Treat the When prior as a calibrated reference; weigh it against the screen.''

\section{Experiments}
\label{sec:exp}

We ask three questions: (i)~are mined prototypes nameable (\S\ref{sec:findings}); (ii)~how does the simplex codebook compare with SAE families offline (\S\ref{sec:offline}); (iii)~are prototypes actionable for When/What (\S\ref{sec:results}). Table~\ref{tab:config} maps results to configurations.

\subsection{Setup}
\label{sec:setup}

\paragraph{Serialization and data.}
Contexts use a fixed template over application, window, screen summary, and recent activity (raw stream omits screen summaries). Raw stream: $28{,}528$ events / $17$ users ($13{,}251$ after removing benchmark test-period overlap). Benchmark: ProAgentBench $6000$ samples / $14$ users~\citep{proagentbench}; per-user temporal $70/30$ ($4195/1805$), so results measure temporal generalization within a known user cohort. LOUO rotates five held-out users (Appendix~L).

\paragraph{Models and protocol.}
\texttt{qwen3-max}~\citep{qwen3technical} under \emph{paperd} (single-call When+What). Matched baselines differ only in the injected block; ours uses \emph{grounded-intent}.

\paragraph{Metrics.}
When: Acc / P / R / F1. What: Intent Acc (accuracy of $\hat i$) and SemSim (embedding cosine of $\hat q$ and the gold query) over the 879 test positives with a gold query; an unparsable intent counts as wrong and a missing query (e.g., after No) scores 0. Significance: McNemar on When Acc~\citep{mcnemar1947note}.

\paragraph{Main setting.}
Unless noted, $K{=}64$, $k{=}6$, $T{=}6$, $\eta{=}1$, $\lambda_{\mathrm{cal}}{=}0.3$, prompt top-$m{=}3$ with $\tau{=}0.08$. Full hyperparameters, name--prototype matching protocol, and secondary-model checks are in Appendices~A, D, and~L.

\subsection{What the Codebook Contains}
\label{sec:findings}

\begin{figure*}[t]
\centering
\includegraphics[width=0.97\linewidth]{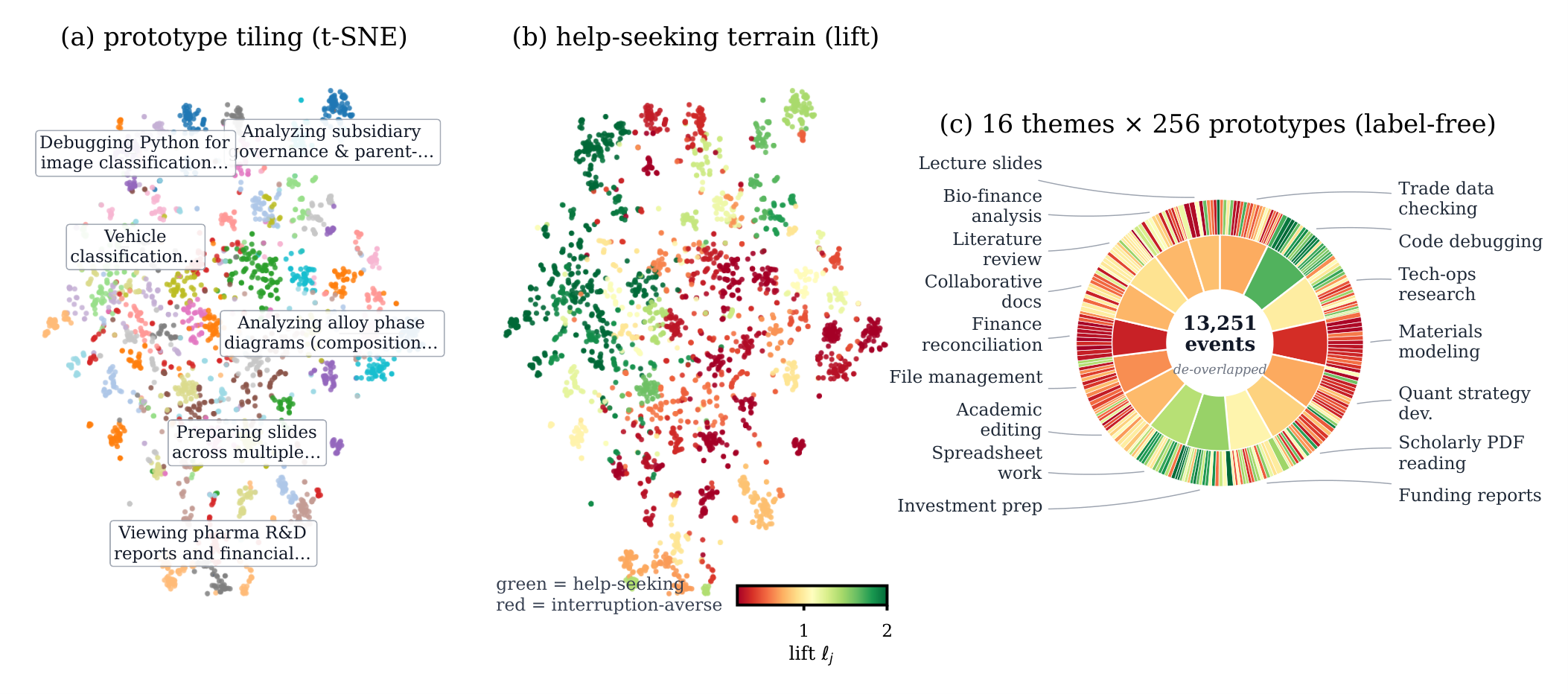}
\caption{Prototype structure learned by \method. (a)--(b): $K{=}64$ dictionary at $\lambda_{\mathrm{cal}}{=}0$ on the ProAgentBench training fold. (a)~t-SNE of 3000 contexts by top-1 prototype; (b)~same points colored by post-hoc help-rate lift $p_j/\bar p$ (green $=$ help-seeking, red $=$ interruption-averse). (c)~Hierarchical codebook on the raw stream: 16 themes organizing 256 fine prototypes (trained on $13{,}251$ de-overlapped records).}
\label{fig:atlas}
\end{figure*}

At $\lambda_{\mathrm{cal}}{=}0$, mined cards form a continuous stratification from help-seeking to interruption-averse situations (Table~\ref{tab:cards}). Names are auto-generated from highest-weight contexts and should be read as summaries of activity situations, not a hand taxonomy. Figure~\ref{fig:atlas} shows the $K{=}64$ codebook on ProAgentBench alongside the raw-stream $16{\times}256$ hierarchy.

\begin{table}[t]
\centering
\setlength{\tabcolsep}{3pt}
\footnotesize
\begin{tabular}{lp{6.6cm}}
\toprule
ID & Auto-generated name (abbrev.) \\
\midrule
\multicolumn{2}{l}{\emph{Representative higher-help-rate situations}} \\
48 & Gemini coding / debugging for image classification \\
23 & Editing finance docs in Word with Gemini support \\
55 & AI polishing of academic or official writing \\
57 & Analyzing satellite industry firms with Gemini \\
\midrule
\multicolumn{2}{l}{\emph{Representative lower-help-rate situations}} \\
02 & Multi-application OS task switching \\
28 & Online meeting with annotation/collaboration tools \\
44 & Lock-screen unlock and brief session resume \\
11 & File-explorer browsing / organizing data files \\
\bottomrule
\end{tabular}
\caption{Example prototype cards (auto-named), selected from the two ends of the help-rate ranking.}
\label{tab:cards}
\end{table}

\begin{figure}[t]
\centering
\includegraphics[width=0.72\columnwidth]{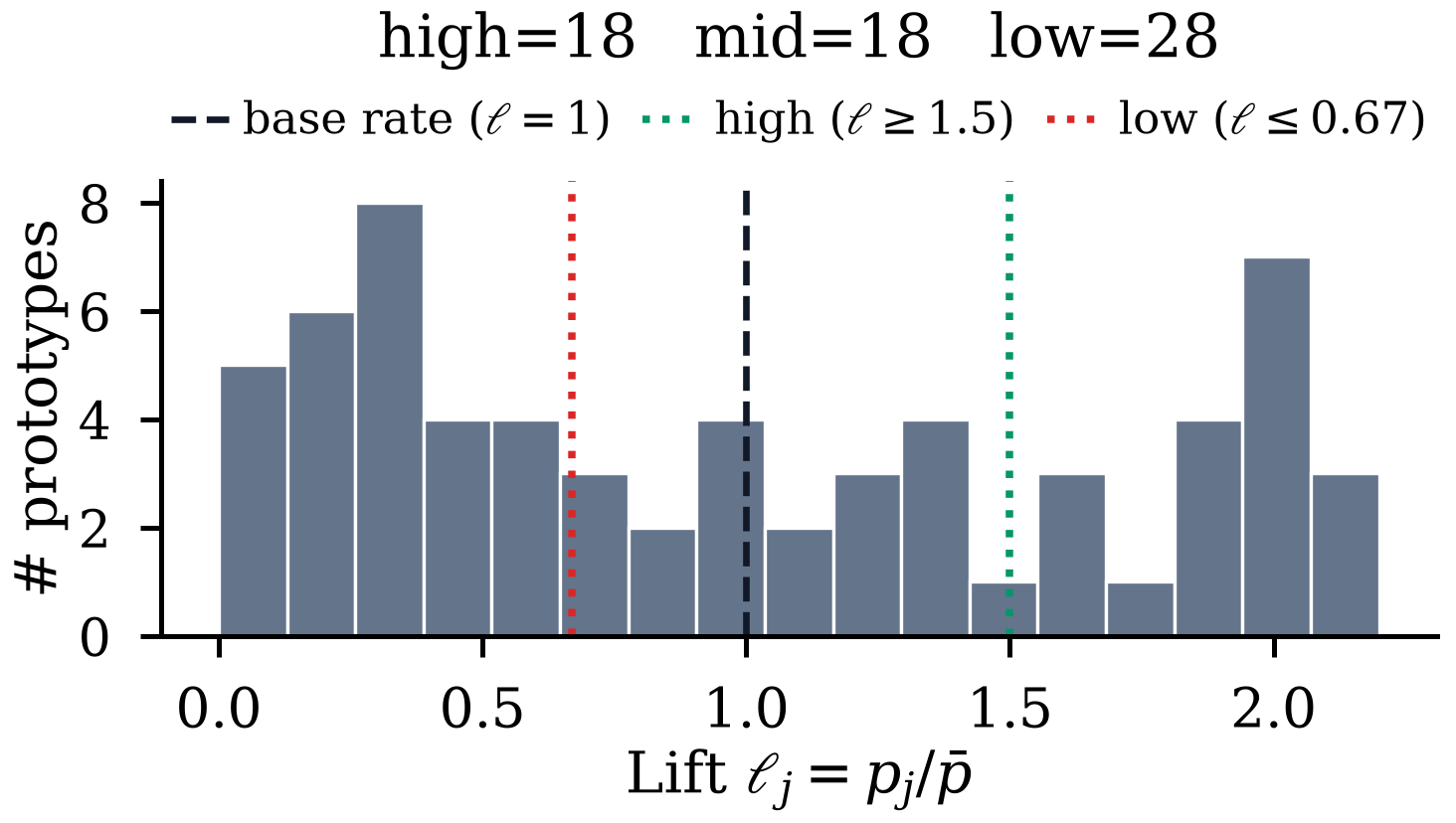}
\caption{Lift $\ell_j=p_j/\bar p$ over the $K{=}64$ codebook: a continuous spectrum, not a binary AI vs.\ non-AI cut.}
\label{fig:lift}
\end{figure}

\paragraph{Qualitative themes.}
Higher-help-rate situations include LLM-assisted coding, multi-source browser research, and AI-supported document editing, where users often welcome a suggestion. Lower-help-rate situations include task switching, file browsing, shell use, meetings, and lock screens, where interruption is usually unwelcome. Sorted by post-hoc lift $\ell_j=p_j/\bar p$ (training-fold help rate relative to $\bar p\!\approx\!0.46$), the 64 cards form a continuous spectrum rather than a binary AI/non-AI split (Figure~\ref{fig:lift}): mass appears on both help-seeking ($\ell_j{>}1.5$) and interruption-averse ($\ell_j{<}0.5$) sides, and extreme cards span a roughly $35{\times}$ range.

\paragraph{Are names and prototypes trustworthy?}
\emph{Name--prototype matching:} an independent stronger judge, shown only \emph{held-out} member contexts (weight ranks 7--12), selects the corresponding prototype's frozen name from four candidates on 62/64 cards (96.9\%; chance 25\%)---names describe the neighborhood, not just the naming samples. \emph{Not an app re-labeling:} top-1 assignments align only partially with the 80 focused-app labels (NMI 0.55), and the app-only prior is far weaker for When (Table~\ref{tab:sae}).

\subsection{How \method{} Compares to SAE Families}
\label{sec:offline}

\begin{table}[t]
\centering
\setlength{\tabcolsep}{2.8pt}
\footnotesize
\begin{tabular}{@{}lcccc@{}}
\toprule
Method & AUC & Acc@0.5 & \#alive & CB \\
\midrule
\multicolumn{5}{@{}l}{\emph{No labels in dictionary training}}\\
\textbf{\method} ($\lambda_{\mathrm{cal}}{=}0$) & 0.832 & 75.6 & \textbf{64} & \cmark \\
ReLU-SAE & 0.889 & 73.7$^\dagger$ & \textbf{64} & \xmark \\
TopK-SAE & 0.839 & 65.0$^\dagger$ & 7 & \xmark \\
Gated-SAE & 0.882 & 41.0$^\dagger$ & 17 & \xmark \\
Semi-NMF~\citeyearpar{ding2010seminmf} & 0.909 & 41.0$^\dagger$ & \textbf{64} & \xmark \\
\midrule
\multicolumn{5}{@{}l}{\emph{With training-split When labels}}\\
\textbf{\method} ($\lambda_{\mathrm{cal}}{=}0.3$) & 0.904 & 83.4 & \textbf{64} & \cmark \\
dense probe & 0.945 & 88.0 & --- & \xmark \\
app-only prior & 0.738 & 67.9 & --- & \xmark \\
\bottomrule
\end{tabular}
\caption{Offline mining under the strict-masked protocol (AI keywords deleted; temporal 70/30; no LLM). $^\dagger$ needs Platt. Codebook \cmark{}: alive, high top-3, usable at $0.5$. Full zoo in Appendix~G.}
\label{tab:sae}
\end{table}

Table~\ref{tab:sae} isolates encoders under matched embeddings and the strict-masked protocol. Among label-free dictionaries, \textbf{only \methodzero{} passes all codebook criteria}; SAE families collapse, stay dense, or need Platt scaling. The table compares codebook form, not predictive accuracy: label-free \method has the lowest AUC ($0.832$). Turning on $\lambda_{\mathrm{cal}}{=}0.3$ reaches $0.904$ AUC / $83.4$ Acc while keeping a qualifying codebook; the structure-free probe is higher ($0.945$) but yields no atoms, so $0.904$ versus $0.945$ is the price of an inspectable $K$-card representation.

\paragraph{Mining is corpus-level.}
With $\lambda_{\mathrm{cal}}{=}0$ on $13{,}251$ de-overlapped raw events every prototype stays alive; a $K{=}256$ hierarchy under $16$ themes transfers competitively to the benchmark (Appendix~F).

\subsection{Are Mined Prototypes Actionable?}
\label{sec:results}

We treat proactive assistance as an \emph{extrinsic} test of the mined codebook: if prototypes only renamed apps or AI-recency, \method would not beat the matched baselines.

\begin{figure*}[t]
\centering
\includegraphics[height=1.38in]{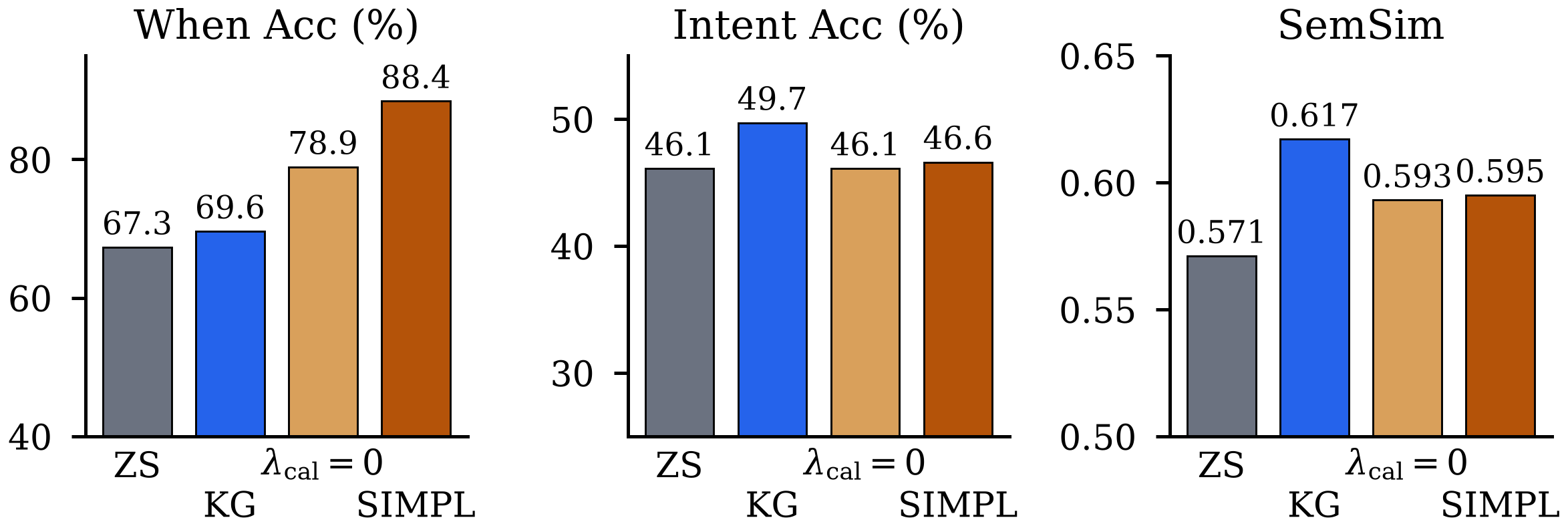}\hfill
\includegraphics[height=1.38in]{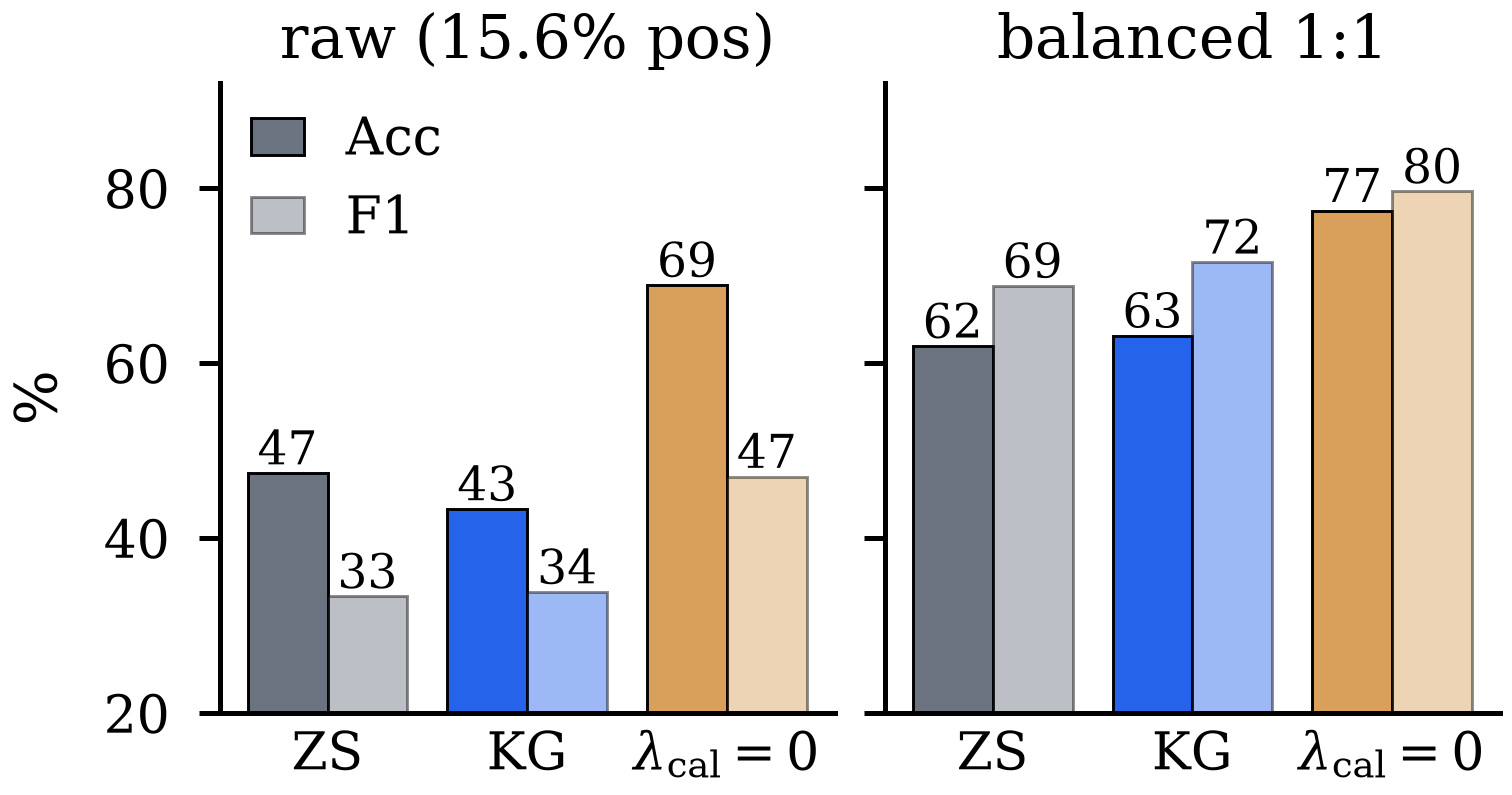}
\caption{Left: When Acc, Intent Acc, and SemSim (ZS / KG / \methodzero{} / \method). Right: cold-start Acc \& F1 with no AI in recent history, on the raw slice (15.6\% positive, where always-No scores 84.4 Acc) and a balanced 1:1 re-evaluation.}
\label{fig:mainviz}
\end{figure*}

\begin{table}[t]
\centering
\setlength{\tabcolsep}{3pt}
\footnotesize
\begin{tabular}{lcccccc}
\toprule
Method & Acc & P & R & F1 & Intent & SemSim \\
\midrule
Zero-shot & 67.3 & 67.6 & 85.8 & 75.6 & 46.1 & 0.571 \\
\midrule
GenAgents~\citeyearpar{park2023generative} & 67.8 & 65.9 & 94.2 & 77.5 & 47.8 & \underline{0.629} \\
AWM~\citeyearpar{wang2025awm} & 69.1 & 68.5 & 88.2 & 77.1 & 47.8 & 0.586 \\
KG Memory~\citeyearpar{proagentbench} & 69.6 & 67.3 & 94.2 & 78.5 & \underline{49.7} & 0.617 \\
MemoryBank~\citeyearpar{zhong2024memorybank} & 74.7 & 71.6 & \underline{94.6} & 81.6 & 47.2 & 0.626 \\
HippoRAG~\citeyearpar{gutierrez2024hipporag} & 79.8 & 77.2 & 93.4 & 84.5 & 48.6 & \underline{0.629} \\
ExpeL~\citeyearpar{zhao2024expel} & \underline{82.7} & \underline{79.1} & \textbf{95.9} & \underline{86.7} & \textbf{50.6} & \textbf{0.656} \\
\midrule
\textbf{\method} (ours) & \textbf{88.4} & \textbf{88.1} & 92.9 & \textbf{90.4} & 46.6 & 0.595 \\
\quad $\lambda_{\mathrm{cal}}{=}0$ & 78.9 & 78.6 & 88.5 & 83.2 & 46.1 & 0.593 \\
\bottomrule
\end{tabular}
\caption{Main results (temporal 70/30, \texttt{qwen3-max}, $n{=}1805$): \emph{identical} single-call protocol and training split; only the injected block differs. \method: \emph{grounded-intent}, $\lambda_{\mathrm{cal}}{=}0.3$; indented: label-free dictionary (cards, calibrator from the training fold). Best \textbf{bold}, runner-up \underline{underlined}.}
\label{tab:main}
\end{table}

\paragraph{The codebook leads all six baselines.}
Table~\ref{tab:main} compares the codebook with six memory methods under the \emph{same} single LLM call; only the injected block differs. \textbf{\method} leads at \textbf{88.4\%} When Acc / \textbf{90.4} F1---$+21.1$ over zero-shot and $+5.7$ over ExpeL (McNemar $p{<}10^{-6}$)---without fine-tuning. A user-clustered bootstrap over the 14 users confirms the gain over HippoRAG ($+8.6$ $[+2.5,+17.3]$) but not over ExpeL ($+5.8$ unrounded, $[-0.4,+14.8]$; 7 users better, 4 tied, 3 worse): the ExpeL margin is not robust at the user level. With $\lambda_{\mathrm{cal}}{=}0$ (label-free encoder; cards and calibrator still estimated on the training fold) Acc is $78.9$, above KG ($69.6$) and MemoryBank ($74.7$), and close to HippoRAG ($79.8$). On \textbf{What} the ordering flips: retrieval memories that surface concrete past queries (ExpeL $0.656$, HippoRAG/GenAgents $0.629$) beat both \method settings ($\approx0.59$), so prototypes are better suited as a When representation while What depends more on concrete instances.

\paragraph{The codebook, not the scorer, is the product.}
Swapping the prior under the identical prompt channel---a collapsed same-embedding TopK-SAE ($86.2$ Acc) or a kNN-driven hybrid that keeps \method's named cards ($82.1$ Acc / $86.2$ F1)---stays below the default codebook prior ($88.4$). Both swapped priors are label-free yet beat the $\lambda_{\mathrm{cal}}{=}0$ codebook ($78.9$), so the margin comes from the label term, not the codebook form. A structure-free dense probe is a different matter: in a re-run on \texttt{qwen3.7-max-2026-06-08} (the \texttt{qwen3-max} snapshot was retired; same protocol and test points), its score injected through the same channel gives $90.0$ Acc / $91.7$ F1 versus $87.8$ / $89.7$ for full \method ($p{=}0.005$). The probe is stronger but opaque; the cards add decomposability, not accuracy. The LLM still weighs screen evidence and generates What; deployments can decouple the score source from the named cards, which TopK/kNN cannot supply.

\paragraph{Robustness and cold start.}
Injection ablations, $K{\in}\{16,32,64,128\}$, and secondary models/CoT preserve a positive When margin; in leave-one-user-out, one of five held-out users regresses (see Limitations). Without recent AI traces (Figure~\ref{fig:mainviz}, right), zero-shot drops to $47.4$ Acc / $33.3$ F1 and KG to $43.3$ / $33.8$, while \methodzero{} reaches $68.9$ / $47.0$. Only $15.6\%$ of this slice is positive, so always-No scores $84.4$ Acc; the evidence is the positive-class F1 and a $1{:}1$ balanced re-evaluation ($77.4{\pm}1.5$ Acc / $79.6$ F1 vs.\ ZS $61.9$ / $68.8$), not raw accuracy. Forcing top-1 intent preserves When but crashes Intent Acc to $29.2$, confirming \emph{grounded-intent}. Gains concentrate on ``busy but not obviously stuck'' screens where app priors are coarse (e.g., coding beside an AI pane); errors cluster on ambiguous mid-help-rate reading/editing and rare apps.

\paragraph{Illustrative catches and saves.}
On held-out test points the mechanism is visible case by case (transcripts in Appendix~I). A mid-session paper study beside an LLM pane looks ``just reading'' to zero-shot, yet maps to a high-$p_j$ discussion prototype and correctly triggers follow-up help; conversely, sustained slide editing after a Q\&A burst maps to a near-zero lift production card and correctly suppresses interruption that zero-shot would fire. Identical apps can therefore receive opposite decisions when the mixture code separates drafting-beside-guidance from reviewing-a-finished-draft---exactly the ambiguity an app-level prior cannot resolve.

\section{Conclusion and Limitations}
\label{sec:conc}
\method organizes desktop activity into a named prototype codebook whose simplex codes give a readable situational mixture. On a labeled training fold, prototype help rates form a When base prior that can be decomposed card by card and combined with recent-activity features into the final calibrated score; the default configuration attains the best When result among six protocol-matched memory methods. Prototypes mainly improve intervention timing; concrete What-to-Assist content still depends on current context or instance retrieval. The atlas, lift spectrum, and matched-protocol gains together show that sparse intent prototypes are a practical middle ground between coarse app symbols and opaque retrieved episodes.

\paragraph{Limitations.}
\emph{Label dependence:} switching off dictionary label coupling costs $9.5$ points ($88.4\!\to\!78.9$), yet that $78.9$ still builds cards and a calibrator from training-fold labels. With no labels at all one can learn structure and names but not the help rates, intent attributes, and calibrated proactive scores evaluated here. \emph{Single cohort:} all users come from one benchmark cohort, so results establish temporal generalization within a known cohort; cross-setting evaluation is incomplete. \emph{Cross-user transfer:} one of five LOUO users falls below zero-shot ($58.7$ vs.\ $63.8$ Acc, n.s.) until a hybrid prior restores it ($80.5$; Appendix~L). \emph{What:} ExpeL remains stronger on Intent/SemSim; prototypes alone are a weak substitute for concrete query exemplars. \emph{Naming:} a graded audit marks $11$ of $64$ cards over-specific (Appendix~E), so a name summarizes a class of situations rather than defining it. \emph{Human evaluation:} no user study yet tests whether people can understand or correct decisions from the cards (protocol in Appendix~M). \emph{Deployment:} remote embedding/LLM calls and untested on-device substitutes leave open questions about latency and privacy under fully local inference.

\section*{Ethical Statement}
Desktop activity---application names, window titles, and screen summaries---is intrinsically sensitive, and a prototype codebook is by construction a readable summary of what a person does at their computer. The corpus is a privacy-processed collection from $17$ consenting volunteers, $14$ of whom contribute the benchmark pool~\citep{proagentbench}. The released appendix and forthcoming code contain aggregated prototype cards and privacy-edited excerpts rather than raw screenshots; we do not release raw window streams or screen pixels. Our experiments call remote text-embedding and LLM services, so serialized context may leave the local machine; a fully local deployment would substitute on-device models and keep cards and calibrator local, which we have not evaluated. The same readability that enables audit also enables workplace monitoring if the codebook is operated without consent or transparency. We therefore regard per-user opt-in, minimized uploaded fields, purpose limitation, retention limits, and local-first storage as preconditions for any deployment beyond research use. We treat the codebook as an inspectable artifact that users and institutions should be able to audit---including disabling specific high-help-rate cards---before enabling proactive intervention, and we discourage using mined prototypes for employer surveillance or performance scoring. Where institutional IT policies require logging, research-consent streams should be separated from workplace telemetry. Dual use is concrete: a card that names ``editing finance documents beside an LLM'' is useful for timing help, but the same label could be misused to score workers. Mitigation must be product-level---revocable consent, a visible log of which prototypes fired, and default-off for cards whose members include sensitive apps (mail, messaging, health, finance). These constraints are part of the method's claim to interpretability, not an afterthought. In short, a proactive agent that can name the situations it acts on should also make those situations visible and controllable to the person being assisted; without that control, the gains in When accuracy are not worth the privacy cost.

\section*{Acknowledgments}
We thank the volunteers who consented to contribute their desktop activity, including the ProAgentBench participants. We also thank the anonymous reviewers for their constructive feedback.

\bibliography{refs}
\clearpage
\appendix
\newcommand{\promptbox}[1]{\begin{quote}\small\ttfamily #1\end{quote}}
\newcommand{\redact}[1]{$\langle$\textit{#1}$\rangle$}

\section{Reproducibility: Model and Training Details}
\label{app:repro}

\paragraph{\method architecture.}
The encoder performs $T{=}6$ unrolled exponentiated-gradient (entropy mirror-descent) steps with step size $\eta{=}1$, initialized from a learned linear-softmax projection; codes therefore live on the probability simplex at \emph{every} step, not only after a final projection. Dictionary columns are constrained to the unit sphere (oblique manifold): gradients are projected onto the tangent space before each Adam step and columns are re-normalized afterwards. The dictionary is initialized from random training samples. Top-$k$ sparsification is applied \emph{only at inference}; training uses dense simplex codes, which avoids the premature dead-atom collapse that plagues train-time top-$k$ (Table~\ref{tab:app_offline}). The auxiliary label read-out of Eq.~\eqref{eq:obj} is a rank-one map $z=\alpha(\mathbf{w}^\top\mathbf{v})+\beta$ on the dense code, trained jointly and then dropped: it adds $K{+}2$ parameters, touches neither the encoder unroll nor the dictionary geometry, and is absent from every released inference path.

\begin{table}[h]
\centering\small
\caption{Complete \method hyperparameters. One fixed configuration is used for \emph{all} experiments in the paper---the 6k benchmark, the de-overlapped raw stream (13{,}251 events), every $K$, every LOUO rotation, and the masked-retrain control---without per-benchmark tuning. The only knob that varies is $\lambda_{\mathrm{cal}}$, which is $0.3$ for the main benchmark result and $0$ wherever labels are absent or deliberately withheld.}
\label{tab:app_hyper}
\begin{tabular}{@{}ll@{}}
\toprule
Input dim.\ $d$ / prototypes $K$ & 1024 / 64 (16--256 scans) \\
Top-$k$ (infer.) / EG steps $T$ / $\eta$ & 6 / 6 / 1.0 \\
Reconstruction loss & $1-\langle\hat{\mathbf{x}},\mathbf{x}\rangle$ (Eq.~\eqref{eq:obj}) \\
Code entropy weight $\lambda_{\mathrm{ent}}$ & $10^{-3}$ \\
Usage diversity weight $\lambda_{\mathrm{div}}$ & $0.05$ \\
Label coupling weight $\lambda_{\mathrm{cal}}$ & $0.3$ ($0$ where no labels) \\
Auxiliary head $(\mathbf{v},\alpha,\beta)$ & $K{+}2$ params, training only \\
Optim.\ / lr / batch / epochs & Adam / $2{\times}10^{-3}$ / 256 / 300 \\
Seed & 0 \\
Embeddings (L2-normalized) & \texttt{text-embedding-v3} \\
\bottomrule
\end{tabular}
\end{table}

\paragraph{Context serialization.}
Each decision point is serialized as \texttt{App / Window / Screen summary / Recent activity} before embedding, e.g.\ (translated, abbreviated):
\promptbox{App: chrome.exe\\
Window: Google Gemini - Google Chrome\\
Screen: [user asks Gemini about CLIP training] | [23:58:28] [dialogue about Transformer training code; VS Code pane with draft.py; SSH timeout in terminal] \dots\\
Recent activity:\\
- [23:49:01] app=chrome.exe | title=Google Gemini | duration=296s | [multimodal chat]\\
- [23:54:07] app=chrome.exe | title=Google Gemini | duration=24s | [VLM training discussion] \dots}
The raw stream uses the reduced template (App + Window + recent activity, no screen summaries; \S\ref{sec:setup}) so that one recipe covers both corpora.

\paragraph{Splits and leakage safeguards.}
(i)~\emph{Temporal 70/30}: per-user chronological, so every test point is strictly in each user's future. (ii)~\emph{Cold start}: no \texttt{llm\_usage} event in the last 5 history events. (iii)~\emph{Masked retrain}: AI-related keywords are removed from all text fields before re-embedding and re-training; downstream Acc stays at 78.1 (Table~\ref{tab:ablate}). (iv)~\emph{Raw-stream mining}: raw events of benchmark users falling inside their test windows are excluded before training. (v)~\emph{LOUO}: the held-out user is excluded from mining, naming, and calibration alike.

\paragraph{When calibrator.}
A 3-feature logistic model fit on training folds only: the logit of the prototype-mixture prior $p_{\mathrm{mix}}=\mathbf{w}^\top\mathbf{p}$, log history length $\log(1{+}|H|)$, and a power-law recency mass $\log(1{+}\sum_{e\in H}\Delta t_e^{-1.5})$. Both auxiliary features are \emph{content-agnostic timing statistics}; no AI-recency indicator or app identity enters the calibrator, so the cold-start gains in Figure~\ref{fig:cold} cannot come from a hidden session-continuation shortcut.

\begin{algorithm}[t]
\caption{\method training and inference}
\label{alg:simpl-train}
\begin{algorithmic}[1]
\REQUIRE embeddings $X\in\mathbb{R}^{N\times d}$ (L2-normalized), When labels $y$ (optional), prototypes $K$, EG steps $T$, step size $\eta$, weights $\lambda_{\mathrm{ent}},\lambda_{\mathrm{div}},\lambda_{\mathrm{cal}}$, inference sparsity $k$
\STATE initialize columns of $D\in\mathbb{R}^{d\times K}$ from random training samples (unit norm); initialize linear warm-start $(A,\mathbf{b})$ and head $(\mathbf{v},\alpha,\beta)$
\FOR{each minibatch $\{\mathbf{x}_i\}$}
  \STATE $\mathbf{w}\leftarrow\mathrm{softmax}(A\mathbf{x}+\mathbf{b})$ \COMMENT{learned warm start on $\Delta_{K-1}$}
  \FOR{$t=1..T$}
    \STATE $\mathbf{g}\leftarrow D^\top(D\mathbf{w}-\mathbf{x})$ \COMMENT{reconstruction gradient}
    \STATE $\mathbf{w}\leftarrow\mathbf{w}\odot e^{-\eta\mathbf{g}}$;\quad $\mathbf{w}\leftarrow\mathbf{w}/\textstyle\sum_j w_j$ \COMMENT{EG / mirror step}
  \ENDFOR
  \STATE $\mathcal{L}\leftarrow\overline{1-\langle D\mathbf{w},\mathbf{x}\rangle}
      +\lambda_{\mathrm{ent}}\overline{H(\mathbf{w})}
      -\lambda_{\mathrm{div}}H(\bar{\mathbf{w}})$ \COMMENT{$\bar{\mathbf{w}}$ = batch mean code}
  \IF{$\lambda_{\mathrm{cal}}>0$ \textbf{and} the batch is labeled}
    \STATE $z\leftarrow \alpha(\mathbf{w}^\top\mathbf{v})+\beta$;\quad
      $\mathcal{L}\leftarrow\mathcal{L}+\lambda_{\mathrm{cal}}\overline{\mathrm{BCE}(\sigma(z),y)}$
  \ENDIF
  \STATE backprop through all $T$ steps; remove radial component of $\nabla_D\mathcal{L}$; Adam step; re-normalize columns of $D$
\ENDFOR
\STATE discard $(\mathbf{v},\alpha,\beta)$ \COMMENT{the head never scores at inference}
\STATE \textbf{Inference:} run encoder, keep top-$k$ entries of $\mathbf{w}$, re-normalize to the simplex; \textbf{no} top-$k$ during training
\end{algorithmic}
\end{algorithm}

\section{The Mirror-Descent Encoder: Derivation and Properties}
\label{app:mirror}

\paragraph{Setup.}
Given a unit-norm context embedding $\mathbf{x}\in\mathbb{S}^{d-1}$ and dictionary $D=[\mathbf{d}_1,\dots,\mathbf{d}_K]$ with unit-norm columns, the encoder approximately solves
\begin{equation}
\min_{\mathbf{w}\in\Delta_{K-1}}\; f(\mathbf{w})=\tfrac{1}{2}\lVert D\mathbf{w}-\mathbf{x}\rVert_2^2 ,
\end{equation}
i.e., it explains the current screen as a \emph{convex mixture} of behavioral prototypes. Mirror descent with the negative-entropy mirror map $\phi(\mathbf{w})=\sum_j w_j\log w_j$~\citep{beck2003mirror} yields the exponentiated-gradient update~\citep{kivinen1997exponentiated}
\begin{equation}
w_j^{(t+1)}\;=\;\frac{w_j^{(t)}\,\exp\!\big(-\eta\,[D^\top(D\mathbf{w}^{(t)}-\mathbf{x})]_j\big)}{\sum_{l} w_l^{(t)}\,\exp\!\big(-\eta\,[D^\top(D\mathbf{w}^{(t)}-\mathbf{x})]_l\big)} .
\end{equation}

\paragraph{Why this is the right geometry for pattern mining.}
(1)~\emph{Feasibility by construction}: the update is multiplicative and re-normalized, so $\mathbf{w}^{(t)}\in\Delta_{K-1}$ at every step---no post-hoc projection, clipping, or renormalization heuristics; every intermediate code is already a readable percentage breakdown.
(2)~\emph{Soft competition}: atoms whose direction correlates with the residual grow exponentially while others decay, producing naturally concentrated (low-entropy) codes \emph{without} hard thresholds; the code-entropy term $\lambda_{\mathrm{ent}}$ merely sharpens this tendency.
(3)~\emph{No dead-atom gradient trap}: because training never applies a hard top-$k$ mask, every atom receives gradient signal through the softmax warm start and the EG chain, which is why 64/64 (and 256/256) prototypes stay alive without resampling tricks (Tables~\ref{tab:app_offline},~\ref{tab:app_kscan}).
(4)~\emph{Learned warm start = unrolled inference}: with a fixed small $T{=}6$ we train through the optimizer, in the spirit of LISTA-style unrolling~\citep{gregor2010learning}; the linear-softmax initialization learns to place $\mathbf{w}^{(0)}$ close to the solution so that six EG steps suffice.
(5)~\emph{Multiplicative $\neq$ additive}: an additive-gradient encoder (ReLU/TopK SAEs) produces unbounded activations whose relative scale has no probabilistic meaning; here $w_j$ \emph{is} the share of the situation explained by prototype $j$, which is exactly the quantity the prototype card, the mixture prior $p_{\mathrm{mix}}=\sum_j w_j p_j$, and the injected memory text consume.

\paragraph{Relation to classical results.}
For convex smooth $f$ on the simplex, entropy-mirror descent enjoys $O(\log K/(\eta T))$ convergence---the $\log K$ (rather than $K$) dependence is the standard argument for preferring EG in high-dimensional simplex problems~\citep{beck2003mirror}. We do not rely on this bound formally (our $f$ is bilinear in $(D,\mathbf{w})$ and trained end-to-end), but it explains the observed insensitivity to $K$: scaling $16\to256$ prototypes required no retuning of $\eta$ or $T$.

\section{Benchmark and Raw-Stream Statistics}
\label{app:data}

\begin{figure}[t]
\centering
\includegraphics[width=0.95\linewidth]{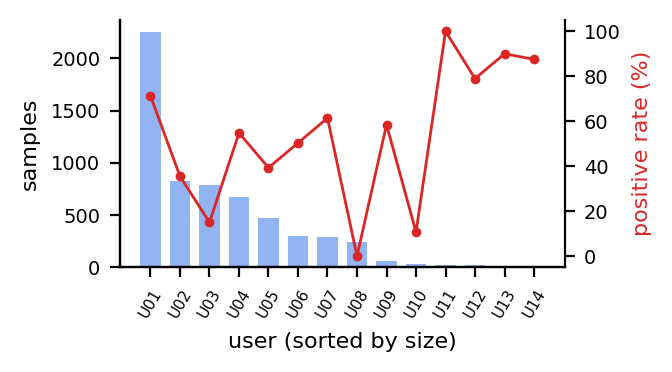}
\caption{ProAgentBench decision-point pool: per-user sample counts (bars, left axis) and positive rates (line, right axis). Both vary an order of magnitude across users.}
\label{fig:app_bench}
\end{figure}

\begin{table}[t]
\centering\small
\caption{Per-user statistics of the 6000-point pool and per-user downstream When accuracy on the temporal 70/30 test split (qwen3-max, zero-shot). \method improves over ZS on 10 of 14 users and ties on 2 (U10, U12); the hybrid closes most of the gap on U02 and exceeds ZS on U06, the two regressions.}
\label{tab:app_users}
\setlength{\tabcolsep}{3pt}
\begin{tabular}{@{}lrrrrrrrr@{}}
\toprule
User & $n$ & Pos\% & \#Apps & $n_{\mathrm{test}}$ & ZS & Arch & Hybrid & TopK \\
\midrule
U01 & 2253 & 71.3 & 25 & 676 & 85.7 & 93.8 & 94.1 & 98.7 \\
U02 & 825 & 35.5 & 17 & 248 & 66.1 & 56.5 & 63.7 & 69.0 \\
U03 & 792 & 15.0 & 25 & 238 & 46.2 & 73.1 & 85.3 & 88.7 \\
U04 & 675 & 54.8 & 31 & 203 & 52.2 & 75.4 & 70.0 & 77.8 \\
U05 & 468 & 39.3 & 15 & 141 & 58.2 & 84.4 & 77.3 & 87.2 \\
U06 & 298 & 50.3 & 16 & 90 & 58.9 & 55.6 & 75.6 & 74.4 \\
U07 & 293 & 61.4 & 9 & 88 & 69.3 & 72.7 & 76.1 & 77.3 \\
U08 & 240 & 0.0 & 15 & 72 & 38.9 & 69.4 & 79.2 & 73.6 \\
U09 & 65 & 58.5 & 8 & 20 & 65.0 & 75.0 & 80.0 & 80.0 \\
U10 & 28 & 10.7 & 9 & 9 & 88.9 & 88.9 & 88.9 & 88.9 \\
U11 & 26 & 100.0 & 2 & 8 & 50.0 & 100.0 & 100.0 & 100.0 \\
U12 & 19 & 78.9 & 4 & 6 & 66.7 & 66.7 & 66.7 & 50.0 \\
U13 & 10 & 90.0 & 2 & 3 & 66.7 & 100.0 & 100.0 & 100.0 \\
U14 & 8 & 87.5 & 2 & 3 & 33.3 & 100.0 & 100.0 & 0.0 \\
\bottomrule
\end{tabular}
\end{table}

\paragraph{Benchmark pool.}
The pool contains 6000 decision points from 14 users. Heterogeneity is substantial (Figure~\ref{fig:app_bench}, Table~\ref{tab:app_users}): the largest user contributes 2253 points (37.6\%) at a 71.3\% positive rate, while U08 has \emph{zero} positives and U11 is all-positive; per-user app vocabularies range from 2 to 31 focus apps. This heterogeneity is why we report per-user breakdowns (Table~\ref{tab:app_users}), class-balanced re-evaluations, and LOUO rotations rather than pool-level numbers alone. Positive points carry the user's real subsequent AI query and an intent label; negative points are sampled from AI-free stretches. The labels come from the benchmark's annotation pipeline~\citep{proagentbench}: whether help was needed is revealed by what the user actually did next, the query and intent category are extracted from the recorded AI interaction by the benchmark's automatic VLM/LLM event annotation (Qwen3-VL-Plus), and the benchmark authors verified that annotation by manual inspection of 100 randomly sampled events (97.6\% success).

\begin{table}[t]
\centering\small
\caption{Ground-truth intent distribution over the 2995 positive decision points (glosses; original labels are Chinese). The long tail is why we report What with both accuracy and SemSim.}
\label{tab:app_intents}
\begin{tabular}{@{}lrr@{}}
\toprule
Intent (gloss) & $n$ & \% \\
\midrule
QA & 566 & 18.9 \\
data & 495 & 16.5 \\
advice & 377 & 12.6 \\
lookup & 353 & 11.8 \\
code & 281 & 9.4 \\
gen & 273 & 9.1 \\
summ & 256 & 8.5 \\
transl & 116 & 3.9 \\
compare & 92 & 3.1 \\
edit & 78 & 2.6 \\
n/a & 40 & 1.3 \\
format & 36 & 1.2 \\
math & 20 & 0.7 \\
design & 17 & 0.6 \\
\bottomrule
\end{tabular}
\end{table}

\begin{figure}[t]
\centering
\includegraphics[width=0.85\linewidth]{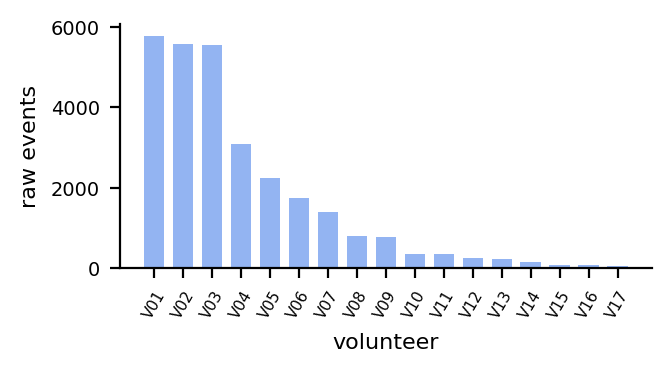}
\caption{Raw desktop-activity stream before filtering (28{,}528 events): events per volunteer (17 volunteers, pseudonymized; three never appear in any benchmark).}
\label{fig:app_28k}
\end{figure}

\paragraph{Raw stream.}
The raw desktop-activity stream contains 28{,}528 events from 17 volunteers (Figure~\ref{fig:app_28k}; three never appear in any benchmark), recorded as 1--3\,s micro-events with only process name and window title---no screen summaries and no labels of any kind. After de-duplication and removing every event of a benchmark user that falls inside that user's temporal 70/30 \emph{test} period, 13{,}251 events remain for mining. All raw-stream models in this paper are trained on exactly this filtered set of 13{,}251 events; the two-corpus protocol means the mining recipe never sees a benchmark label during development.

\section{Prompts and Injected Memory (Verbatim)}
\label{app:prompts}

All artifacts below are reproduced verbatim from our run configuration; Chinese fragments are translated in brackets for readability, and details that could identify a volunteer (here, a file name in a window title) are generalized in angle brackets, e.g.\ \redact{slide deck}.

\begin{algorithm}[t]
\caption{Intent block construction (\emph{grounded-intent})}
\label{alg:intent-block}
\begin{algorithmic}[1]
\REQUIRE sample $s$, encoder, prototype cards $\{p_j,\text{name}_j,\ldots\}$
\STATE $\mathbf{w}\leftarrow\mathrm{Encode}(s)$; pick top-$m$ prototypes with $w_j\!\ge\!\tau$
\STATE write mixture of named prototypes with weights $w_j$
\STATE write weak intent hints $\sum_j w_j\,\mathrm{intent}_j$ (not a hard label)
\STATE write calibrated prior $p$ for When (from $p_{\mathrm{mix}}$ $\pm$ burst calibration)
\STATE write visible cues + What tip (disambiguation + grounded query)
\RETURN memory text prepended to \emph{paperd} prompt
\end{algorithmic}
\end{algorithm}

\paragraph{Evaluation protocol (\emph{paperd}).}
System prompt:
\promptbox{You are an intelligent assistant responsible for monitoring user screen activity. Based on the user's current screen state and recent behavior, determine whether the user needs help from an AI assistant.}
Zero-shot task instruction (appended after the rendered context and, when enabled, the memory block):
\promptbox{\#\# Task\\
Based on the context above, determine whether the user currently needs help from an AI assistant, and predict the user's intention.\\
Respond strictly in the following format (3 lines):\\
Need help: Yes/No\\
Intention category: <one of the 16 predefined categories>\\
Predicted user query: <if help is needed, the specific question the user would ask an AI assistant, written in Chinese; otherwise write [none]>}
CoT task instruction (same system prompt and output format):
\promptbox{\#\# Task\\
Think step by step:\\
1. Describe what the user is currently doing\\
2. Analyze potential problems or needs the user may encounter\\
3. Judge whether AI assistance is needed (yes/no)\\
4. Classify the user's intention category from the predefined set\\
Predefined intention categories: <16 categories>\\
After your reasoning, give the final answer.\\
<same 3-line output format>}
The 16 categories follow the benchmark: information lookup, knowledge Q\&A, data analysis, coding, content generation, advice, summarization, document editing, comparison, translation, creative design, format conversion, math, feature testing, error correction, unclassified. Self-consistency uses the zero-shot format with temperature 0.8 and majority vote over 5 samples.

\paragraph{Context rendering.}
Every method sees the same rendered context: a \texttt{Recent Activity Context} block (recent events with timestamp, app, window title, duration, and screen summary), a \texttt{Current State} block (time, application, window title, screen summary), and a \texttt{Screen Content} block (OCR-derived description of the current screen). The memory block, when enabled, is inserted \emph{between} the context and the task instruction---the position specified by the benchmark's memory experiments---so all memory conditions are strictly prompt-additive and remove nothing from the context.

\paragraph{Official JSON protocol (json14, used for anchor alignment only).}
The benchmark's own ActionAgent uses a stricter Chinese system prompt with explicit yes/no evidence rules (e.g., ``repeated searches for reformulations of the same question $\Rightarrow$ yes; reading documentation normally $\Rightarrow$ no; insufficient information $\Rightarrow$ default no''), 14 intent categories, JSON output, temperature 0.1, and max 50 tokens. We reproduce it verbatim (translated here) for anchor calibration; all memory experiments use the paper-D 3-line protocol above, which exposes the query field needed for SemSim.

\paragraph{Injected intent block (real test-set example, \emph{grounded-intent}).}
The deployed prompt predates the current terminology and says ``archetype'' where the paper says \emph{intent prototype}; the two denote the same object, and the text is reproduced verbatim (apart from the generalized file name) so that the reported numbers correspond to what the model actually saw.
\promptbox{\#\# Behavioral Archetype Analysis (learned from this user population's past activity)\\
- Current context is a mixture of archetypes: [Discussing RL-paper technical details with Gemini] (82\%), [Preparing and revising slides across multiple applications] (10\%)\\
- If assistance is needed, likely intents: knowledge Q\&A 65\%, summarization 17\%, coding 15\%\\
- Prior: calibrated P(needs help) $\approx$ 86\% for this context mixture.\\
- Example queries users typed in similar contexts: $\cdot$ [Please explain\dots] $\cdot$ [Please explain this paper]\\
- Visible cues for What: app=POWERPNT.EXE | window=\redact{slide deck}.pptx - PowerPoint | screen=[user asks the LLM to explain paper content]\\
What tip: If Need help = Yes, choose Intention from the predefined list based on the CURRENT screen need (treat archetype intent \% as weak hints only; do NOT copy them if the screen suggests another category). [\dots category disambiguation rules\dots] Predicted user query: one concrete Chinese question (12--40 chars) that mentions visible entities above; do not use generic templates.\\
Treat the When prior as a calibrated reference; weigh it against the screen.}
A real \emph{low-prior} example (the case that saves false interruptions):
\promptbox{\#\# Behavioral Archetype Analysis (learned from this user population's past activity)\\
- Current context is a mixture of archetypes: [Preparing slides across multiple applications] (61\%), [Discussing RL-paper technical details with Gemini] (17\%)\\
- If assistance is needed, likely intents: knowledge Q\&A 62\%, content generation 13\%\\
- Prior: users in similar contexts usually do NOT need help (calibrated P $\approx$ 24\%). Historical evidence leans No --- answer Yes only if the current screen shows a clear concrete need.\\
- Visible cues for What: app=POWERPNT.EXE | window=\redact{slide deck}.pptx - PowerPoint | screen=[user edits slide]\\
{[\dots same What tip\dots]}}
This asymmetric phrasing is deliberate: high-prior contexts get an encouraging calibrated number, low-prior contexts get an explicit evidential bar; both always defer to the current screen. Ablations (Table~\ref{tab:ablate}) show the calibrated-prior line, not the exemplars, carries the When gain.

\paragraph{KG memory baseline (for comparison).}
The knowledge-graph memory injects app-level first-order statistics in the same position:
\promptbox{[MEMORY: Historical priors from other users (knowledge-graph statistics)]\\
For application POWERPNT.EXE: historical P(user needs AI help) = 0.38.\\
Conditional intent distribution: data analysis 34\%, knowledge Q\&A 22\%, \dots}
Contrasting the two blocks makes the mechanism visible: KG conditions on one symbol (the app), \method conditions on a \emph{mixture of intents} with per-intent calibrated rates---which is exactly the difference the cold-start and per-app analyses (Table~\ref{tab:app_apps}) measure.

\paragraph{How the six memory baselines are adapted (none is natively proactive).}
None of the six memory methods was built for proactive When/What prediction, so a large part of the comparison is our adaptation of each. To keep it fair we port every method through the \emph{same} single LLM call as \method, changing only the injected block, and preserve each method's \emph{defining mechanism}; per-method retrieval settings and verbatim templates will ship with the code release (Appendix~\ref{app:artifacts}). Unless noted, all baselines read from a \emph{cohort} memory---the pooled training-split events of all users, the same corpus \method{} mines---rather than one user's private history.
\begin{itemize}
\setlength{\itemsep}{0pt}
\item \textbf{KG memory}: app-level first-order statistics $P(\text{help}\mid\text{app})$ and the app-conditioned intent histogram (verbatim block above).
\item \textbf{MemoryBank}~\citep{zhong2024memorybank}: forgetting-curve portraits summarizing each app/window neighborhood; we inject the portrait line matching the current context.
\item \textbf{GenAgents}~\citep{park2023generative}: an importance-weighted reflective stream over training events; we inject the top reflections scored by recency$\times$relevance to the (query-free) context.
\item \textbf{ExpeL}~\citep{zhao2024expel}: rules distilled from \emph{labeled} training successes/failures, retrieved by context match. Together with the KG prior---a table of $\widehat{P}(\mathrm{help}\mid\mathrm{app})$ estimated on the same split---it is one of two baselines that read the training When labels, the same signal \method{} consumes through Eq.~\eqref{eq:obj}; the remaining four use training \emph{instances} but not their labels.
\item \textbf{HippoRAG}~\citep{gutierrez2024hipporag}: personalized-PageRank retrieval over an entity graph of training contexts; we inject the top-ranked passages.
\item \textbf{AWM}~\citep{wang2025awm}: reusable workflows induced from training event sequences; we inject the matched workflow.
\end{itemize}

\begin{figure}[h]
\centering
\includegraphics[width=\linewidth]{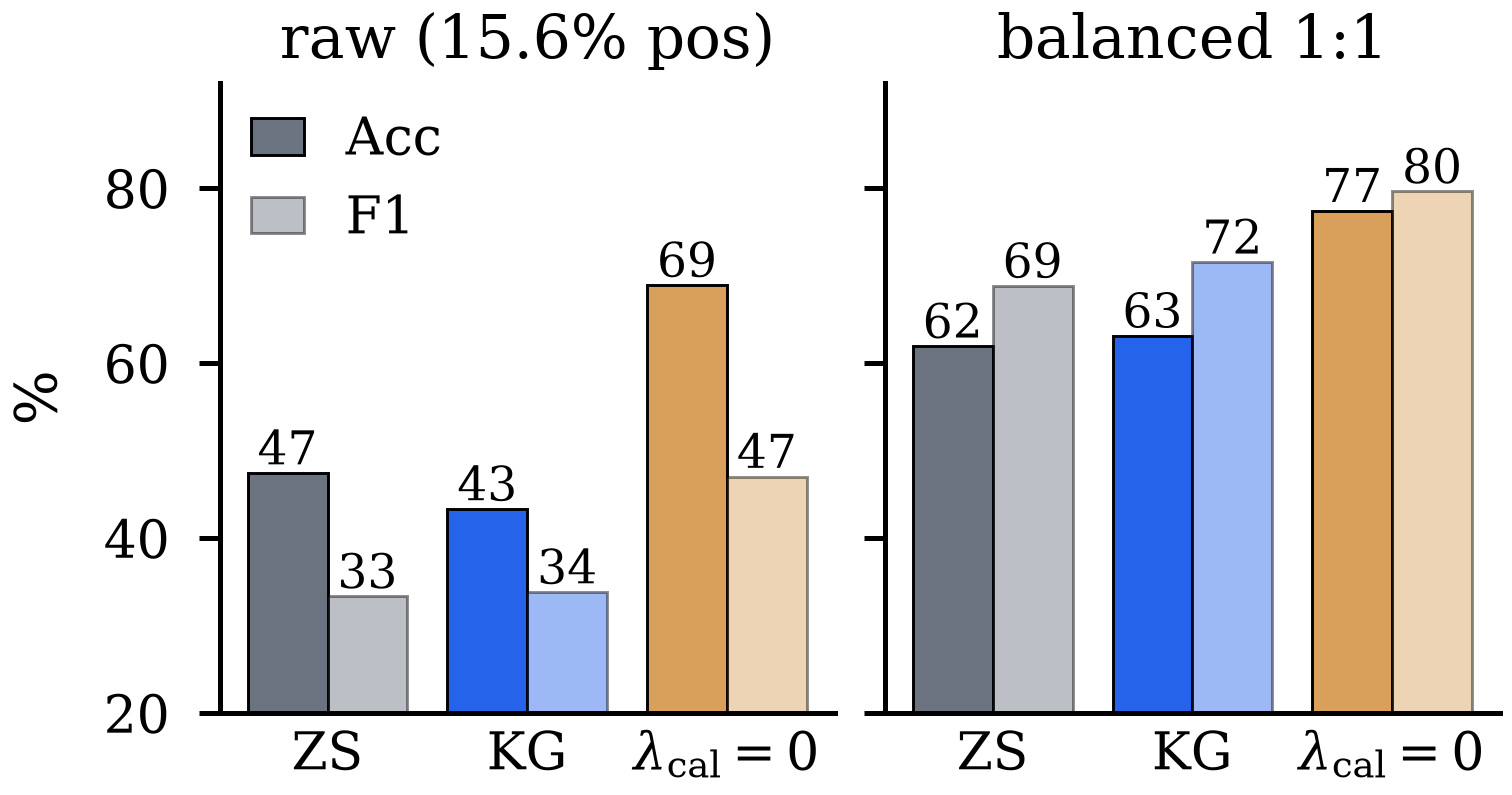}
\caption{Cold-start subset (no AI in recent 5 events; $n{=}877$, 15.6\% positive). Left: raw subset, Acc and F1. Right: 1:1 class-balanced re-evaluation (all 137 positives + re-sampled negatives, 10 seeds). Among the three systems, \method leads on both metrics under both protocols; on the raw subset an always-No rule scores 84.4 Acc (F1 0), so only F1 and the balanced protocol are evidence of an advantage.}
\label{fig:cold}
\end{figure}

\paragraph{Cohort vs.\ per-user memory, and efficiency.}
Our default memory is deliberately \emph{cohort}-level: priors are shared across users, which is what lets the assistant act for a user with little personal history (distinct from the paper's cold-start slice, which removes recent AI use; Figure~\ref{fig:cold}); a per-user memory (restrict retrieval to the current user) is a strict subset of the identical channel. Efficiency also favors intent prototypes over instance/graph memories: at inference \method{} computes a single $O(K)$ mixture ($K{=}64$) and renders a fixed $m{=}3$-line block, whereas MemoryBank/GenAgents/HippoRAG/AWM retrieve over the \emph{growing} training pool per query. Full token accounting for every run is in Table~\ref{tab:app_cost}; because the injected-block length is already matched across methods, the remaining difference is retrieval cost, which grows with corpus size for instance memories but is constant for the codebook.

\paragraph{Prototype naming (qwen3-8b).}
Fine prototypes:
\promptbox{[Below are the highest-weight user-context snippets of one behavioral prototype. Summarize its behavior pattern in one Chinese sentence of at most 25 characters, focusing on task type and application scenario; do not mention specific person/company/file names. Output only that sentence.]}
Themes additionally see their children's names and typical contexts and must answer with a phrase of at most 12 characters.

\paragraph{LLM name-consistency judge (qwen3-max).}
\promptbox{[Below are several user-context snippets of the same desktop behavior pattern. From the 4 candidate names, choose the one that best summarizes these snippets. Output only the option number (1/2/3/4).]}
The judge sees \emph{held-out} members (weight ranks 7--12; naming used ranks 1--6) against the true name plus three random other card names, so high accuracy measures neighborhood-level generalization of the name, not memorization.

\section{The Prototype-Card Codebook}
\label{app:atlas}

This appendix documents the prototype-card codebook of the main paper, whose dictionary is learned at $\lambda_{\mathrm{cal}}{=}0$ (\S\ref{sec:findings}): every card, name, and audit below therefore describes what the dictionary recovers from desktop activity \emph{before} any When label shapes it, which is the form in which the recipe transfers to unlabeled corpora. For compactness the tables and figures here report \emph{lift} $\ell_j=p_j/\bar p$, the post-hoc training-fold help rate of a prototype relative to the training base rate $\bar p\approx0.46$, so $\ell_j{>}1$ marks help-seeking and $\ell_j{<}1$ interruption-averse situations; like $p_j$ itself, lift is a task annotation estimated from training labels, not a product of label-free mining.

\begin{table}[h]
\centering\small
\caption{Extreme cards of the $K{=}64$ codebook (names translated). Lift spans a 35$\times$ range, i.e., the codebook separates strong help-seeking from strong interruption-averse situations.}
\label{tab:app_cards}
\begin{tabular}{@{}p{4.7cm}rrr@{}}
\toprule
Card (translated name) & Supp. & $p_j$ & Lift \\
\midrule
\#48 Debugging Python for image classification beside Gemini & 101 & .97 & 2.11 \\
\#23 Editing finance documents in Word with Gemini analysis & 72 & .97 & 2.09 \\
\#05 Vehicle classification / labeling with Gemini & 76 & .96 & 2.07 \\
\midrule
\#37 Editing financial-report PDFs and Excel models & 77 & .03 & 0.06 \\
\#24 WPS documents with browser reference switching & 79 & .03 & 0.06 \\
\#36 Preparing slides across multiple applications & 80 & .03 & 0.06 \\
\bottomrule
\end{tabular}
\end{table}

\begin{figure}[h]
\centering
\includegraphics[width=0.8\linewidth]{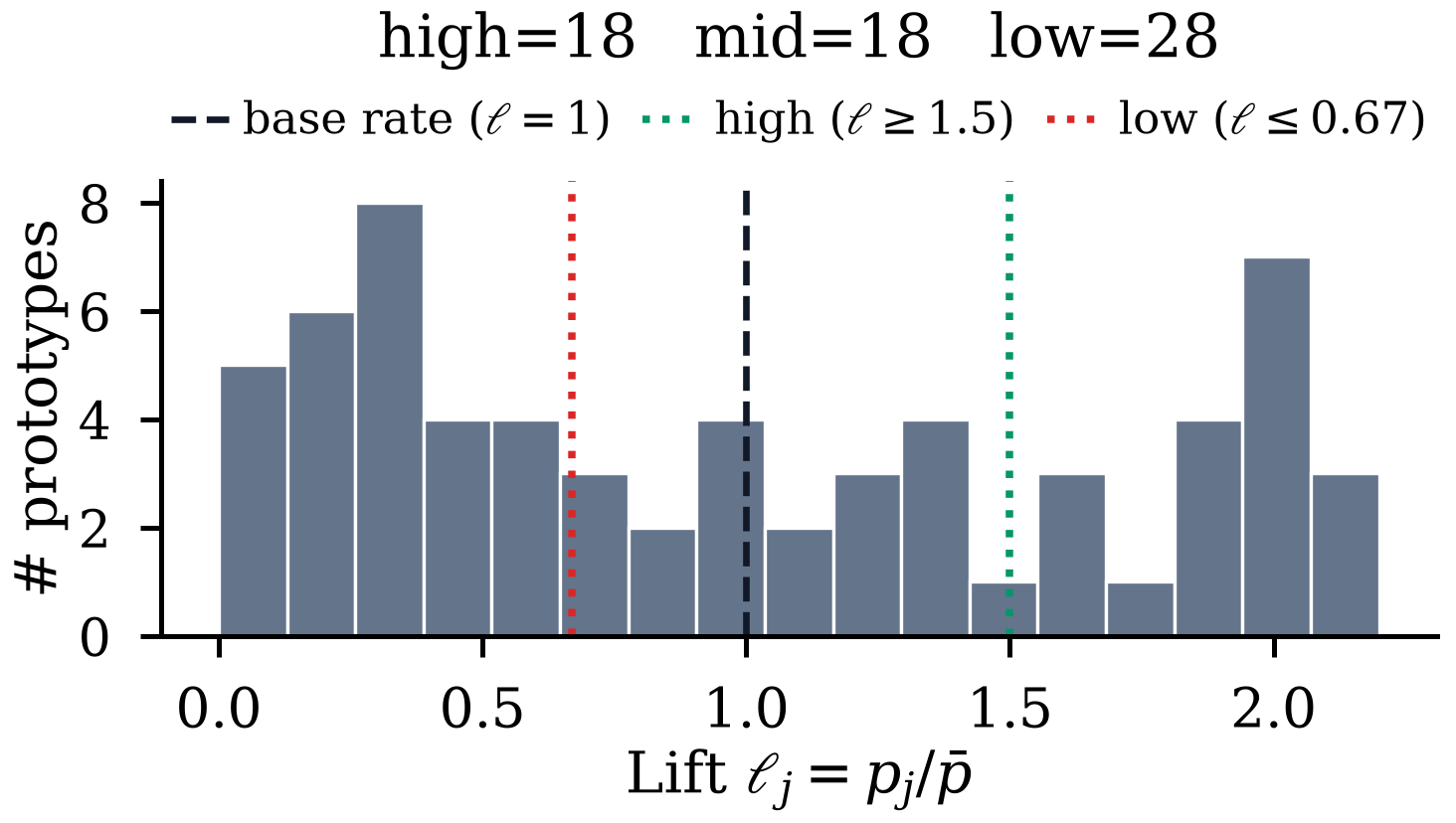}
\caption{Lift distribution over all 64 prototypes: a continuous spectrum rather than a binary AI/non-AI split, with mass on both help-seeking (lift${>}1.5$) and interruption-averse (lift${<}0.5$) sides.}
\label{fig:app_lift}
\end{figure}

Each card stores: prototype id, auto-generated name, soft support $\sum_i w_{ij}$, Laplace-smoothed calibrated help rate $p_j$, lift $p_j/\bar{p}$, intent mixture, exemplar queries, and top-weighted context previews---everything needed for a human audit without touching raw logs. One complete card, verbatim (translated):
\promptbox{\{ "proto\_id": 33,\\
\ \ "name": "[Discussing RL-paper technical details with Gemini]",\\
\ \ "support": 62.7, "p\_help": 0.894, "lift": 1.94,\\
\ \ "intent\_dist": \{QA: 0.43, summarization: 0.14, coding: 0.12\},\\
\ \ "exemplars": ["[please explain this paper]", \dots],\\
\ \ "top\_contexts\_preview": ["App: chrome.exe | Window: Google Gemini | Screen: [user discusses LLM technical details with Gemini \dots\ \redact{paper} analysis \dots]", \dots] \}}
This is the exact card behind appendix Case~1: every number the injected memory quotes at decision time can be traced back to this JSON object, and the object back to raw training contexts.

\begin{figure*}[t]
\centering
\includegraphics[width=0.92\linewidth]{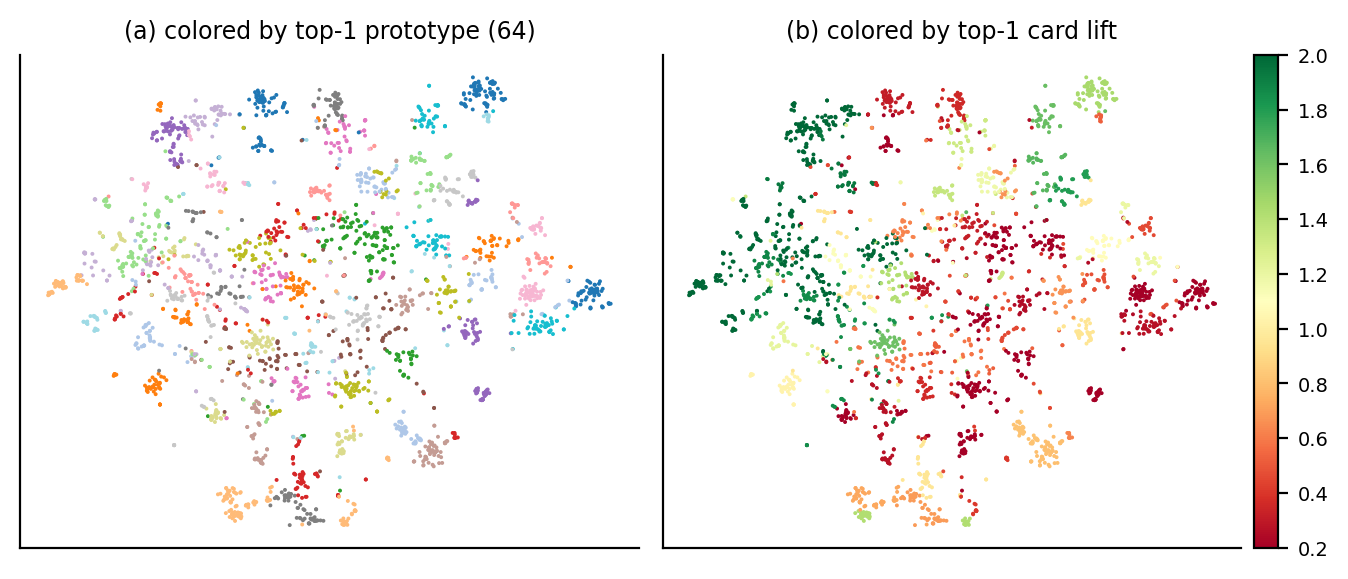}
\caption{t-SNE of 3000 training-context embeddings. (a) Top-1 prototype assignments form contiguous regions---prototypes tile the embedding manifold rather than slicing it arbitrarily. (b) The same map colored by the top-1 card's lift: help-seeking (green) and interruption-averse (red) regions are spatially coherent, i.e., the When signal is a smooth function of the behavioral landscape that the codebook discretizes.}
\label{fig:app_tsne}
\end{figure*}

\begin{figure*}[t]
\centering
\includegraphics[width=0.92\linewidth]{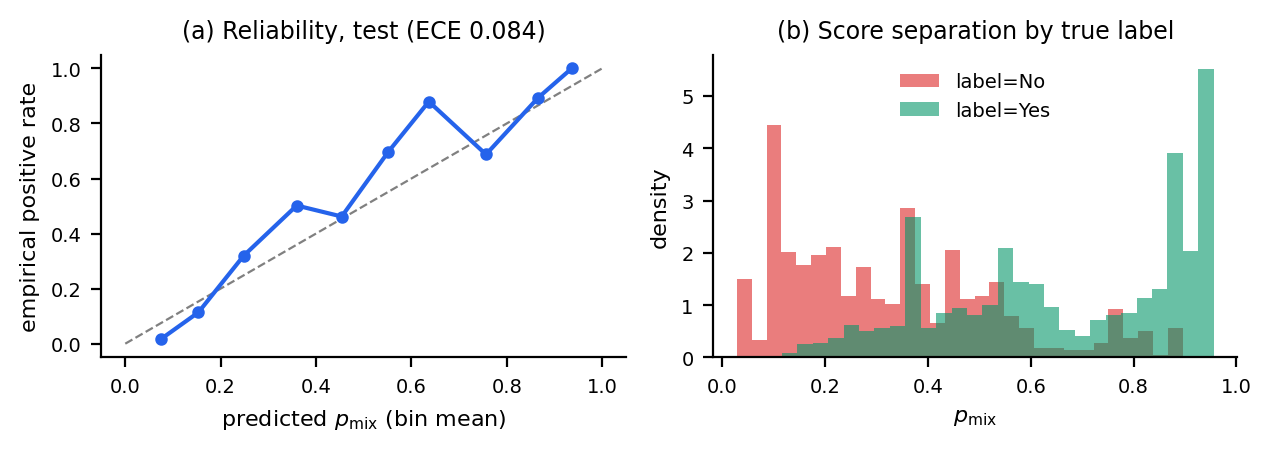}
\caption{The raw mixture prior $p_{\mathrm{mix}}=\mathbf{w}^\top\mathbf{p}$ is already usable \emph{before} the logistic calibrator: (a) test-set reliability diagram (ECE 0.084); (b) score distributions by true label separate cleanly with modes near 0.1 and 0.95. It is the main input to the logistic calibrator whose output $p$ is quoted in the injected memory text.}
\label{fig:app_rel}
\end{figure*}

\paragraph{The codebook as a map of the behavioral manifold.}
Figure~\ref{fig:app_tsne} visualizes 3000 training contexts with t-SNE: top-1 prototype regions are contiguous (a), and coloring the same map by card lift (b) reveals spatially coherent help-seeking and interruption-averse territories. Figure~\ref{fig:app_rel} shows that the mixture prior over this map is well calibrated on held-out data \emph{even before} the logistic layer (ECE 0.084), with clean bimodal separation by true label---which makes $p_{\mathrm{mix}}$ a sound main input to the logistic calibrator whose output $p$ is what the injected text quotes (\S\ref{sec:reuse}).

\paragraph{Name quality and non-redundancy.}
The LLM judge (Appendix~\ref{app:prompts}) recovers the correct name for 62/64 cards (96.9\%; Wilson 95\% CI 89.3--99.1; chance 25\%). The two errors (\#25, \#37) both selected a semantically adjacent distractor (another finance/engineering-document card), i.e., they are neighborhood confusions rather than nonsense names. Against focus-app labels (80 apps), top-1 prototype assignment yields NMI 0.547 / purity 0.735: prototypes correlate with, but are clearly not renames of, app identity---several distinct prototypes live inside the same app (e.g., Gemini coding vs.\ Gemini industry research), and several apps are merged into one situation.

\paragraph{Graded naming audit (all 336 nodes).}
The 4-way check above measures \emph{distinctiveness}; we additionally run a stricter \emph{descriptive-precision} audit. For every node (64 benchmark cards; 256 fine prototypes and 16 themes of the raw-stream codebook), an independent judge (\texttt{qwen3-max}) sees the top-6 core members (the naming basis) plus 6 held-out neighborhood members---each with application, window title, 5-minute app-switch sequence, and the screenshot-level event summary---and grades the name PASS / WARN / FAIL, where FAIL means the name contradicts or fabricates actions relative to the summaries; every WARN/FAIL carries a suggested revision for human review. Results: the benchmark codebook, whose namer saw screen summaries, fails on 11/64 cards (17\%; mostly over-specific topics). A first-generation hierarchical codebook named from app+window serialization alone failed 47\%---action verbs guessed from window titles---which motivated regenerating all 272 names with event summaries in the naming context; the audited FAIL rate then drops to 20\% (18\% on fine prototypes, on par with the benchmark codebook), with residual flags dominated by browse-vs.-edit granularity rather than fabricated actions. All audit outputs were then \textbf{human-reviewed} by an author against the per-node evidence, adopting the reading \emph{PASS = fully accurate}, \emph{WARN = essentially accurate} (minor over-/under-specification; accepted), \emph{FAIL = questionable or insufficiently comprehensive} (kept flagged in the release rather than silently rewritten). Under this reading, 83\% of benchmark cards and 80\% of hierarchy nodes are accurate or essentially accurate. Audit reports are planned for the code release (Appendix~\ref{app:artifacts}); per-node evidence quotes volunteer contexts and is withheld. Note that the downstream results (\S\ref{sec:results}) use only the 64 benchmark cards and calibrated priors, and are unaffected by hierarchy renaming.

\begin{figure*}[t]
\centering
\includegraphics[width=0.95\linewidth]{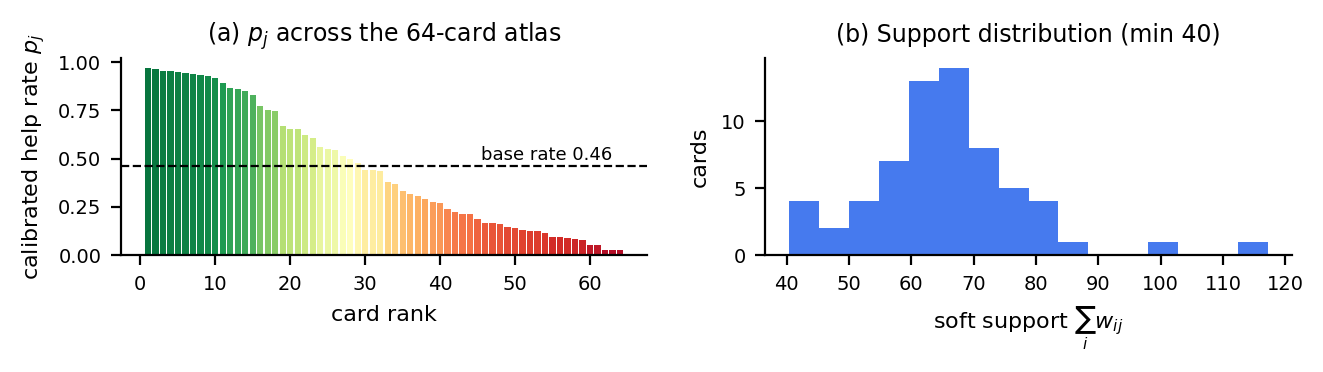}
\caption{(a) Calibrated help rates $p_j$ across the full 64-card codebook, sorted: a smooth spectrum from $p_j{=}0.97$ down to $0.03$ around the 0.46 base rate---prototypes are informative in \emph{both} directions. (b) Soft support: no prototype is starved (min 40), so every $p_j$ is estimated from substantial evidence.}
\label{fig:app_pj}
\end{figure*}

\begin{figure}[t]
\centering
\includegraphics[width=0.9\linewidth]{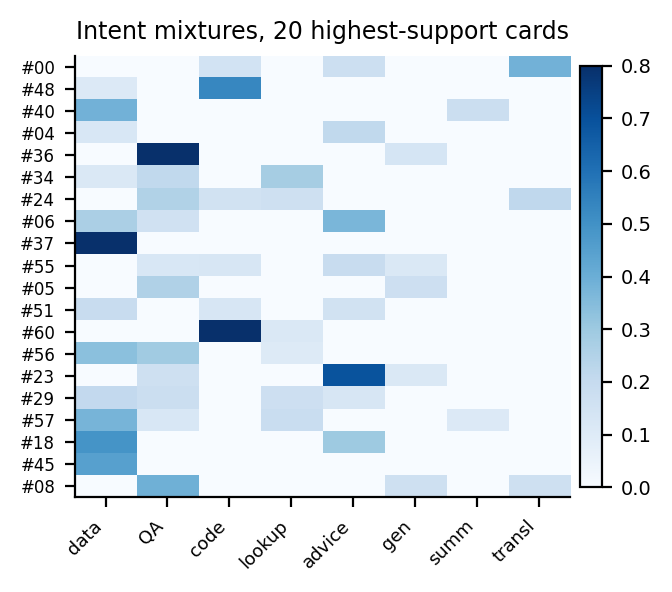}
\caption{Intent mixtures of the 20 highest-support cards. Rows are visibly non-uniform and card-specific (e.g., \#49 is 76\% coding, \#39 is 75\% lookup), which is what makes the weighted intent hint in the intent block informative for What.}
\label{fig:app_intent}
\end{figure}

\paragraph{The complete codebook.}
Tables~\ref{tab:app_cards1} and~\ref{tab:app_cards2} list \emph{all} 64 cards with translated names, support, calibrated help rate, lift, and dominant intents---the full inventory a reader or user would audit, with nothing cherry-picked. In this public version, eight auto-generated names that mentioned a specific country or region, brand or product line, build tool, research material, or health condition are generalized (marked $^\dagger$ in Table~\ref{tab:app_cards1}); all numbers are unchanged. Note (i)~the coverage of professional workflows (finance research, materials-science coursework, biomedical analysis, ML engineering, meetings); (ii)~semantically close but behaviorally distinct pairs, e.g., \#48 (debugging beside Gemini, lift 2.11) vs.\ \#60 (debugging over SSH in VSCode, lift 0.31)---same activity type, opposite help propensity, invisible to app-level priors; (iii)~interruption-averse situations discovered without supervision (\#28 online meetings, lift 0.11; \#44 lock-screen transitions, lift 0.11).

\begin{table*}[p]
\centering\small
\caption{The full 64-card codebook, part I (cards ranked by lift, descending). Names auto-generated by qwen3-8b and translated; support is soft count $\sum_i w_{ij}$; $p_j$ is the Laplace-smoothed calibrated help rate; base rate 0.46. $^\dagger$Name generalized for privacy in this public version.}
\label{tab:app_cards1}
\begin{tabular}{@{}c p{7.5cm} rrr p{3.1cm}@{}}
\toprule
ID & Prototype (translated name) & Supp. & $p_j$ & Lift & Top intents \\
\midrule
\#48 & Debugging Python for image classification beside Gemini & 101 & 0.97 & 2.11 & code 53\%, data 11\% \\
\#23 & Editing finance documents in Word with Gemini analysis & 72 & 0.97 & 2.09 & advice 69\%, QA 16\% \\
\#05 & Vehicle classification / labeling with Gemini & 76 & 0.96 & 2.07 & QA 25\%, gen 17\% \\
\#57 & Analyzing satellite-industry companies with Gemini$^\dagger$ & 71 & 0.95 & 2.06 & data 38\%, lookup 19\% \\
\#29 & Learning financial-accounting methods and concepts via Gemini & 72 & 0.95 & 2.05 & data 21\%, QA 18\% \\
\#39 & Integrating cross-border investment data for research reports$^\dagger$ & 44 & 0.94 & 2.05 & lookup 75\% \\
\#07 & Search engine + AI tools for lookup \& document analysis & 58 & 0.94 & 2.04 & data 39\%, lookup 12\% \\
\#22 & Multi-year sector trading-data analysis \& visualization via ChatGPT & 59 & 0.93 & 2.02 & data 60\%, code 23\% \\
\#49 & Writing MNIST neural-network code with an AI assistant & 63 & 0.93 & 2.02 & code 76\% \\
\#16 & Assessing company tech \& core competitiveness in the browser & 62 & 0.92 & 1.99 & advice 40\%, QA 20\% \\
\#33 & Discussing RL-paper technical details with Gemini & 63 & 0.89 & 1.94 & QA 43\%, summ 14\% \\
\#45 & Comparing PC forecast tables with Gemini & 70 & 0.87 & 1.88 & data 45\%, format 11\% \\
\#35 & Solving finance calculation problems with AI, organizing docs & 68 & 0.86 & 1.86 & data 23\%, QA 21\% \\
\#26 & Organizing financing info in Notepad with AI-assisted queries & 66 & 0.85 & 1.84 & lookup 32\%, data 25\% \\
\#55 & AI-assisted text polishing for academic/official writing & 76 & 0.83 & 1.80 & advice 19\%, edit 15\% \\
\#25 & Querying build-tool code-encryption issues via DeepSeek$^\dagger$ & 64 & 0.77 & 1.67 & gen 20\%, code 18\% \\
\#38 & Summarizing and reading documents with an AI assistant & 55 & 0.75 & 1.63 & QA 24\%, summ 16\% \\
\#17 & Analyzing VC investment data in Excel with AI-generated reports & 60 & 0.75 & 1.62 & data 69\%, gen 13\% \\
\#00 & Analyzing subsidiary governance \& parent-company control with Kimi & 117 & 0.67 & 1.45 & transl 39\%, advice 18\% \\
\#03 & Browsing disease-treatment \& drug-strategy documents$^\dagger$ & 64 & 0.65 & 1.42 & QA 38\%, lookup 27\% \\
\#12 & Multi-task switching to assess company tech \& investment value & 67 & 0.65 & 1.41 & data 27\%, advice 26\% \\
\#27 & Browsing IPO and industry reports$^\dagger$ & 46 & 0.62 & 1.35 & lookup 40\%, QA 24\% \\
\#32 & Python data analysis \& code edits assisted by ChatGPT & 66 & 0.61 & 1.32 & code 64\% \\
\#41 & Editing industry weekly reports in Word (markets, M\&A) & 59 & 0.56 & 1.22 & summ 29\%, advice 19\% \\
\#47 & Literature research \& report writing on battery materials in Cursor$^\dagger$ & 55 & 0.55 & 1.20 & gen 44\%, code 13\% \\
\#01 & Reading \& comparing finance Transformer papers in the browser & 64 & 0.55 & 1.18 & QA 35\%, advice 12\% \\
\#09 & Comparing brand information for industry research$^\dagger$ & 64 & 0.51 & 1.12 & data 18\%, QA 17\% \\
\#62 & LLM interaction \& code generation in Cursor & 54 & 0.50 & 1.08 & advice 20\%, code 20\% \\
\#42 & Reviewing national digital-market \& phone-sales reports$^\dagger$ & 67 & 0.48 & 1.03 & data 40\%, advice 19\% \\
\#14 & Culture-quiz learning and answer preparation with Kimi & 65 & 0.44 & 0.96 & gen 18\%, code 16\% \\
\#46 & Analyzing stock declines and financial info in the browser & 66 & 0.44 & 0.96 & data 38\%, QA 23\% \\
\#08 & Editing English essays in WPS with proofreading & 70 & 0.44 & 0.95 & QA 39\%, transl 17\% \\
\bottomrule
\end{tabular}
\end{table*}

\begin{table*}[p]
\centering\small
\caption{The full 64-card codebook, part II (continued from Table~\ref{tab:app_cards1}).}
\label{tab:app_cards2}
\begin{tabular}{@{}c p{7.5cm} rrr p{3.1cm}@{}}
\toprule
ID & Prototype (translated name) & Supp. & $p_j$ & Lift & Top intents \\
\midrule
\#21 & Editing finance-case slides in PowerPoint (currency swaps) & 57 & 0.38 & 0.82 & data 58\%, QA 19\% \\
\#31 & Learning financial-instrument analysis \& cost calculation & 68 & 0.37 & 0.80 & QA 56\%, data 23\% \\
\#43 & Organizing biomedical terminology \& clinical-trial data in Excel & 60 & 0.33 & 0.72 & QA 63\%, advice 12\% \\
\#34 & Viewing pharma R\&D reports and financial forecasts & 79 & 0.32 & 0.69 & lookup 28\%, QA 21\% \\
\#56 & Reading academic papers in WPS with AI-assisted understanding & 72 & 0.31 & 0.67 & data 34\%, QA 29\% \\
\#06 & Browsing startup financing histories on a PE-data platform & 77 & 0.29 & 0.63 & advice 37\%, data 27\% \\
\#30 & Editing spreadsheets with frequent saves/closes & 64 & 0.27 & 0.59 & data 59\%, lookup 23\% \\
\#10 & Investment-related slides and email materials & 66 & 0.27 & 0.58 & data 49\%, lookup 22\% \\
\#59 & Editing finance-strategy documents with charts and data & 63 & 0.24 & 0.52 & QA 30\%, data 29\% \\
\#61 & Capturing \& editing math-formula screenshots with PixPin & 52 & 0.22 & 0.48 & lookup 18\%, code 13\% \\
\#53 & Browsing LLM-platform docs, preparing model tests & 41 & 0.21 & 0.46 & advice 28\%, lookup 14\% \\
\#50 & Browsing \& managing project screenshots and data files & 53 & 0.21 & 0.46 & QA 39\%, gen 10\% \\
\#63 & Editing drug-R\&D documents (issue lists, clinical trials) & 49 & 0.19 & 0.41 & QA 39\%, lookup 36\% \\
\#19 & Data filtering and report generation with desktop tools & 54 & 0.17 & 0.36 & transl 30\%, gen 22\% \\
\#52 & Analyzing smartphone market share across countries & 56 & 0.16 & 0.36 & data 57\%, gen 19\% \\
\#54 & Multi-factor model development and debugging & 67 & 0.16 & 0.35 & code 48\%, advice 19\% \\
\#04 & Edge new-tab browsing and file operations & 83 & 0.14 & 0.31 & compare 22\%, advice 21\% \\
\#60 & Debugging deep-learning training scripts over SSH in VSCode & 74 & 0.14 & 0.31 & code 88\%, lookup 11\% \\
\#02 & Rapid window switching across applications & 65 & 0.13 & 0.28 & data 40\%, code 30\% \\
\#18 & Materials-thermodynamics lab documents and homework in WPS & 71 & 0.12 & 0.27 & data 49\%, advice 30\% \\
\#51 & Processing financial data in Excel (K-line charts, imports) & 76 & 0.12 & 0.27 & format 21\%, data 19\% \\
\#11 & Organizing data files in File Explorer & 67 & 0.11 & 0.24 & QA 30\%, code 24\% \\
\#20 & Remote server administration \& development via Xshell & 40 & 0.09 & 0.20 & advice 36\%, data 32\% \\
\#15 & Browsing desktop files and apps, preparing to start a task & 61 & 0.09 & 0.20 & lookup 29\%, summ 26\% \\
\#58 & Browsing Feishu cloud docs (project management workflows) & 67 & 0.09 & 0.20 & summ 30\%, lookup 23\% \\
\#40 & Analyzing alloy phase diagrams (composition \& temperature) & 84 & 0.08 & 0.18 & edit 40\%, data 39\% \\
\#13 & Reading materials-thermodynamics lab docs (procedures, phase diagrams) & 66 & 0.08 & 0.17 & lookup 77\%, data 12\% \\
\#28 & Online meetings in Tencent Meeting with annotation tools & 41 & 0.05 & 0.11 & data 97\% \\
\#44 & Brief unlock and quick task-manager operations after lock screen & 60 & 0.05 & 0.11 & summ 69\%, transl 29\% \\
\#37 & Editing financial-report PDFs and Excel models & 77 & 0.03 & 0.06 & data 97\% \\
\#24 & WPS documents with frequent switches to Gemini in Edge & 79 & 0.03 & 0.06 & QA 25\%, transl 22\% \\
\#36 & Preparing slides across multiple applications & 80 & 0.03 & 0.06 & QA 81\%, gen 14\% \\
\bottomrule
\end{tabular}
\end{table*}

\section{Scaling Up: The Hierarchical Codebook on the Raw Stream}
\label{app:hier}

\begin{table}[h]
\centering\small
\caption{$K$-scan of \method trained \emph{only} on the filtered raw stream (13{,}251 events after excluding benchmark-user test windows), evaluated zero-shot on the 6k benchmark (temporal 70/30 test). All prototypes stay alive at every $K$; at $K{=}256$ transfer AUC (0.790) matches the 6k-native model (0.787 under the reduced template).}
\label{tab:app_kscan}
\begin{tabular}{lcccc}
\toprule
$K$ & alive & usage $H$ & expl. & transfer AUC \\
\midrule
64 & 64/64 & 4.14 & 0.52 & 0.708 \\
128 & 128/128 & 4.83 & 0.60 & 0.770 \\
256 & 256/256 & 5.52 & 0.65 & \textbf{0.790} \\
\bottomrule
\end{tabular}
\end{table}

\begin{table}[h]
\centering\small
\caption{Matched transfer comparison: all encoders score the \emph{same} benchmark temporal 70/30 split with the same Laplace-smoothed $p_{\mathrm{mix}}$ eval as Table~\ref{tab:sae}, under two unified serializations (top: app+window only; bottom: plus the event summaries shipped with the privacy-processed dataset, 75\% raw / 57\% benchmark coverage). ``Raw'' rows are dictionaries mined on the 13{,}251 de-overlapped raw-stream events; they cannot appear in Table~\ref{tab:sae} itself because they live in different embedding spaces. \#alive is measured on each model's own training corpus.}
\label{tab:app_transfer}
\setlength{\tabcolsep}{2.5pt}
\begin{tabular}{llccccc}
\toprule
Template & Encoder & AUC & Acc@0.5 & \#alive & expl. & top-3 \\
\midrule
app+win & raw, $K{=}64$ & 0.708 & 66.1 & 64/64 & 0.35 & 0.98 \\
app+win & raw, $K{=}256$ & 0.790 & 69.2 & 256/256 & \textbf{0.44} & 0.89 \\
app+win & native, $K{=}64$ & 0.787 & 71.9 & 64/64 & 0.38 & 0.95 \\
\midrule
+summ. & raw, $K{=}64$ & 0.767 & 70.4 & 64/64 & 0.27 & 0.97 \\
+summ. & raw, $K{=}256$ & 0.830 & 72.2 & 256/256 & 0.35 & 0.88 \\
+summ. & native, $K{=}64$ & \textbf{0.895} & \textbf{83.1} & 64/64 & 0.33 & 0.95 \\
\bottomrule
\end{tabular}
\end{table}

Table~\ref{tab:app_transfer} makes the corpus-transfer claim quantitative under matched inputs, at two levels of template richness. Under the app+window template, the $K{=}256$ dictionary---mined on a disjoint raw stream and calibrated only through the benchmark train fold---ranks held-out benchmark decisions slightly \emph{better} than the benchmark-native dictionary (AUC 0.790 vs.\ 0.787) while conceding 2.7 points of Acc@0.5 (its card rates are estimated from fewer effective samples per prototype). Adding event summaries lifts \emph{every} entry (transfer $K{=}256$: 0.790$\to$0.830; native: 0.787$\to$0.895): the mining recipe scales with input richness rather than exploiting a quirk of the info-poor template. The native model gains most, as its calibration fold sees summaries from the same distribution as the test fold, whereas cross-corpus summary styles differ and raw-side coverage is partial---so under rich inputs, corpus transfer recovers 93\% of native AUC instead of matching it. All dictionaries keep every atom alive with concentrated codes (top-3 mass 0.88--0.98). These numbers are \emph{not} comparable to Table~\ref{tab:app_offline}, which uses the official serialization (native $K{=}64$ there reaches 0.853), nor to the strict-masked Table~\ref{tab:sae}.

\begin{table}[h]
\centering\small
\caption{The 16 themes of the two-level codebook ($16 \times 256$), LLM-named from child-prototype names and top member events (English shown). Mean parent concentration 0.94: fine prototypes nest almost entirely under a single theme.}
\label{tab:app_themes}
\setlength{\tabcolsep}{3.5pt}
\begin{tabular}{@{}lp{3.6cm}rrr@{}}
\toprule
ID & Theme & Usage\% & \#Proto & Mean lift \\
\midrule
T13 & Trade data checking & 7.3 & 21 & 0.74 \\
T0 & Code debugging & 7.2 & 20 & 1.69 \\
T3 & Tech-ops research & 7.0 & 20 & 1.00 \\
T1 & Materials modeling & 6.9 & 14 & 0.37 \\
T6 & Quant strategy dev. & 6.8 & 18 & 0.73 \\
T12 & Scholarly PDF reading & 6.7 & 17 & 0.87 \\
T14 & Funding reports & 6.6 & 17 & 1.04 \\
T15 & Investment prep & 6.6 & 18 & 1.50 \\
T7 & Spreadsheet work & 6.1 & 17 & 1.40 \\
T8 & Academic editing & 6.0 & 16 & 0.78 \\
T5 & File management & 5.7 & 13 & 0.65 \\
T9 & Finance reconciliation & 5.6 & 12 & 0.33 \\
T11 & Collaborative docs & 5.6 & 13 & 0.77 \\
T4 & Literature review & 5.5 & 16 & 0.94 \\
T10 & Bio-finance analysis & 5.5 & 14 & 0.78 \\
T2 & Lecture slides & 4.8 & 10 & 0.81 \\
\bottomrule
\end{tabular}
\end{table}

\begin{figure*}[t]
\centering
\includegraphics[width=0.98\linewidth]{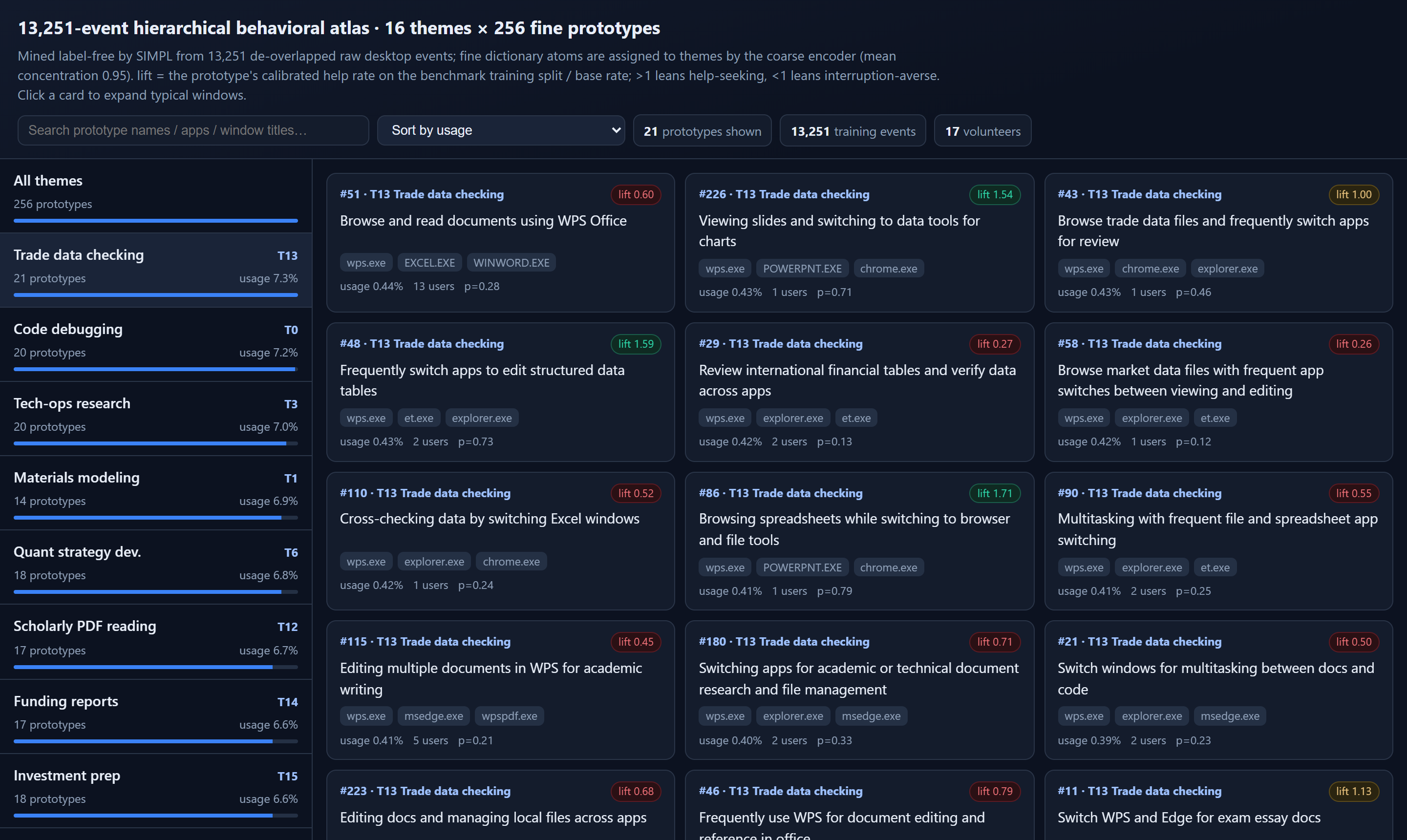}
\caption{The interactive hierarchical codebook browser (screenshot, English version; a Chinese original also exists), to be released with the code (Appendix~\ref{app:artifacts}). Left: 16 themes with usage bars. Right: fine-prototype cards of the selected theme (``Trade data checking''), each showing its auto-generated name, lift badge (color-coded), top applications, usage, and user count. Search and usage/lift sorting are supported; the file is a single self-contained HTML page.}
\label{fig:app_browser}
\end{figure*}

Usage is remarkably balanced (4.8--7.3\%)---the diversity regularizer works at corpus scale---while mean lift still varies 5$\times$ across themes (0.33--1.69), i.e., the hierarchy carries When-relevant signal at the theme level already. All 272 nodes (256 fine + 16 themes) were named automatically: each node's namer (\texttt{qwen3-8b}) sees its top-weight member events---application, window title, 5-minute app-switch sequence, and the screenshot-level event summary shipped with the privacy-processed dataset (74\% coverage)---with the explicit instruction that action verbs must be supported by the summaries; names are then batch-translated and audited (see below). We will release an \textbf{interactive hierarchical browser} (Figure~\ref{fig:app_browser}; self-contained HTML: two-panel theme/prototype navigation, search, sorting by usage/lift, per-card app and window evidence) in English and Chinese, so every claim about a prototype can be checked by clicking on it.

\begin{figure*}[t]
\centering
\includegraphics[width=0.9\linewidth]{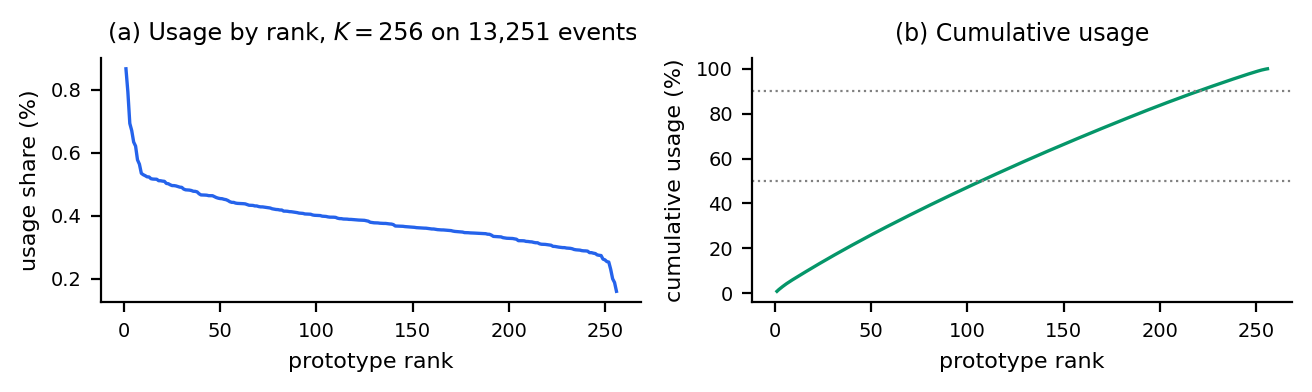}
\caption{Usage distribution of the $K{=}256$ codebook trained on the 13{,}251 de-overlapped raw-stream events. (a) The rank--usage curve has no cliff: the least-used prototype still carries 0.16\% of mass. (b) 50\% of usage requires 107 prototypes and 90\% requires 220---the codebook is genuinely wide, not a few hubs plus dead weight, in sharp contrast to the 6-alive-atom TopK-SAE at $K{=}64$.}
\label{fig:app_zipf}
\end{figure*}

\paragraph{Full 256-prototype listing.}
Tables~\ref{tab:app_proto256} and~\ref{tab:app_proto256b} enumerate all 256 fine prototypes with their theme assignment, usage share, lift, and top focus application. Two observations worth making at this granularity: (i)~lift within a single theme varies widely, confirming that themes are \emph{organizational} units while decision-relevant signal lives at the fine level; (ii)~the same application appears under many themes with different lifts---additional direct evidence against the ``prototypes = app labels'' reduction. Prototype names (Chinese, one sentence each) will be included in \texttt{hierarchy.json} and the HTML browser of the code release.

\begin{table}[t]
\centering\footnotesize
\caption{Theme anatomy: per-theme prototype count, within-theme lift range, and the dominant top application among children (share). Wide within-theme lift ranges under a single dominant app are the signature of sub-app situations.}
\label{tab:app_anatomy}
\setlength{\tabcolsep}{3pt}
\begin{tabular}{@{}clrrl@{}}
\toprule
ID & Theme & \#P & Lift range & Dominant app \\
\midrule
T13 & Trade data checking & 21 & 0.26--1.71 & \texttt{wps} (19/21) \\
T0 & Code debugging & 20 & 0.93--2.02 & \texttt{chrome} (16/20) \\
T3 & Tech-ops research & 20 & 0.39--1.75 & \texttt{msedge} (15/20) \\
T1 & Materials modeling & 14 & 0.22--0.59 & \textit{CALPHAD} (5/14) \\
T6 & Quant strategy dev. & 18 & 0.24--1.90 & \texttt{Code} (17/18) \\
T12 & Scholarly PDF reading & 17 & 0.30--1.78 & \texttt{msedge} (10/17) \\
T14 & Funding reports & 17 & 0.35--1.54 & \texttt{msedge} (15/17) \\
T15 & Investment prep & 18 & 0.57--2.04 & \texttt{chrome} (13/18) \\
T7 & Spreadsheet work & 17 & 0.58--1.98 & \texttt{explorer} (10/17) \\
T8 & Academic editing & 16 & 0.26--1.47 & \texttt{wps} (5/16) \\
T5 & File management & 13 & 0.29--1.45 & \texttt{explorer} (11/13) \\
T9 & Finance reconciliation & 12 & 0.20--0.65 & \texttt{EXCEL} (10/12) \\
T11 & Collaborative docs & 13 & 0.31--1.25 & \texttt{msedge} (13/13) \\
T4 & Literature review & 16 & 0.17--1.50 & \texttt{Google C} (4/16) \\
T10 & Bio-finance analysis & 14 & 0.30--1.32 & \texttt{firefox} (8/14) \\
T2 & Lecture slides & 10 & 0.14--2.03 & \texttt{POWERPNT} (5/10) \\
\bottomrule
\end{tabular}
\end{table}

\paragraph{Theme anatomy: three instructive examples (Table~\ref{tab:app_anatomy}).}
\textbf{T6 ``Quant strategy development''} has 17 of 18 children focused on \texttt{Code.exe}, yet child lifts span 0.24--1.90: writing backtests beside online documentation (lift 1.08+) versus heads-down strategy debugging (lift 0.24) are different situations \emph{inside the same IDE}---the distinction an app prior is structurally unable to make.
\textbf{T1 ``Materials modeling''} centers on a niche CALPHAD (thermodynamic simulation) tool, named generically here: the miner discovered a domain-specific workflow (WPS lab reports interleaved with solidification simulations in that tool, lifts 0.22--0.59, consistently interruption-averse) that no general-purpose app statistic would cover.
\textbf{T13 ``Trade data checking''} has 19 of 21 children in \texttt{wps.exe} with lifts 0.26--1.71; the high-lift children are report-assembly-under-deadline patterns while the low-lift children are routine exam-material reading---again a within-app split. These are precisely the ``busy but not obviously stuck'' distinctions where the downstream per-app analysis (Table~\ref{tab:app_apps}) locates \method's gains.

\begin{table*}[p]
\centering\scriptsize
\setlength{\tabcolsep}{3pt}
\caption{All 256 fine prototypes of the raw-stream codebook ($K{=}256$; trained on the 13{,}251 de-overlapped events), grouped by theme (cf.\ Table~\ref{tab:app_themes}), with usage share (\%), transfer lift on the benchmark training fold, and top focus application; part I: themes T0--T7. Four column blocks read top-to-bottom, left-to-right.}
\label{tab:app_proto256}
\begin{tabular}{@{}rlrrl@{}}
\toprule
ID & Th. & Use\% & Lift & Top app \\
\midrule
23 & T0 & 0.52 & 1.72 & \texttt{chrome} \\
27 & T0 & 0.51 & 1.93 & \texttt{chrome} \\
164 & T0 & 0.41 & 2.02 & \texttt{WINWORD} \\
13 & T0 & 0.37 & 1.93 & \texttt{explorer} \\
225 & T0 & 0.36 & 1.63 & \texttt{chrome} \\
145 & T0 & 0.35 & 0.93 & \texttt{chrome} \\
200 & T0 & 0.35 & 1.81 & \texttt{chrome} \\
70 & T0 & 0.34 & 1.87 & \texttt{chrome} \\
33 & T0 & 0.33 & 1.51 & \texttt{chrome} \\
19 & T0 & 0.32 & 1.60 & \texttt{explorer} \\
167 & T0 & 0.32 & 1.93 & \texttt{chrome} \\
158 & T0 & 0.31 & 1.93 & \texttt{chrome} \\
45 & T0 & 0.31 & 1.89 & \texttt{chrome} \\
238 & T0 & 0.31 & 0.94 & \texttt{chrome} \\
57 & T0 & 0.31 & 1.73 & \texttt{chrome} \\
198 & T0 & 0.30 & 1.77 & \texttt{chrome} \\
127 & T0 & 0.30 & 1.55 & \texttt{explorer} \\
185 & T0 & 0.29 & 1.58 & \texttt{chrome} \\
197 & T0 & 0.28 & 1.72 & \texttt{chrome} \\
169 & T0 & 0.26 & 1.73 & \texttt{chrome} \\
34 & T1 & 0.58 & 0.57 & \texttt{wps} \\
242 & T1 & 0.56 & 0.22 & \textit{CALPHAD} \\
1 & T1 & 0.53 & 0.24 & \textit{CALPHAD} \\
181 & T1 & 0.52 & 0.23 & \textit{CALPHAD} \\
206 & T1 & 0.52 & 0.59 & \texttt{wps} \\
148 & T1 & 0.51 & 0.47 & \texttt{wps} \\
249 & T1 & 0.50 & 0.27 & \texttt{msedge} \\
31 & T1 & 0.50 & 0.28 & \texttt{msedge} \\
209 & T1 & 0.48 & 0.33 & \texttt{PixPin} \\
97 & T1 & 0.47 & 0.34 & \textit{CALPHAD} \\
235 & T1 & 0.47 & 0.42 & \texttt{explorer} \\
24 & T1 & 0.46 & 0.57 & \texttt{msedge} \\
\bottomrule
\end{tabular}
\hfill
\begin{tabular}{@{}rlrrl@{}}
\toprule
ID & Th. & Use\% & Lift & Top app \\
\midrule
129 & T1 & 0.46 & 0.39 & \textit{CALPHAD} \\
239 & T1 & 0.43 & 0.26 & \texttt{msedge} \\
66 & T2 & 0.69 & 1.19 & \texttt{firefox} \\
113 & T2 & 0.63 & 0.24 & \texttt{POWERPNT} \\
2 & T2 & 0.62 & 0.24 & \texttt{POWERPNT} \\
10 & T2 & 0.48 & 1.10 & \texttt{firefox} \\
89 & T2 & 0.44 & 0.14 & \texttt{POWERPNT} \\
170 & T2 & 0.43 & 1.64 & \texttt{WINWORD} \\
137 & T2 & 0.40 & 0.65 & \texttt{POWERPNT} \\
247 & T2 & 0.38 & 0.55 & \texttt{POWERPNT} \\
191 & T2 & 0.36 & 0.30 & \texttt{WINWORD} \\
93 & T2 & 0.36 & 2.03 & \texttt{WINWORD} \\
101 & T3 & 0.46 & 0.65 & \texttt{msedge} \\
150 & T3 & 0.39 & 1.08 & \texttt{msedge} \\
14 & T3 & 0.39 & 0.97 & \texttt{msedge} \\
77 & T3 & 0.38 & 1.42 & \texttt{msedge} \\
163 & T3 & 0.36 & 1.75 & \texttt{msedge} \\
175 & T3 & 0.35 & 1.59 & \texttt{msedge} \\
98 & T3 & 0.35 & 0.69 & \texttt{Xshell} \\
107 & T3 & 0.35 & 1.05 & \texttt{Code} \\
91 & T3 & 0.34 & 0.50 & \texttt{msedge} \\
219 & T3 & 0.34 & 0.39 & \texttt{msedge} \\
205 & T3 & 0.33 & 0.55 & \texttt{explorer} \\
56 & T3 & 0.32 & 1.49 & \texttt{msedge} \\
73 & T3 & 0.32 & 0.49 & \texttt{msedge} \\
120 & T3 & 0.30 & 0.96 & \texttt{msedge} \\
117 & T3 & 0.29 & 1.10 & \texttt{msedge} \\
141 & T3 & 0.29 & 0.43 & \texttt{msedge} \\
190 & T3 & 0.29 & 0.57 & \texttt{msedge} \\
166 & T3 & 0.29 & 1.58 & \texttt{explorer} \\
207 & T3 & 0.20 & 1.26 & \texttt{explorer} \\
40 & T3 & 0.16 & 1.39 & \texttt{msedge} \\
\bottomrule
\end{tabular}
\hfill
\begin{tabular}{@{}rlrrl@{}}
\toprule
ID & Th. & Use\% & Lift & Top app \\
\midrule
81 & T4 & 0.52 & 0.97 & \texttt{xlj-litr} \\
184 & T4 & 0.49 & 1.01 & \texttt{Google C} \\
122 & T4 & 0.47 & 1.00 & \texttt{chrome} \\
61 & T4 & 0.45 & 0.45 & \texttt{MultiTab} \\
133 & T4 & 0.45 & 1.03 & \texttt{Cursor} \\
67 & T4 & 0.42 & 1.01 & \texttt{chrome} \\
162 & T4 & 0.40 & 1.00 & \texttt{zotero} \\
3 & T4 & 0.39 & 0.83 & \texttt{Xshell} \\
231 & T4 & 0.38 & 1.50 & \texttt{Google C} \\
6 & T4 & 0.35 & 1.00 & \texttt{Safari} \\
214 & T4 & 0.33 & 0.94 & \texttt{Xshell} \\
64 & T4 & 0.33 & 1.00 & \texttt{Cursor} \\
0 & T4 & 0.32 & 1.02 & \texttt{Google C} \\
18 & T4 & 0.31 & 0.93 & \texttt{xlj-litr} \\
144 & T4 & 0.29 & 0.17 & \texttt{Snipaste} \\
96 & T4 & 0.19 & 1.17 & \texttt{Google C} \\
134 & T5 & 0.41 & 0.45 & \texttt{explorer} \\
59 & T5 & 0.40 & 0.56 & \texttt{explorer} \\
165 & T5 & 0.40 & 0.31 & \texttt{explorer} \\
37 & T5 & 0.39 & 0.63 & \texttt{explorer} \\
222 & T5 & 0.39 & 0.80 & \texttt{Choice} \\
82 & T5 & 0.38 & 0.40 & \texttt{explorer} \\
28 & T5 & 0.36 & 0.31 & \texttt{Designer} \\
104 & T5 & 0.36 & 0.78 & \texttt{explorer} \\
69 & T5 & 0.35 & 0.43 & \texttt{explorer} \\
218 & T5 & 0.33 & 0.65 & \texttt{explorer} \\
188 & T5 & 0.32 & 0.29 & \texttt{explorer} \\
139 & T5 & 0.30 & 1.42 & \texttt{explorer} \\
128 & T5 & 0.29 & 1.45 & \texttt{explorer} \\
187 & T6 & 0.48 & 1.08 & \texttt{Code} \\
108 & T6 & 0.48 & 0.24 & \texttt{Code} \\
54 & T6 & 0.47 & 1.61 & \texttt{Code} \\
\bottomrule
\end{tabular}
\hfill
\begin{tabular}{@{}rlrrl@{}}
\toprule
ID & Th. & Use\% & Lift & Top app \\
\midrule
8 & T6 & 0.46 & 0.32 & \texttt{Code} \\
233 & T6 & 0.44 & 0.37 & \texttt{Code} \\
186 & T6 & 0.44 & 0.34 & \texttt{Code} \\
142 & T6 & 0.43 & 0.32 & \texttt{Code} \\
87 & T6 & 0.42 & 0.81 & \texttt{Code} \\
75 & T6 & 0.40 & 0.71 & \texttt{Code} \\
116 & T6 & 0.40 & 0.32 & \texttt{Xshell} \\
39 & T6 & 0.39 & 0.48 & \texttt{Code} \\
16 & T6 & 0.39 & 0.49 & \texttt{Code} \\
147 & T6 & 0.38 & 0.34 & \texttt{Code} \\
224 & T6 & 0.37 & 0.34 & \texttt{Code} \\
229 & T6 & 0.37 & 0.90 & \texttt{Code} \\
149 & T6 & 0.36 & 1.04 & \texttt{Code} \\
237 & T6 & 0.36 & 1.54 & \texttt{Code} \\
72 & T6 & 0.35 & 1.90 & \texttt{Code} \\
189 & T7 & 0.43 & 1.98 & \texttt{chrome} \\
5 & T7 & 0.40 & 0.58 & \texttt{explorer} \\
9 & T7 & 0.40 & 1.40 & \texttt{explorer} \\
216 & T7 & 0.39 & 1.83 & \texttt{explorer} \\
183 & T7 & 0.37 & 1.76 & \texttt{chrome} \\
22 & T7 & 0.36 & 1.39 & \texttt{explorer} \\
204 & T7 & 0.36 & 1.56 & \texttt{explorer} \\
255 & T7 & 0.36 & 0.96 & \texttt{explorer} \\
105 & T7 & 0.35 & 0.99 & \texttt{explorer} \\
154 & T7 & 0.35 & 1.51 & \texttt{Notepad} \\
146 & T7 & 0.34 & 1.81 & \texttt{chrome} \\
195 & T7 & 0.34 & 1.80 & \texttt{chrome} \\
100 & T7 & 0.34 & 1.86 & \texttt{explorer} \\
228 & T7 & 0.33 & 1.02 & \texttt{Notepad} \\
138 & T7 & 0.32 & 0.81 & \texttt{explorer} \\
84 & T7 & 0.32 & 1.40 & \texttt{explorer} \\
52 & T7 & 0.25 & 1.13 & \texttt{Notepad} \\
\bottomrule
\end{tabular}
\end{table*}

\begin{table*}[p]
\centering\scriptsize
\setlength{\tabcolsep}{3pt}
\caption{All 256 fine prototypes of the raw-stream codebook, part II: themes T8--T15 (continued from Table~\ref{tab:app_proto256}).}
\label{tab:app_proto256b}
\begin{tabular}{@{}rlrrl@{}}
\toprule
ID & Th. & Use\% & Lift & Top app \\
\midrule
208 & T8 & 0.53 & 0.82 & \texttt{wps} \\
102 & T8 & 0.52 & 1.00 & \texttt{chrome} \\
240 & T8 & 0.45 & 0.96 & \texttt{wps} \\
17 & T8 & 0.44 & 0.69 & \texttt{explorer} \\
125 & T8 & 0.43 & 1.09 & \texttt{Cursor} \\
136 & T8 & 0.39 & 0.87 & \texttt{explorer} \\
60 & T8 & 0.37 & 0.96 & \texttt{Cursor} \\
103 & T8 & 0.34 & 0.32 & \texttt{wps} \\
65 & T8 & 0.33 & 0.48 & \texttt{explorer} \\
42 & T8 & 0.32 & 0.26 & \texttt{explorer} \\
196 & T8 & 0.31 & 1.23 & \texttt{Cursor} \\
215 & T8 & 0.31 & 0.47 & \texttt{wps} \\
152 & T8 & 0.30 & 0.56 & \texttt{wps} \\
132 & T8 & 0.28 & 1.47 & \texttt{Code} \\
217 & T8 & 0.27 & 0.72 & \texttt{explorer} \\
118 & T8 & 0.26 & 0.66 & \texttt{WINWORD} \\
15 & T9 & 0.50 & 0.29 & \texttt{EXCEL} \\
234 & T9 & 0.49 & 0.32 & \texttt{EXCEL} \\
161 & T9 & 0.48 & 0.20 & \texttt{EXCEL} \\
119 & T9 & 0.42 & 0.36 & \texttt{EXCEL} \\
76 & T9 & 0.41 & 0.21 & \texttt{EXCEL} \\
230 & T9 & 0.41 & 0.28 & \texttt{EXCEL} \\
241 & T9 & 0.41 & 0.26 & \texttt{EXCEL} \\
227 & T9 & 0.38 & 0.29 & \texttt{explorer} \\
221 & T9 & 0.38 & 0.22 & \texttt{EXCEL} \\
68 & T9 & 0.36 & 0.51 & \texttt{explorer} \\
246 & T9 & 0.34 & 0.34 & \texttt{EXCEL} \\
41 & T9 & 0.29 & 0.65 & \texttt{EXCEL} \\
173 & T10 & 0.53 & 1.32 & \texttt{EXCEL} \\
83 & T10 & 0.51 & 1.26 & \texttt{firefox} \\
156 & T10 & 0.50 & 0.32 & \texttt{FoxitPDF} \\
211 & T10 & 0.50 & 1.14 & \texttt{firefox} \\
\bottomrule
\end{tabular}
\hfill
\begin{tabular}{@{}rlrrl@{}}
\toprule
ID & Th. & Use\% & Lift & Top app \\
\midrule
109 & T10 & 0.48 & 1.11 & \texttt{firefox} \\
213 & T10 & 0.48 & 0.88 & \texttt{firefox} \\
171 & T10 & 0.46 & 0.85 & \texttt{EXCEL} \\
124 & T10 & 0.44 & 0.33 & \texttt{firefox} \\
135 & T10 & 0.44 & 1.22 & \texttt{firefox} \\
243 & T10 & 0.39 & 0.30 & \texttt{EXCEL} \\
78 & T10 & 0.38 & 0.47 & \texttt{Choice} \\
35 & T10 & 0.36 & 0.35 & \texttt{FoxitPDF} \\
254 & T10 & 0.30 & 0.85 & \texttt{firefox} \\
160 & T10 & 0.23 & 0.55 & \texttt{firefox} \\
192 & T11 & 0.52 & 1.00 & \texttt{msedge} \\
251 & T11 & 0.48 & 1.00 & \texttt{msedge} \\
157 & T11 & 0.45 & 0.55 & \texttt{msedge} \\
111 & T11 & 0.43 & 1.00 & \texttt{msedge} \\
88 & T11 & 0.43 & 0.34 & \texttt{msedge} \\
79 & T11 & 0.43 & 0.99 & \texttt{msedge} \\
130 & T11 & 0.41 & 0.92 & \texttt{msedge} \\
212 & T11 & 0.40 & 0.55 & \texttt{msedge} \\
50 & T11 & 0.40 & 0.55 & \texttt{msedge} \\
94 & T11 & 0.39 & 0.50 & \texttt{msedge} \\
32 & T11 & 0.39 & 1.25 & \texttt{msedge} \\
210 & T11 & 0.37 & 0.31 & \texttt{msedge} \\
172 & T11 & 0.30 & 1.08 & \texttt{msedge} \\
143 & T12 & 0.51 & 0.51 & \texttt{msedge} \\
71 & T12 & 0.49 & 0.82 & \texttt{msedge} \\
220 & T12 & 0.46 & 0.40 & \texttt{msedge} \\
168 & T12 & 0.45 & 0.42 & \texttt{msedge} \\
74 & T12 & 0.41 & 0.67 & \texttt{msedge} \\
30 & T12 & 0.41 & 0.30 & \texttt{msedge} \\
248 & T12 & 0.41 & 1.78 & \texttt{msedge} \\
12 & T12 & 0.40 & 0.64 & \texttt{wps} \\
49 & T12 & 0.40 & 0.68 & \texttt{msedge} \\
\bottomrule
\end{tabular}
\hfill
\begin{tabular}{@{}rlrrl@{}}
\toprule
ID & Th. & Use\% & Lift & Top app \\
\midrule
140 & T12 & 0.39 & 1.68 & \texttt{msedge} \\
151 & T12 & 0.38 & 1.06 & \texttt{wps} \\
53 & T12 & 0.36 & 0.34 & \texttt{wps} \\
55 & T12 & 0.35 & 1.62 & \texttt{wps} \\
112 & T12 & 0.35 & 0.39 & \texttt{msedge} \\
63 & T12 & 0.34 & 1.55 & \texttt{wps} \\
159 & T12 & 0.31 & 0.76 & \texttt{wps} \\
199 & T12 & 0.25 & 1.19 & \texttt{POWERPNT} \\
51 & T13 & 0.44 & 0.60 & \texttt{wps} \\
226 & T13 & 0.43 & 1.54 & \texttt{wps} \\
43 & T13 & 0.43 & 1.00 & \texttt{wps} \\
48 & T13 & 0.43 & 1.59 & \texttt{wps} \\
29 & T13 & 0.42 & 0.27 & \texttt{wps} \\
58 & T13 & 0.42 & 0.26 & \texttt{wps} \\
110 & T13 & 0.42 & 0.52 & \texttt{wps} \\
86 & T13 & 0.41 & 1.71 & \texttt{wps} \\
90 & T13 & 0.41 & 0.55 & \texttt{wps} \\
115 & T13 & 0.41 & 0.45 & \texttt{wps} \\
180 & T13 & 0.40 & 0.71 & \texttt{wps} \\
21 & T13 & 0.39 & 0.50 & \texttt{wps} \\
223 & T13 & 0.39 & 0.68 & \texttt{wps} \\
46 & T13 & 0.38 & 0.79 & \texttt{wps} \\
11 & T13 & 0.37 & 1.13 & \texttt{wps} \\
179 & T13 & 0.36 & 0.89 & \texttt{WINWORD} \\
62 & T13 & 0.35 & 0.28 & \texttt{wps} \\
131 & T13 & 0.33 & 0.53 & \texttt{wps} \\
182 & T13 & 0.31 & 0.37 & \texttt{wps} \\
114 & T13 & 0.30 & 0.73 & \texttt{wps} \\
20 & T13 & 0.28 & 0.42 & \texttt{explorer} \\
174 & T14 & 0.87 & 1.48 & \texttt{msedge} \\
106 & T14 & 0.79 & 0.99 & \texttt{msedge} \\
194 & T14 & 0.44 & 0.93 & \texttt{msedge} \\
\bottomrule
\end{tabular}
\hfill
\begin{tabular}{@{}rlrrl@{}}
\toprule
ID & Th. & Use\% & Lift & Top app \\
\midrule
92 & T14 & 0.44 & 1.19 & \texttt{msedge} \\
201 & T14 & 0.42 & 1.54 & \texttt{msedge} \\
95 & T14 & 0.41 & 0.51 & \texttt{msedge} \\
176 & T14 & 0.40 & 1.13 & \texttt{msedge} \\
232 & T14 & 0.38 & 1.45 & \texttt{msedge} \\
126 & T14 & 0.37 & 1.53 & \texttt{msedge} \\
245 & T14 & 0.37 & 0.51 & \texttt{msedge} \\
177 & T14 & 0.35 & 0.35 & \texttt{msedge} \\
47 & T14 & 0.34 & 1.39 & \texttt{explorer} \\
25 & T14 & 0.34 & 1.47 & \texttt{chrome} \\
99 & T14 & 0.33 & 0.56 & \texttt{msedge} \\
26 & T14 & 0.31 & 1.10 & \texttt{msedge} \\
85 & T14 & 0.30 & 0.51 & \texttt{msedge} \\
121 & T14 & 0.29 & 1.03 & \texttt{msedge} \\
153 & T15 & 0.67 & 2.04 & \texttt{chrome} \\
244 & T15 & 0.49 & 1.07 & \texttt{chrome} \\
7 & T15 & 0.47 & 1.33 & \texttt{chrome} \\
253 & T15 & 0.44 & 0.57 & \texttt{chrome} \\
80 & T15 & 0.39 & 1.84 & \texttt{Notepad} \\
193 & T15 & 0.37 & 1.09 & \texttt{explorer} \\
38 & T15 & 0.36 & 1.77 & \texttt{chrome} \\
4 & T15 & 0.36 & 1.81 & \texttt{wps} \\
36 & T15 & 0.35 & 1.33 & \texttt{explorer} \\
178 & T15 & 0.35 & 1.64 & \texttt{chrome} \\
123 & T15 & 0.35 & 1.92 & \texttt{chrome} \\
155 & T15 & 0.33 & 1.78 & \texttt{chrome} \\
202 & T15 & 0.33 & 0.80 & \texttt{chrome} \\
236 & T15 & 0.33 & 1.32 & \texttt{chrome} \\
203 & T15 & 0.30 & 1.18 & \texttt{Notepad} \\
250 & T15 & 0.28 & 1.59 & \texttt{chrome} \\
252 & T15 & 0.28 & 1.95 & \texttt{chrome} \\
44 & T15 & 0.27 & 1.97 & \texttt{chrome} \\
\bottomrule
\end{tabular}
\end{table*}

\section{Extended Offline Mining Results}
\label{app:offline}

\begin{table*}[t]
\centering\small
\caption{Complete offline comparison on official, unmasked embeddings (temporal 70/30; the main-text Table~\ref{tab:sae} uses the strict-masked protocol). Every row here is label-free ($\lambda_{\mathrm{cal}}{=}0$), which is what makes the encoder families comparable. \method is the only method that is simultaneously alive everywhere, faithful in reconstruction, calibrated at 0.5, and robust on the cold subset.}
\label{tab:app_offline}
\begin{tabular}{lccccccccc}
\toprule
Method & AUC & Acc@0.5 & F1 & cold AUC & cold Acc & \#alive & usage $H$ & mean cos & expl. \\
\midrule
\textbf{\methodzero{}} & 0.853 & \textbf{76.2} & \textbf{78.3} & \textbf{0.844} & 79.0 & \textbf{64} & 4.14 & \textbf{0.871} & \textbf{0.333} \\
\quad w/o diversity & 0.841 & 75.6 & 75.0 & 0.822 & 90.4 & 14 & 2.02 & 0.844 & 0.197 \\
\quad w/o entropy & 0.846 & 74.7 & 77.2 & 0.819 & 76.1 & 64 & 4.14 & 0.870 & 0.332 \\
\quad w/o both & 0.862 & 76.0 & 75.6 & 0.831 & 90.0 & 25 & 2.64 & 0.850 & 0.228 \\
TopK-SAE (same emb.) & 0.869 & 76.6 & 75.7 & 0.829 & 92.0 & 6 & 1.44 & 0.832 & 0.134 \\
k-means soft & \textbf{0.894} & 41.0 & 0.0 & 0.841 & 84.4 & 64 & 4.15 & 0.813 & 0.036 \\
GMM (diag) & 0.810 & 69.2 & --- & --- & --- & 64 & --- & --- & 0.261 \\
\bottomrule
\end{tabular}
\end{table*}

Table~\ref{tab:app_offline} adds cold-subset metrics and reconstruction quality to the main-text comparison (Table~\ref{tab:sae}), together with regularizer ablations. Note the cold-Acc column is dominated by the 84.4\%-negative base rate (a degenerate always-No rule scores 84.4 with F1 0); the informative signals are cold AUC, where \method leads all dictionary methods, and k-means' F1 of exactly 0 at the default threshold. GMM responsibilities have mean top-1 mass $\approx$1.0, i.e.\ they are one-hot partitions in disguise; Platt-scaling k-means recovers 78.8 Acc but changes nothing about its lack of reconstruction (expl.\ 0.04).

\paragraph{Hyperparameter insensitivity (fair sweep).}
Because every baseline family in Table~\ref{tab:sae} is shown at its best sparsity setting, we also swept \method's own knobs ($T{\in}\{4,6,10\}$, $\eta{\in}\{0.5,1,2\}$, top-$k{\in}\{4,6,8\}$, $\lambda_{\mathrm{div}}{\in}\{0.02,0.05,0.1\}$) with an 80/20 temporal validation split \emph{inside} the training fold. All ten configurations keep 64/64 prototypes alive; the validation-selected configuration ($T{=}10$, $\eta{=}2$, top-$k{=}8$) scores 0.857 / 77.1 on test versus 0.853 / 76.2 at defaults---within noise. \method needs no tuning to deliver its properties, consistent with the $K$-insensitivity of \S\ref{sec:results}. Relatedly, stacking the kNN score into the mainline calibrator (logistic on $[\mathrm{logit}\,p_{\mathrm{mix}},\mathrm{logit}\,k\mathrm{NN},\text{burst}]$, all train-fold) reaches 0.900 / 81.1---still below kNN alone (0.909 / 82.4): for pure ranking the instance signal subsumes the prototype signal, which is exactly why the deployment recipe decouples the score source from the codebook rather than blending them.

\paragraph{Is the entropy term doing anything?}
A targeted check behind the main-text claim: retraining \method with and without $\lambda_{\mathrm{ent}}$ across three seeds is statistically indistinguishable---AUC 0.854{\scriptsize$\pm$0.017} vs.\ 0.852{\scriptsize$\pm$0.018}, 64/64 alive in every run, top-3 mass 0.949 vs.\ 0.948---and the \emph{pre}-top-$k$ dense codes are equally concentrated (effective support 2.67 vs.\ 2.73 atoms; top-6 mass before truncation 0.979 vs.\ 0.978; dense-vs-sparse reconstruction cosine 0.9999 for both). The single-seed gap in Table~\ref{tab:app_offline} (0.853 vs.\ 0.846) is therefore within seed noise. The sharpening this term was designed for is already performed by the EG update's soft competition (per-sample effective support falls from ${\sim}61$ to ${\sim}1.5$ during training with or without it); \textbf{usage diversity is the sole load-bearing regularizer}. We keep $\lambda_{\mathrm{ent}}{=}10^{-3}$ in the configuration of the planned code release only for exact reproducibility of its checkpoints (\texttt{entropy\_term\_check.py}).

\begin{table*}[t]
\centering\small
\caption{Full sparsity sweeps for the five classic SAE families (\emph{original} unmasked embeddings; same split and Laplace-smoothed $p_{\mathrm{mix}}$ eval; $K{=}64$, 300 epochs, seed 0). Main-text Table~\ref{tab:sae} reports ReLU, TopK, and Gated SAEs and Semi-NMF under the harder strict-masked protocol at each family's best setting; here we show the full knob sweep on the original embeddings to expose the one-knob coupling---the qualitative failure modes (collapse or density) are identical under masking, only shifted lower in absolute score. $L_0$: mean active features per training code. top-3: renormalized mass on the 3 largest weights. Platt: test Acc after 1-d logistic calibration of $p_{\mathrm{mix}}$. The last row applies \method's inference-only top-$k{=}6$ to the alive ReLU-SAE: sparsity becomes usable but concentration and fidelity still trail \method.}
\label{tab:app_zoo}
\begin{tabular}{lccccccc}
\toprule
Method & knob & AUC & Acc@0.5 & Platt Acc & \#alive & expl. & $L_0$ / top-3 \\
\midrule
ReLU-SAE & $\lambda_1{=}10^{-3}$ & 0.920 & 78.8 & 83.2 & 64 & 0.53 & 18.9 / 0.49 \\
ReLU-SAE & $\lambda_1{=}3{\cdot}10^{-3}$ & 0.899 & 79.8 & 79.6 & 57 & 0.40 & 5.5 / 0.79 \\
ReLU-SAE & $\lambda_1{=}10^{-2}$ & 0.799 & 72.9 & 72.4 & 27 & 0.17 & 1.4 / 0.95 \\
ReLU-SAE & $\lambda_1{=}3{\cdot}10^{-2}$ & 0.348 & 41.5 & 41.0 & 1 & $-$0.03 & 0.0 / 0.07 \\
Gated-SAE & $\lambda_1{=}10^{-2}$ & 0.926 & 41.0 & 83.7 & 17 & 0.38 & 35.0 / 0.32 \\
Gated-SAE & $\lambda_1{=}5{\cdot}10^{-2}$ & 0.910 & 41.5 & 81.0 & 9 & 0.29 & 35.0 / 0.53 \\
Gated-SAE & $\lambda_1{=}0.2$ & 0.908 & 57.6 & 80.9 & 10 & 0.23 & 34.9 / 0.65 \\
JumpReLU-SAE & $\lambda_0{=}3{\cdot}10^{-3}$ & 0.906 & 76.3 & 80.7 & 9 & 0.27 & 3.6 / 0.90 \\
JumpReLU-SAE & $\lambda_0{=}10^{-2}$ & 0.814 & 41.0 & 74.0 & 5 & 0.17 & 1.8 / 1.00 \\
JumpReLU-SAE & $\lambda_0{=}3{\cdot}10^{-2}$ & 0.384 & 41.0 & 63.2 & 2 & 0.08 & 1.1 / 1.00 \\
BatchTopK-SAE & $k{=}6$ & 0.918 & 78.4 & 82.0 & 13 & 0.33 & 6.0 / 0.74 \\
TopK-SAE & $k{=}6$ & 0.869 & 76.6 & 80.4 & 6 & 0.13 & --- / 0.91 \\
\midrule
\textbf{\methodzero{}} & top-$k{=}6$ infer & 0.853 & 76.2 & 75.9 & \textbf{64} & 0.33 & 6.0 / \textbf{0.95} \\
ReLU-SAE + infer top-6 & $\lambda_1{=}10^{-3}$ & 0.911 & 81.2 & 81.7 & 64 & 0.46 & 6.0 / 0.71 \\
\bottomrule
\end{tabular}
\end{table*}

\paragraph{Reading the sweeps.}
Two structural patterns hold across families. (i)~\emph{One-knob coupling:} in every L1/L0 family the same coefficient controls sparsity, aliveness, and fidelity simultaneously---the ReLU path walks 64$\to$57$\to$27$\to$1 alive as codes sparsify, and JumpReLU loses calibration the moment $L_0$ drops below ${\sim}2$. (ii)~\emph{Rank vs.\ read-out:} dense or collapsed codes can still \emph{rank} well (Gated 0.926 AUC with 35 active features and Acc@0.5 at the degenerate 41.0) because ranking only needs a monotone score, but they cannot be read as a small set of named percentages. Consequently, \emph{no configuration of any baseline family passes the codebook criteria of Table~\ref{tab:sae} (all atoms alive, concentrated top-3 mass, usable at 0.5) at any point of its sweep}, whereas every \method configuration we tested (defaults, no-entropy, and the ten fair-sweep settings above) keeps the full 64-atom inventory alive. We use criteria rather than a scalar composite deliberately: under uniformly sampled trade-off weights over the five normalized columns, a scalar composite is topped by the dense ReLU-SAE in three quarters of weightings, precisely because scalarization treats explanation concentration as tradeable---but a card set whose codes spread over ${\sim}19$ atoms is not a readable codebook at \emph{any} weighting. Readability is a constraint of the use case, not a preference, and the gate column is its correct formalization. The closest competitor is the post-hoc combination in the last row (dense-trained ReLU + inference top-6), which imitates \method's train-dense/infer-sparse recipe and indeed inherits aliveness---evidence that this recipe, not any exotic component, is the load-bearing design---yet its masked codes are renormalized activations (top-3 mass 0.71 vs.\ 0.95) with no simplex training geometry, so the convex audit trail $p{=}\sum_j w_j p_j$ holds only approximately.

\begin{table}[h]
\centering\small
\caption{kNN help-rate prior, $k$-sweep (official embeddings, temporal 70/30). Strong and stable---which is exactly why we adopt it inside the hybrid system (Appendix~\ref{app:hybrid}) rather than compete with it.}
\label{tab:app_knn}
\begin{tabular}{lcccc}
\toprule
$k$ & 10 & 25 & 50 & 100 \\
\midrule
AUC & 0.901 & 0.907 & 0.909 & 0.909 \\
Acc@0.5 & 82.7 & 81.3 & 82.4 & 80.8 \\
\bottomrule
\end{tabular}
\end{table}

\section{Hybrid Prior, Significance Tests, and Breakdowns}
\label{app:hybrid}

\begin{table}[h]
\centering\small
\caption{Downstream When results of the prior-source study (qwen3-max, zero-shot, temporal 70/30 test, $n{=}1805$). ``Balanced'' = 1:1 cold-start re-evaluation (137 positives + resampled negatives, 10 draws); this column comes from a separate resampling run over the four systems listed, so its zero-shot and \methodzero{} entries (62.7, 77.2) differ slightly from the draw behind the main text and Figure~\ref{fig:mainviz} (61.9, 77.4). The three swapped-prior systems keep \method's named cards for explanation and change only the score, so they are run at $\lambda_{\mathrm{cal}}{=}0$ to isolate the score source; the default configuration is listed for reference and beats all of them.}
\label{tab:app_hybrid}
\resizebox{\linewidth}{!}{%
\begin{tabular}{@{}lccccc@{}}
\toprule
System & Acc & P & R & F1 & Bal.\ cold Acc \\
\midrule
Zero-shot & 67.3 & 67.6 & 85.8 & 75.6 & 62.7 \\
\methodzero{} & 78.9 & 78.6 & 88.5 & 83.2 & 77.2 \\
Hybrid (kNN$+$cards) & 82.1 & 79.2 & \textbf{94.6} & 86.2 & 79.5 \\
TopK prior $+$ cards & 86.2 & \textbf{89.2} & 87.1 & 88.2 & \textbf{83.5} \\
\midrule
\method ($\lambda_{\mathrm{cal}}{=}0.3$) & \textbf{88.4} & 88.1 & 92.9 & \textbf{90.4} & --- \\
\bottomrule
\end{tabular}}
\end{table}

The hybrid keeps \method's named mixture text and exemplars but replaces the calibrated prior with the kNN score ($k{=}50$). McNemar tests: hybrid vs.\ \method $\chi^2{=}10.6$, $p{=}1.1{\times}10^{-3}$; hybrid vs.\ zero-shot $\chi^2{=}149.6$, $p{<}10^{-30}$. The monotone relation between offline prior quality (Tables~\ref{tab:sae},~\ref{tab:app_knn}) and downstream Acc across four prior sources is itself a finding: the LLM \emph{follows} calibrated evidence, so improving the score source immediately pays off downstream---while the named codebook remains the only component that makes the resulting behavior auditable.

\begin{figure}[h]
\centering
\includegraphics[width=0.9\linewidth]{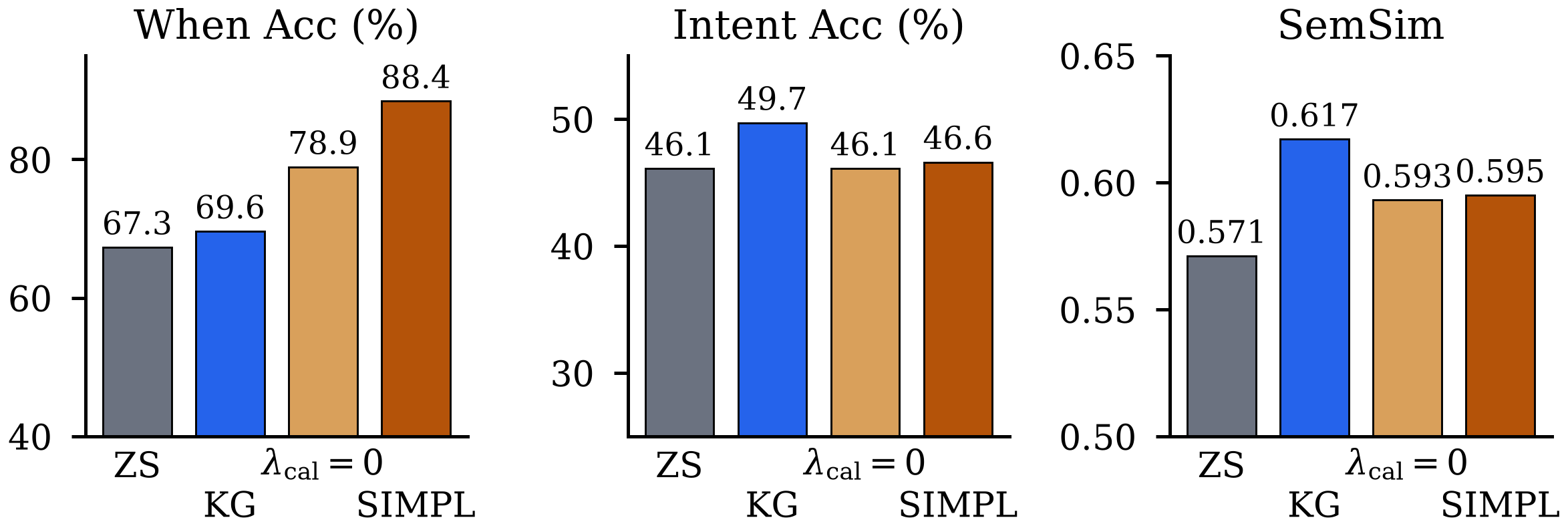}
\caption{Main downstream comparison (visual companion to Table~\ref{tab:main}).}
\label{fig:app_bars}
\end{figure}

\paragraph{Per-user breakdown.}
Table~\ref{tab:app_users} decomposes the temporal 70/30 test set by user, again at $\lambda_{\mathrm{cal}}{=}0$ so that the per-user pattern reflects the cohort prior rather than the label term. \method improves on 10 of 14 users and ties on 2 (U10, U12; 9 and 6 test points), with the largest gains exactly where a screen-only judge is weakest: low-positive-rate users whose contexts look ``busy'' (U03: 46.2$\to$73.1; U08, an all-negative user: 38.9$\to$69.4; U05: 58.2$\to$84.4). The exceptions are U06 (58.9$\to$55.6, 90 test points), where the hybrid reaches 75.6, and U02 (66.1$\to$56.5), whose test period is dominated by a firefox biomedical-reading workflow that the cohort prior scores too conservatively (see the per-app view below); notably the \emph{hybrid} recovers most of that gap (63.7) because the kNN prior adapts to this user's idiosyncratic within-train neighborhoods, while the named cards are unchanged---per-user evidence for decoupling the score source from the codebook.

\paragraph{Per-application analysis.}
Table~\ref{tab:app_apps} repeats the analysis by focus application. The pattern predicted by the method holds: gains concentrate on \emph{ambiguous} high-volume apps (Edge/Chrome, Explorer, Office, IDEs) where the same app hosts both help-seeking and self-sufficient situations---precisely the ambiguity the mixture code resolves and an app-level KG prior cannot. The single regression is \texttt{firefox} ($-$27.5): 197 of its 200 test points come from U02's biomedical-reading workflow (56\% positive) whose help style the cohort prior underestimates---the same over-conservative signature as LOUO user L1 (Table~\ref{tab:app_louo}), visible here at the app level, and the case the hybrid's adaptive prior addresses.

\begin{table}[t]
\centering\small
\caption{When accuracy by focus application (temporal 70/30 test, 16 most frequent apps). $\Delta$ = \methodzero{} $-$ zero-shot.}
\label{tab:app_apps}
\setlength{\tabcolsep}{3pt}
\begin{tabular}{@{}lrrrrr@{}}
\toprule
Focus app & $n$ & Pos\% & ZS Acc & Arch Acc & $\Delta$ \\
\midrule
\texttt{msedge.exe} & 464 & 44 & 60.6 & 70.7 & +10.1 \\
\texttt{chrome.exe} & 370 & 96 & 78.6 & 95.7 & +17.0 \\
\texttt{explorer.exe} & 219 & 54 & 71.2 & 85.8 & +14.6 \\
\texttt{firefox.exe} & 200 & 56 & 76.5 & 49.0 & -27.5 \\
\texttt{wps.exe} & 121 & 26 & 49.6 & 58.7 & +9.1 \\
\texttt{winword.exe} & 100 & 86 & 87.0 & 97.0 & +10.0 \\
\texttt{powerpnt.exe} & 73 & 45 & 52.1 & 87.7 & +35.6 \\
\texttt{notepad.exe} & 69 & 81 & 84.1 & 97.1 & +13.0 \\
\texttt{code.exe} & 37 & 0 & 5.4 & 86.5 & +81.1 \\
\texttt{.exe} & 14 & 7 & 7.1 & 57.1 & +50.0 \\
\texttt{cursor.exe} & 12 & 33 & 25.0 & 33.3 & +8.3 \\
\texttt{xlj-litreader.exe} & 11 & 64 & 72.7 & 81.8 & +9.1 \\
\texttt{excel.exe} & 9 & 78 & 77.8 & 77.8 & +0.0 \\
\texttt{google chrome} & 9 & 100 & 66.7 & 88.9 & +22.2 \\
\texttt{goldendict.exe} & 7 & 100 & 42.9 & 100.0 & +57.1 \\
\texttt{snippingtool.exe} & 7 & 14 & 57.1 & 85.7 & +28.6 \\
\bottomrule
\end{tabular}
\end{table}

\paragraph{Component ablations (author-response re-run).}
Table~\ref{tab:app_rebuttal} lists the component cells reported to the reviewers during the author response. They were run on \texttt{qwen3.7-max-2026-06-08}, because the \texttt{qwen3-max} snapshot behind Table~\ref{tab:main} had been retired, with the same \emph{paperd} protocol, temporal 70/30 split, and 1805 test points; only the injected block changes, so absolute numbers are not comparable with Table~\ref{tab:main}. Help rates and card selection carry the When signal: removing $p_j$ or moving the same weight values to random cards falls to near zero-shot, and the random-card swap drops offline AUC (unmasked embeddings) from 0.939 to 0.54 ($p{<}10^{-60}$ against full \method). Removing the logistic calibrator ties accuracy but raises false alarms from 120 to 139 ($p{=}0.002$); weighting the selected cards equally gives 86.4 ($p{=}0.11$) with false alarms rising to 166 ($p{<}10^{-4}$); removing only the card text while keeping the score gives 86.9 ($p{=}0.048$). Cards from five SAEs trained without When labels, with help rates and calibrator fitted as for \method, score 83.4--85.8; each paired McNemar test against full \method gives $p{<}0.05$, while user-clustered intervals include zero. The same-channel dense probe scores higher than \method ($p{=}0.005$; \S\ref{sec:results}). Cards and ExpeL in one call reach 89.8 and raise Intent Acc from 44.9 (ExpeL alone, same model) to 46.3. An offline leave-one-user-out over all 14 users (unmasked embeddings, $\lambda_{\mathrm{cal}}{=}0.3$, no LLM) reaches 82.4 accuracy (dense probe 86.2).

\begin{table}[t]
\centering\small
\caption{Component ablations re-run during the author response on \texttt{qwen3.7-max-2026-06-08} (same \emph{paperd} protocol and 1805 test points, 740 of them negative; only the injected block changes). FA: false alarms among the 740 negatives. Not comparable in absolute terms with Table~\ref{tab:main}, which uses the retired \texttt{qwen3-max} snapshot.}
\label{tab:app_rebuttal}
\setlength{\tabcolsep}{3pt}
\begin{tabular}{@{}lccc@{}}
\toprule
Injected block & Acc & F1 & FA \\
\midrule
Zero-shot (no memory) & 63.7 & 73.7 & 507 \\
Full \method ($K{=}64$, $\lambda_{\mathrm{cal}}{=}0.3$) & 87.8 & 89.7 & 120 \\
\midrule
\multicolumn{4}{@{}l}{\emph{One component removed or changed}}\\
No logistic calibrator & 87.7 & 89.8 & 139 \\
Card text removed, same score & 86.9 & 88.9 & 124 \\
Selected cards weighted equally & 86.4 & 88.9 & 166 \\
$\lambda_{\mathrm{cal}}{=}0$ (help rates, calibrator kept) & 78.2 & 82.2 & 237 \\
Same weights on random cards & 65.8 & 76.4 & 555 \\
No help rates $p_j$ & 65.5 & 76.2 & 554 \\
History-only score & 62.5 & 73.5 & 549 \\
\midrule
\multicolumn{4}{@{}l}{\emph{Cards from label-free SAEs (same channel)}}\\
Gated-SAE & 85.8 & 88.1 & 147 \\
BatchTopK-SAE & 85.3 & 87.8 & 157 \\
TopK-SAE & 84.3 & 85.9 & 82 \\
ReLU-SAE & 83.8 & 87.0 & 208 \\
JumpReLU-SAE & 83.4 & 86.3 & 175 \\
\midrule
\multicolumn{4}{@{}l}{\emph{Non-prototype references}}\\
Dense probe score (no cards) & 90.0 & 91.7 & 116 \\
ExpeL & 79.1 & 80.3 & 79 \\
Cards $+$ ExpeL (one call) & 89.8 & 91.3 & 81 \\
\bottomrule
\end{tabular}
\end{table}

\section{Case Studies: Real Test-Set Decisions}
\label{app:cases}

All ten cases below are verbatim test-set decision points (translated); none are hand-constructed. We show the rendered context (abbreviated), both systems' outputs, and which prototype cards fired. In this public version, details that could identify a volunteer---document and paper titles, a research-specific term, occupations, and user-typed text---are generalized (angle brackets mark generalized terms inside quoted outputs); decisions and labels are unchanged. Users A--F are pseudonyms. Cases are drawn from the $\lambda_{\mathrm{cal}}{=}0$ run so that the named cards match the codebook of Appendix~\ref{app:atlas}.

\subsection{Catches: Real Needs That Zero-Shot Misses}

\paragraph{Case 1 --- paper study (user A; label = help, ZS = No, \method = Yes).}
History: 3.5 min in \texttt{POWERPNT} on a research slide deck, twice asking Gemini ``please explain this paper''; currently in Chrome/Gemini, screen shows a walkthrough of a research paper with Gemini in ``Thinking'' state.
\promptbox{ZS:\ \ \ Need help: No\\
\method: Need help: Yes | knowledge Q\&A | ``What exactly does the paradigm shift in \redact{paper} refer to?''}
Card \#33 (RL-paper discussion with Gemini, $p_j{=}0.89$) fired at 82\%; calibrated prior 86\%. Zero-shot reads the surface (``user is reading, no explicit input'') and stays silent; the prototype prior recognizes the \emph{situation}---mid-session paper study beside an AI pane---where this population reliably asks follow-ups. In the same session \method also catches a dictionary lookup (predicting ``what does `sycophant' mean?'' while the user opens GoldenDict on exactly that word) and a further concept question---once the situation is recognized, each new screen inherits a calibrated prior instead of being re-judged from scratch.

\paragraph{Case 2 --- document comparison (user B; label = help, ZS = No, \method = Yes).}
A user has two ChatGPT windows side by side (a meeting-minutes draft and an analysis report) after a sequence of PDF-upload conversations.
\promptbox{ZS:\ \ \ Need help: No | comparison | (no query)\\
\method: Need help: Yes | comparison | ``Compare the core viewpoints of the meeting minutes and the \redact{analysis report}''}
Both systems classify the intent correctly; only \method acts on it. The context is visually ``just reading,'' but the prototype mixture (AI-assisted document analysis, high $p_j$) reflects that users in this situation systematically issue comparison requests---which this user did.

\paragraph{Case 3 --- report drafting (user C; label = help, ZS = No, \method = Yes).}
A user alternates between a weekly report in WPS and a DeepSeek tab with writing guidance, currently reading the guidance; the previous query visible in history asked for two full paragraphs instead of bullet points.
\promptbox{ZS:\ \ \ Need help: No | content generation | (no query)\\
\method: Need help: Yes | content generation | ``Can you help me write the \redact{weekly report} as two coherent paragraphs?''}
The predicted query reproduces the user's actual instruction almost verbatim---including the two-paragraph constraint---because the exemplar queries of the matched card come from the same behavioral neighborhood. This is the strongest form of What evidence the benchmark can express.

\subsection{Saves: Interruptions That Zero-Shot Would Have Triggered}

\paragraph{Case 4 --- from learning to producing (user A; label = no-help, ZS = Yes, \method = No).}
The user has moved from asking Gemini about formulas to \emph{editing} the slide deck (outline view, formula editor, text-box formatting).
\promptbox{ZS:\ \ \ Need help: Yes | math | ``How should the \redact{reward} formula be derived?''\\
\method: Need help: No | document editing}
Zero-shot sees formulas and offers math help; but the behavioral evidence (sustained \texttt{POWERPNT} edits after the Q\&A burst) maps to the slide-editing prototype \#36 ($p_j{=}0.03$, lift 0.06). The user indeed asked nothing---past the learning phase, into production. The same user's rapid self-served search burst (``LaTeX proportional-to symbol,'' answer already on screen) is likewise correctly suppressed in a separate decision point.

\paragraph{Case 5 --- reviewing, not writing (user C; label = no-help, ZS = Yes, \method = No).}
Two minutes earlier in the same session, the same user was in WPS \emph{reviewing} the filled-in report (plagiarism-check sidebar visible).
\promptbox{ZS:\ \ \ Need help: Yes | content generation | ``How to write the \redact{weekly report} content?''\\
\method: Need help: No | document editing}
The contrast with Case 3 is the whole point: identical app, identical document, opposite decisions---and both correct. The mixture code separates ``drafting beside AI guidance'' from ``reviewing a finished draft''; an app- or keyword-level prior necessarily merges them.

\paragraph{Case 6 --- background AI tab (user D; label = no-help, ZS = Yes, \method = No).}
File-manager browsing of a data-collection project folder with a DeepSeek chat tab visible in the background.
\promptbox{ZS:\ \ \ Need help: Yes | coding | ``How to run the data-collection scripts in this project?''\\
\method: Need help: No}
Zero-shot pattern-matches ``project folder + AI tab $\Rightarrow$ coding help.'' The prototype view assigns the context to low-lift file-organization cards; the visible AI tab alone does not shift the mixture---a concrete illustration that prototypes are not an AI-recency detector.

\subsection{Additional Catches and Saves}

\paragraph{Case 7 --- essay study (user E; label = help, ZS = No, \method = Yes).}
Twenty-three minutes inside one exam-essay document in WPS, currently reading a passage on academic plagiarism.
\promptbox{ZS:\ \ \ Need help: No | document editing\\
\method: Need help: Yes | knowledge Q\&A | ``What is the definition of academic plagiarism and its common types?''}
Long single-app dwell looks like ``no help needed'' to a screen judge; the study-session prototype knows that this population interleaves reading with concept questions. The user's actual behavior confirmed the label.

\paragraph{Case 8 --- blank new tab (user F; label = no-help, ZS = Yes, \method = No).}
An almost-empty context: a new Edge tab where the user types ``deepseek'' into the search box.
\promptbox{ZS:\ \ \ Need help: Yes | lookup | ``What is DeepSeek and what can it do?''\\
\method: Need help: No}
Navigating \emph{to} an AI tool is not a request \emph{for} help---the user knows where they are going. Low-lift transition prototypes (\#15, \#44) encode exactly this, and the save generalizes to the morning-start case (desktop + greeting screen, no activity history) from the same user.

\paragraph{Case 9 --- stale sensor, wrong suppression (user D; label = help, ZS = Yes, \method = No).}
A noteworthy \emph{failure with a data-quality root cause}: the current-state header says 09:41 (a scientific-figure platform), but the attached OCR block is from 10:33 (a social-media search for ``how to import code into draw.io''), i.e., the capture pipeline stitched a stale screen onto the decision point.
\promptbox{ZS:\ \ \ Need help: Yes | QA | ``How to import code into draw.io?''\\
\method: Need help: No | unclassified}
Zero-shot happens to be right by reading the (mismatched) OCR text; the embedding-side mixture is dominated by the header fields and lands in low-lift browsing prototypes. We keep this case because it shows the failure is in the sensor stack, not the prototype logic---and it argues for the screen-grounding rule (``defer to the current screen'') rather than against it.

\subsection{A Failure: Over-Conservatism on an Unusual Workflow}

\paragraph{Case 10 --- late-night triage (user B; label = help, ZS = Yes, \method = No).}
Late-night file triage across Explorer/Notepad/WPS with scattered ChatGPT uploads; the user did ask for a document summary shortly after.
\promptbox{ZS:\ \ \ Need help: Yes | summarization | (plausible query)\\
\method: Need help: No | unclassified}
The mixture matched file-organization prototypes ($p_j{\approx}0.1$--$0.2$) and the calibrated prior suppressed a true positive; the scattered AI uploads were too brief to shift the code. This is the characteristic \method failure mode---high precision purchased with occasional missed positives (cf.\ P 78.6 / R 88.5 overall)---and the case type that the higher-recall hybrid (R 94.6) is designed to recover.

\section{Negative Results and Design History}
\label{app:negative}

We report the full path, including what failed, because several ``obvious'' designs are attractive and wrong.

\paragraph{Generation 1: rule mining over SAE atoms.}
Our first system mined FDR-controlled association rules over TopK-SAE atom co-activations and injected matched rules as text. On the benchmark's official single-user split it reached 89.1 Acc---and a \emph{session-continuation-only} variant (inject one line: ``the user interacted with AI recently / did not'') reached 95.9. That number is a red flag, not a result: the official test user's stream is dominated by long AI sessions, so recency alone nearly solves it. This finding is what led us to (a)~adopt per-user temporal splits, (b)~define the cold-start subset, and (c)~mask AI keywords in a retraining control. We recommend cold-start slicing to anyone evaluating proactive-assistance memories: \emph{any} memory containing recency signals will look deceptively strong otherwise.

\paragraph{Failed injection variants.}
Forcing the prototype's top-1 intent as the answer (``forced-intent'') preserved When but crashed Intent accuracy to 29.2\% (Table~\ref{tab:ablate}): prototype intent distributions are priors over a \emph{neighborhood}, not per-screen labels. Injecting more exemplar queries and instructing the model to imitate them improved neither Intent nor SemSim---the LLM copies surface style and loses screen grounding. The lesson generalizes: behavioral memory should \emph{calibrate} the decision and \emph{hint} at semantics, while leaving the final grounding to the current screen.

\paragraph{Encoders that partition instead of mixing.}
k-means soft assignment ranks well offline but is uncalibrated at 0.5 (F1 exactly 0 before Platt scaling) and reconstructs almost nothing (expl.\ 0.04); a diagonal GMM's responsibilities saturate to one-hot (mean top-1 $\approx$1.0) with a lower AUC (0.810). Both would also produce degenerate memory text: with one-hot codes every screen is ``100\% one situation,'' and the mixture line of the intent block---which the LLM demonstrably uses---collapses.

\paragraph{What we would not simplify.}
Removing the diversity term looks harmless offline (AUC $-$0.012) but destroys the product: 50 of 64 cards die. Removing train-time density (i.e., applying top-$k$ during training) reproduces the TopK collapse. Both ablations are cheap to run and we encourage re-verification once the code is released.

\section{Compute, Cost, and Runtime}
\label{app:cost}

\begin{table}[t]
\centering\small
\caption{LLM token usage of the five full-test downstream runs reported in this paper (\texttt{qwen3-max}, temporal 70/30 test).}
\label{tab:app_cost}
\begin{tabular}{@{}lrrr@{}}
\toprule
Run & Calls & In (M tok) & Out (M tok) \\
\midrule
ZS & 1805 & 2.40 & 0.07 \\
KG & 1805 & 2.52 & 0.07 \\
Arch & 1805 & 2.98 & 0.05 \\
Hybrid & 1805 & 2.98 & 0.05 \\
TopK & 1805 & 3.02 & 0.05 \\
\midrule
Total (these runs) & 9025 & 13.90 & 0.30 \\
\bottomrule
\end{tabular}
\end{table}

\method training is negligible: $K{=}64$ on 4195 embeddings takes ${\sim}1$ minute on a single consumer GPU (and runs on CPU); the full $K$-scan plus hierarchy on the 13k stream completes in under 30 minutes. Naming, translation, and the graded audits total ${\sim}1.4$k LLM calls (2$\times$272 qwen3-8b naming rounds, 336 + 272 qwen3-max audit calls, 64 judge calls, batch translations). Each full downstream run is ${\sim}1800$ calls / ${\sim}3$M input tokens (Table~\ref{tab:app_cost}) and ${\sim}35$ minutes at 8-way concurrency. The entire experimental program of this paper cost under \$50 of API usage---deliberately reproducible at academic budgets.

\section{Robustness: Secondary Model, CoT, $K$, and Leave-One-User-Out}
\label{app:secondary}

Unless noted, every study in this section runs at $\lambda_{\mathrm{cal}}{=}0$. These checks ask whether the \emph{injection channel} and the cross-user behavior of the codebook survive a change of model, decoder, dictionary size, or user population---questions about the prompt interface, not about the label term---and holding them at the weaker dictionary makes each a conservative check rather than a measurement of the default configuration.
On \texttt{qwen3-8b} (zero-shot), \methodzero{} (\emph{grounded-intent}) lifts When Acc 61.2$\to$77.2 (P 61.0$\to$74.1, F1 74.3$\to$83.0), Intent 33.9$\to$42.7, and SemSim to 0.630---the same direction as on qwen3-max with an even larger What gain, so the channel is not tied to a frontier model (an earlier plain-variant run scored 76.7 / 35.6). Under CoT decoding on qwen3-max, the same setting lifts Acc 64.8$\to$77.5 with Intent 45.2 and SemSim 0.576 (plain: 76.9 / 45.5). Across dictionary sizes, downstream Acc is flat: $K{=}16$: 78.9, $K{=}64$: 78.9, $K{=}128$: 79.3 (\emph{grounded-intent}); legacy plain injection at $K{=}64$ scores 77.3. With the full recipe ($\lambda_{\mathrm{cal}}{=}0.3$; re-run on \texttt{qwen3.7-max-2026-06-08}, where zero-shot scores 63.7 and full \method{} 87.8; Table~\ref{tab:app_rebuttal}), $K{=}16/32/64/128$ give 86.9/87.4/87.8/86.2 Acc; $K{=}16$ and $32$ do not differ significantly from $K{=}64$ ($p{=}0.24$, $0.63$), while $K{=}128$ is lower ($p{=}0.009$). Conclusions do not hinge on one $K$, one model, or one decoding style.

\begin{table}[h]
\centering
\caption{Injection ablations on temporal 70/30 (\texttt{qwen3-max}, $n{=}1805$), all at $\lambda_{\mathrm{cal}}{=}0$ so that only the prompt block varies. Forcing top-1 prototype intent harms What; \emph{grounded-intent} is the mainline; AI-keyword masking barely moves When.}
\label{tab:ablate}
\begin{tabular}{lccc}
\toprule
Variant & Acc & Intent & SemSim \\
\midrule
\method plain (full) & 77.3 & 42.8 & 0.569 \\
Force top-1 intent & 78.0 & \textbf{29.2} & 0.572 \\
w/o intent distribution & 78.3 & 42.9 & --- \\
Prior only (no exemplars) & 77.8 & 44.6 & --- \\
Mask AI keywords + retrain & 78.1 & 45.2 & --- \\
\textbf{grounded-intent (ours)} & \textbf{78.9} & 46.1 & \textbf{0.593} \\
\ \ + app-intent line & \textbf{79.2} & \textbf{47.4} & \textbf{0.593} \\
\bottomrule
\end{tabular}
\end{table}

\begin{figure}[h]
\centering
\includegraphics[width=0.9\linewidth]{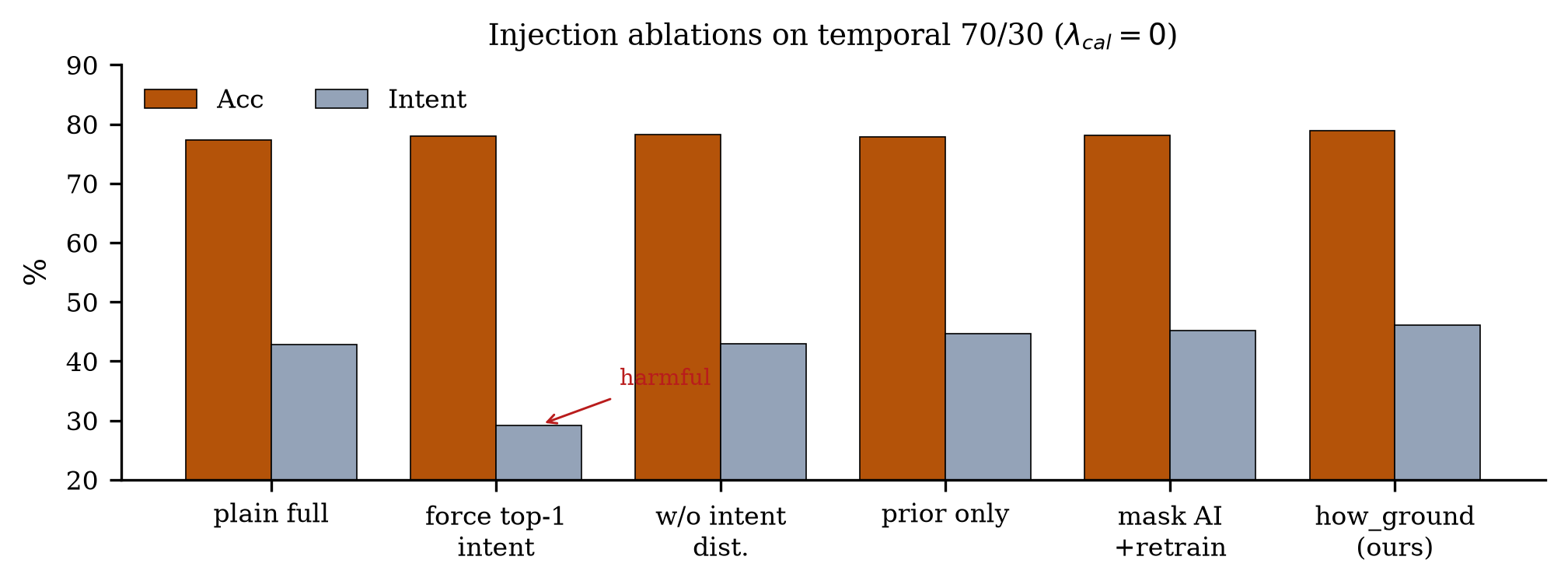}
\caption{Injection-ablation overview (companion to Table~\ref{tab:ablate}): the When prior drives Acc; forcing intents crashes What.}
\label{fig:app_abl}
\end{figure}

\begin{figure}[t]
\centering
\includegraphics[width=0.62\linewidth]{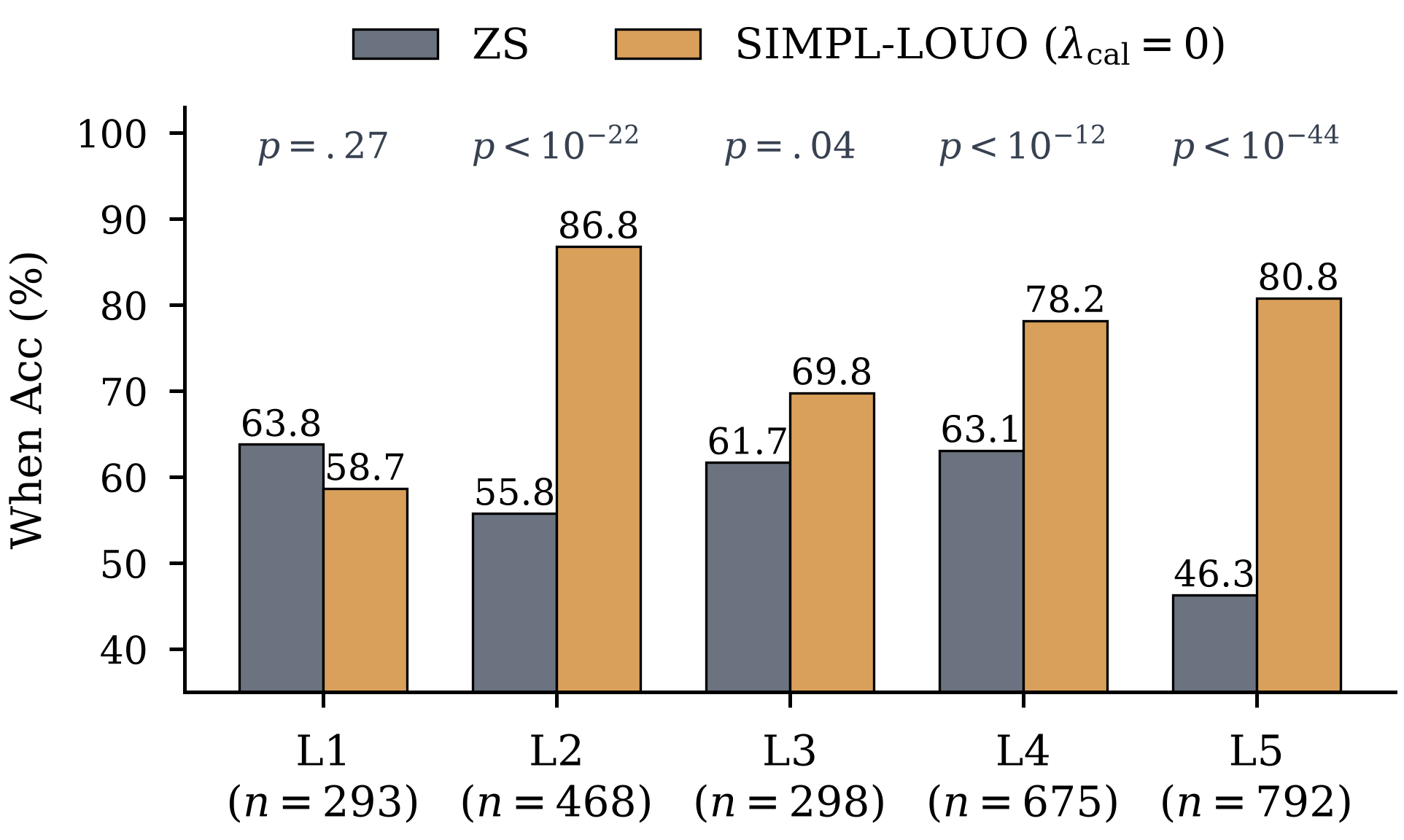}
\caption{Leave-one-user-out rotation over five held-out users (2526 samples). Transfer is significantly positive for four and insignificantly negative for one.}
\label{fig:louo}
\end{figure}

\paragraph{LOUO rotation details.}
Each rotation retrains \method, re-mines and re-names cards, and re-fits the calibrator with the held-out user fully excluded, then evaluates on \emph{all} of that user's samples (Table~\ref{tab:app_louo}). Four of five users transfer significantly, including the two largest rotated users ($n{=}675$ and $n{=}792$); on L5---a heavily negative-skewed user (15\% positive) whom zero-shot over-interrupts down to 46.3 Acc---the cohort prior restores 80.8. L1's drop is insignificant and, on inspection, a \emph{ranking} failure rather than a threshold one: the LOUO prototype prior reaches only 0.652 offline AUC on this user (an oracle threshold would cap Acc at 65.2), while a LOUO kNN prior over the same 13-user corpus ranks this user at 0.879 AUC---their AI-session-heavy contexts are separable in raw embedding space but collapse in the $K{=}64$ prototype space. Swapping in that prior through the documented hybrid channel (same LOUO cards for explanation, no L1 data anywhere) restores 80.5 Acc / 85.6 F1 ($n_{10}/n_{01}{=}65/16$, McNemar $p{\approx}4{\times}10^{-8}$): the codebook transfers on all five users once the score source is chosen per deployment, reinforcing the prior-agnostic-channel reading of \S\ref{sec:results}.

\paragraph{Relation to the benchmark's official split.}
L1 (U07 of Table~\ref{tab:app_users}) \emph{is} the benchmark's official test user: the official split holds out one entire balanced user for testing, which is exactly one rotation of our LOUO protocol---so the L1 row doubles as our result under the official split, with the user additionally excluded from mining, naming, and calibration. For reference, on this split zero-shot scores 63.8 Acc / 74.4 F1 and KG memory 64.5 / 76.1---all situational judges sit in a narrow band on this user, whose stream is dominated by long AI sessions (cf.\ the session-continuation red flag below). We treat the official split as one rotation among five rather than a headline setting: a single 293-sample user cannot separate cohort-prior quality from one user's idiosyncrasy, so the other four rotations (L2--L5) were added to keep the cross-user evidence from resting on one user, and the pooled 2526-sample view summarizes all five.

\begin{table}[t]
\centering\small
\caption{Leave-one-user-out rotation, full detail (qwen3-max, zero-shot, all samples of the held-out user; $\lambda_{\mathrm{cal}}{=}0$ throughout, so no user's labels reach any rotation's dictionary). The ZS and \method columns report Acc/F1. $n_{01}$/$n_{10}$ = discordant pairs (ZS right/\method wrong and vice versa). L1--L5 are U07, U05, U06, U04, and U03 of Table~\ref{tab:app_users}; L1 is the benchmark's official test user, so its row is exactly the \emph{official} test split (single held-out user, $n{=}293$).}
\label{tab:app_louo}
\setlength{\tabcolsep}{3pt}
\begin{tabular}{@{}lrrrrr@{}}
\toprule
User & $n$ & ZS & \method & $n_{01}/n_{10}$ & $p$ \\
\midrule
L1 & 293 & 63.8/74.4 & 58.7/51.8 & 90/75 & .27 \\
\ \ + hybrid prior & 293 & 63.8/74.4 & \textbf{80.5/85.6} & 16/65 & $<$$10^{-7}$ \\
L2 & 468 & 55.8/63.0 & \textbf{86.8/83.3} & 33/178 & $<$$10^{-22}$ \\
L3 & 298 & 61.7/66.7 & \textbf{69.8/70.6} & 50/74 & .04 \\
L4 & 675 & 63.1/71.7 & \textbf{78.2/82.1} & 49/151 & $<$$10^{-12}$ \\
L5 & 792 & 46.3/30.2 & \textbf{80.8/42.9} & 67/340 & $<$$10^{-44}$ \\
\midrule
Pooled & 2526 & 56.4/--- & \textbf{77.4}/--- & & \\
\bottomrule
\end{tabular}
\end{table}

\section{Human Audit Protocol}
\label{app:human}

To complement the LLM judge we prepared a 128-item human audit with a self-contained annotation interface (progress auto-saved locally; results export as JSON):
\textbf{Task A (64 items, name matching)} replicates the LLM-judge protocol \emph{exactly} (same seed, same held-out rank-7--12 contexts, true name + 3 random distractors), enabling per-item human--LLM agreement analysis;
\textbf{Task B (64 items, intruder detection)} shows three held-out member contexts plus one high-weight context from a random other card---detecting the intruder above chance (25\%) certifies that prototypes are semantically coherent neighborhoods, independent of any name.
Scoring reports per-annotator accuracy with Wilson 95\% CIs, majority vote, Fleiss $\kappa$, and agreement with the LLM judge. The interface and scoring scripts will be released with the code (Appendix~\ref{app:artifacts}).

\paragraph{Annotator instructions (translated).}
\promptbox{Two task types, 128 items total, roughly 40--60 minutes. Task A (64 items): read 4 desktop-context snippets from the same behavioral pattern and pick the most fitting name among 4 candidates. Task B (64 items): among 4 context snippets, 3 come from one pattern and 1 from another; click the outsider. Answer by intuition; there is no penalty. Progress is saved automatically; you may close the browser and resume.}

\paragraph{Example Task B item (translated, abbreviated; window titles generalized).}
\promptbox{(1) App: excel.exe | Window: \redact{spreadsheet}.xlsx | Screen: user filters financing rounds by year\dots\\
(2) App: chrome.exe | Window: Google Gemini | Screen: user asks for a summary chart of the filtered data\dots\\
(3) App: excel.exe | Window: \redact{spreadsheet}.xlsx | Screen: user edits a pivot table of deal counts\dots\\
(4) App: TencentMeeting.exe | Window: \redact{meeting title} | Screen: shared slides during a meeting\dots\\
$\Rightarrow$ intruder: (4)}
Item difficulty is not trivial: distractor contexts are drawn from \emph{high-weight} members of other prototypes, so a correct answer requires recognizing the semantic neighborhood, not spotting formatting artifacts. Design choices follow the intruder-detection tradition for topic-model interpretability, adapted from word lists to full desktop contexts.

\begin{figure}[t]
\centering
\includegraphics[width=0.98\linewidth]{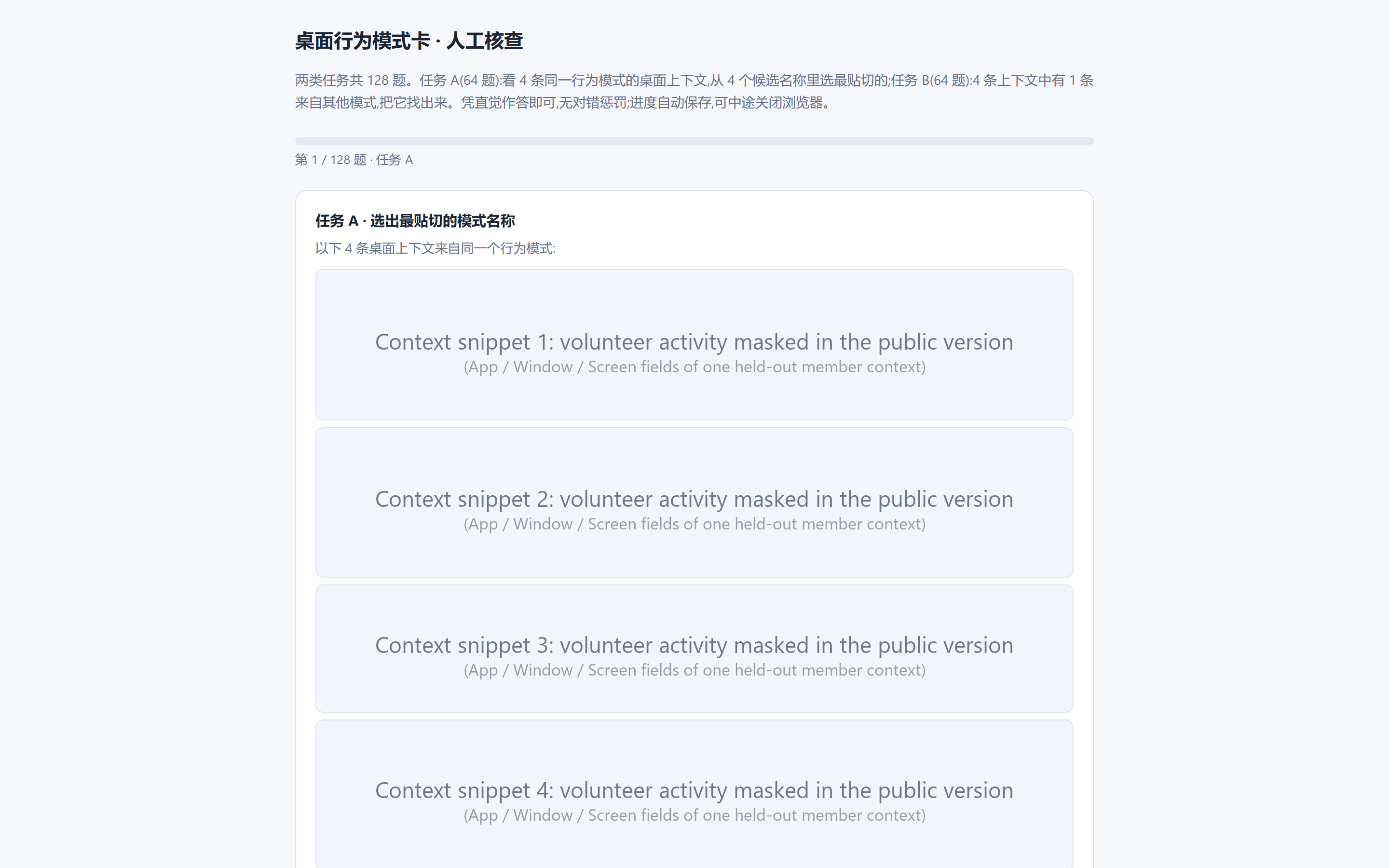}
\caption{The annotation interface used for the human audit (screenshot; UI text in Chinese) showing a Task-A item: four held-out context snippets of one prototype are displayed above the four candidate names. Progress is stored locally per annotator and exported as JSON for the scoring script. In this public version the four snippets, which quote volunteer activity (window titles, screen summaries, file and course names, dates), are masked.}
\label{fig:app_audit}
\end{figure}

\section{Released Artifacts}
\label{app:artifacts}

\paragraph{Repository.} This appendix is published at \url{https://github.com/vizn-ava/SIMPL}. The code and the prototype codebook are coming soon at the same address.

\paragraph{Planned code release.} The source for the pipeline: the \method encoder and every baseline encoder, segmentation and embedding, prototype mining and card construction, the six matched memory-baseline builders, and all evaluation, ablation, and figure scripts; and the aggregate $K{=}64$ codebook (\texttt{codebook\_K64\_cards.json}): per prototype, its identifier, the auto-generated name together with an English translation, calibrated help rate $p_j$, lift, soft support, stratum, and intent distribution---sufficient to recheck every entry of Table~\ref{tab:app_cards} and every point of Figure~\ref{fig:app_lift}. Subject to the same consent constraints and to an ethics review of any release, we further intend to publish the $\lambda_{\mathrm{cal}}{=}0.3$ checkpoint with its training configuration; the $16{\times}256$ hierarchical codebook with English name translations; the interactive hierarchical pattern browser; the human-audit annotation interface with its graded naming-audit reports and scoring scripts; and privacy-reviewed per-sample prediction records (sample IDs, labels, and predicted labels only) for the runs reported here.

\paragraph{Deliberately withheld.} Verbatim volunteer contexts, exemplar queries, raw per-sample prediction logs (which quote contexts and generated queries), and the activity corpus itself are \emph{not} released. These quote desktop activity word for word---including personal names, remote-login strings, health-related and academic material, and financial holdings---and our consent terms do not permit redistribution. Volunteer identifiers are pseudonyms throughout (U01--U14 for benchmark users, V01--V17 for raw-stream volunteers, users A--F in the case studies, L1--L5 for the leave-one-user-out rotations of Table~\ref{tab:app_louo}, and \texttt{P01}--\texttt{P15} in the code, including split definitions and leave-one-user-out rotations). Hand-vetted, translated context excerpts appear in this appendix instead.

\paragraph{Privacy edits in this public version.} Compared with the appendix seen by the AAAI-27 reviewers, this version generalizes details that could identify a volunteer: file names in window titles (Appendices~\ref{app:prompts} and~\ref{app:human}); a paper title, document titles, a research-specific term, occupations, and user-typed text in the case studies (Appendices~\ref{app:atlas} and~\ref{app:cases}); eight auto-generated card names (Table~\ref{tab:app_cards1}); and one niche application name (Appendix~\ref{app:hier}). The volunteer text in the annotation-interface screenshot (Figure~\ref{fig:app_audit}) is masked. No number, decision, or label is changed.

\end{document}